\documentclass[10pt]{article}

\usepackage{unilatent_arxiv}

\hypersetup{
  pdftitle={UniLatent: Scalable Latent Alignment Across Heterogeneous Image and Video VAEs},
  pdfauthor={Zihao He, Songhua Liu},
  pdfsubject={arXiv Preprint}
}

\runningtitle{UniLatent: Scalable Latent Alignment Across Heterogeneous Image and Video VAEs}

\begin{document}

\twocolumn[
  \arxivheaderbanner
    {UniLatent: Scalable Latent Alignment Across Heterogeneous Image and Video VAEs}
    {\textbf{Zihao He} \quad \textbf{Songhua Liu}$^\dagger$ \qquad \textcolor{RuleMid}{School of Artificial Intelligence, Shanghai Jiao Tong University}}
    {\texttt{hzh813009547@gmail.com}, \texttt{liusonghua@sjtu.edu.cn} \ ($^\dagger$Corresponding author)}
    {https://github.com/RedRoman/unilatent}
  {%
    \centering
    \includegraphics[width=\textwidth]{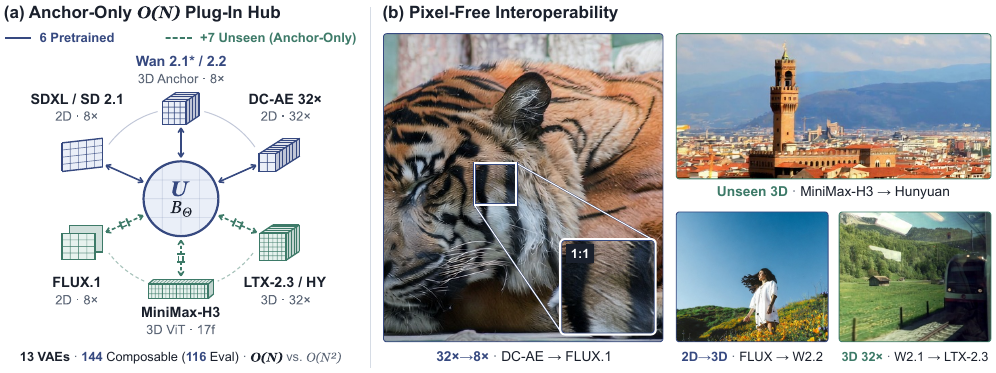}\par
    \vskip 0.035in
    \captionsetup{hypcap=false}%
    \captionof{figure}{\textbf{UniLatent replaces $O(N^2)$ bridges with one canonical-space $O(N)$ hub and frozen shared substrate.} \textbf{(a)}~Thirteen 2D/3D VAEs ($6$ known, $7$ unseen; $12$ bidirectional $+$ enc-only Mochi-1) attach to one frozen $53.98\text{M}$ substrate $\mathcal{B}_\Theta$ in $\mathcal{U}$ via anchor-only $O(N)$ onboarding and $0.0\text{\,ms}$ merged LoRA ($144$ composable; $116/144$ unique routes evaluated). \textbf{(b)}~Pixel-free $1024^2$ $32\times\!\to\!8\times$, unseen $480\text{p}$, $2\text{D}\!\to\!3\text{D}$, and $32\times$ video.}
    \label{fig:teaser}
  }
  \arxivabstractstrip{Visual generative models rely on incompatible VAEs, trapping decoders, super-resolvers, editors, and diffusion transformers in single-tokenizer silos. We present \textbf{UniLatent}, a canonical-space $O(N)$ latent hub enabling pixel-free interoperability across $13$ 2D and 3D VAEs without non-anchor pairs. Unseen tokenizers onboard to one canonical space $\mathcal{U}$ from anchor tuples via analytic phase cores, symmetric grafting, and offline spectral pullback. Folding per-codec LoRA into one frozen backbone cuts backbone storage $3.14\times$ (and nearly halves small standalone copies at compact rank) at zero merged overhead. Two-hop routing matches full-budget pairwise bridges on unseen video and leads editing by $+7.59\text{\,dB}$. It speeds video up to $4.12\times$ on NPU (and across all 3D routes on A800) with native compositing.}
]

\section{Introduction}
\label{sec:intro}

\begin{figure*}[t]
  \centering
  \includegraphics[width=\textwidth]{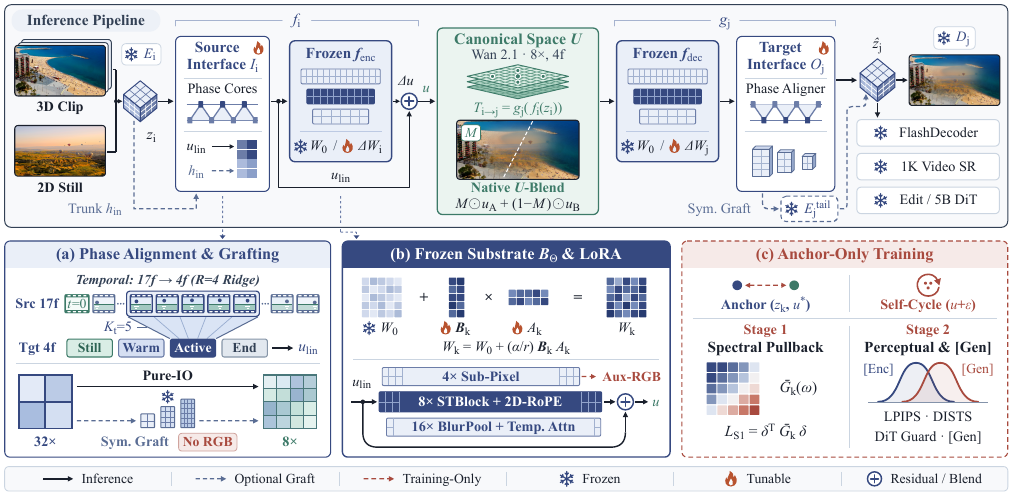}
  \caption{\textbf{UniLatent architecture and anchor-only $O(N)$ onboarding.} Solid: inference; slate dashed: optional graft; brick dashed: training-only. Each VAE attaches to one frozen $53.98\text{M}$ substrate $\mathcal{B}_\Theta$ via phase cores ($R{=}4$), symmetric grafting, and folded DW-LoRA ($W_k = W_0 + \frac{\alpha}{r} B_k A_k$; $0.0\text{\,ms}$ merged; $8.0$/$1.86\text{\,ms}$ 910B3/A800 hot-swap) for zero-shot routing and $\mathcal{U}$-compositing.}
  \label{fig:method}
\end{figure*}

Latent diffusion and flow models scale synthesis inside learned VAEs~\cite{kingma2014vae,rombach2022ldm,peebles2023dit}, yet every family defines an incompatible latent geometry. Image tokenizers span $4$-ch $8\times$ KL encoders~\cite{rombach2022ldm,podell2024sdxl}, $16$-ch flow VAEs~\cite{bfl2024flux}, and $32\times$ codecs~\cite{chen2025dcae}; video codecs diverge across causal $4\text{f}$/$8\text{f}$ CNNs~\cite{wan2025wan,yang2025cogvideox,kong2024hunyuanvideo,hacohen2025ltxvideo,hacohen2026ltx2,lightricks2026ltx23}, $6\text{f}$ models~\cite{genmo2024mochi1}, and $2.6\text{B}$ $17\text{f}$ ViTs~\cite{minimax2026h3}. Distinct grids trap every $23\,\text{MB}$ edge decoder~\cite{zhu2026flashvaed}, $1\text{K}$ super-resolver~\cite{huang2026ultraflash}, editor~\cite{meng2022sdedit}, and $5\text{B}$ DiT in one VAE, forcing slow pixel round-trips ($E_{\text{tgt}}\!\circ\!D_{\text{src}}$).

Direct cross-VAE transcoding avoids pixel decoding but faces two barriers. Pairwise bridges scale quadratically ($O(N^2)$): thirteen VAEs need $156$ bespoke networks and paired caches. Prior $O(N)$ hubs such as 2D-DCT pivots~\cite{ahmed1974dct} or static bottlenecks blur textures and ghost under coprime temporal ($17\text{f}$ vs.\ $4\text{f}$) or asymmetric spatial ratios ($32\times$ vs.\ $8\times$).

We resolve both barriers with a \textbf{canonical-space $O(N)$ latent hub} combining a geometric alignment triad with a frozen shared backbone (Figure~\ref{fig:teaser}). Thirteen open-weight VAEs ($12$ bidirectional $+$ enc-only Mochi-1; $144$ composable routes) route through one $8\times$ canonical space $\mathcal{U}$ (Wan~2.1 anchor), treating stills as $T{=}1$ clips. Unseen codecs onboard via \emph{anchor-only $O(N)$ supervision}---using solely tuples $(z_k, u^*(x))$ without non-anchor pairs---via phase cores, symmetric grafting, offline spectral pullback, and mergeable LoRA~\cite{hu2022lora} ($0.0\text{\,ms}$ merged cost), separating direct anchor edges from zero-shot two-hop routes.

Our contributions are fourfold:
\begin{itemize}
  \item \textbf{Canonical-Space $O(N)$ Hub.} Thirteen 2D/3D VAEs ($6$ known, $7$ unseen; $12$ bidirectional $+$ enc-only Mochi-1) onboard via anchor tuples without non-anchor pairs ($144$ composable; $116$ evaluated, $80.6\%$).
  \item \textbf{Geometric \& Spectral Triad (with Theory).} Phase cores ($+10.36\text{\,dB}$), symmetric grafting ($+6.04\text{\,dB}$), and offline 2D/3D-FFT pullback ($+1.89\text{\,dB}$) resolve coprime strides and $545.6\times$ anisotropy, backed by unbiasedness, probe-convergence, and two-hop error bounds (Propositions~\ref{prop:pullback}--\ref{prop:twohop}).
  \item \textbf{Mergeable LoRA Sharing.} Folding DW-LoRA ($11.76\text{M}$ at $r{=}48$; $4.28\text{M}$ at $r{=}16$) into one frozen $53.98\text{M}$ backbone cuts backbone storage by $3.14\times$ ($1.68\times$ incl.\ I/O; $0.0\text{\,ms}$ merged), paired with self-cycle, DiT-norm, and generator alignment.
  \item \textbf{Ecosystem Reuse \& $\mathcal{U}$-Compositing.} Across $64$ video, $30$ 2D, and $40$ cross-modal routes, $137\text{f}$ extrapolation, $46$ clips, and six frozen stacks, UniLatent wins $22/31$ matched checks ($26/31$ LPIPS) and speeds all 3D video on NPU/A800.
\end{itemize}

\section{Related Work}
\label{sec:related}

\paragraph{Representation Alignment and Latent Hubs.}
Linear stitching~\cite{lenc2015understanding,bansal2021stitching}, CKA~\cite{kornblith2019cka}, and relative representations~\cite{moschella2023relative} align low-dimensional classifier embeddings rather than dense generative latents. Visual decoders exhibit disparate strides and strongly anisotropic Jacobians~\cite{arvanitidis2018latent,blau2018perception}, causing isotropic regression to blur textures and break temporal phase alignment.

\paragraph{Heterogeneous Visual Tokenizers.}
Modern generative transformers~\cite{peebles2023dit,liu2023rectified,lipman2023flow} rely on incompatible image~\cite{rombach2022ldm,podell2024sdxl,bfl2024flux,chen2025dcae} and video VAEs~\cite{esser2021taming,yu2024magvit2,wan2025wan,yang2025cogvideox,kong2024hunyuanvideo,hacohen2025ltxvideo,hacohen2026ltx2,lightricks2026ltx23,genmo2024mochi1,minimax2026h3}. Single-codec regularizers~\cite{kouzelis2025eqvae,leng2025repae} do not bridge distinct VAEs; cross-space distillation~\cite{nguyen2026crossspace} grafts a unidirectional prefix with paired teachers, while unpaired cycle translation~\cite{zhu2017cyclegan} scales $O(N^2)$ without exact fidelity. Beyond synthesis, adaptive visual tokenization~\cite{he2026bend}, manifold-based flow distillation~\cite{he2026form}, and diffusion or foundation-prior restoration frameworks~\cite{he2025buff,he2026omnih3img,he2026omnih3av} increasingly rely on specialized image and omni-modal video codecs such as MiniMax-H3, underscoring the value of a unified cross-VAE bridge. UniLatent unifies symmetric grafting, coprime phase alignment, and $O(N)$ anchor onboarding.

\paragraph{Parameter-Efficient Adaptation.}
LoRA~\cite{hu2022lora} folds low-rank updates into frozen weights at zero runtime cost. Extending it to 2D/3D conv and attention backbones prevents cross-codec interference across $13$ VAEs at $0.0\text{\,ms}$ merged cost.

\section{Method}
\label{sec:method}

Let $\{\mathcal{V}_k\}_{k=1}^{N}$ denote $N$ heterogeneous visual VAEs, where $\mathcal{V}_k = (E_k, D_k)$ maps an input $x \in [-1,1]^{3{\times}T{\times}H{\times}W}$ ($T{=}1$ for images) to $z_k \in \mathbb{R}^{C_k{\times}T_k{\times}H_k{\times}W_k}$ with channel count $C_k$, spatial stride $s_k$, and temporal stride $p_k$ (Table~\ref{tab:vae_inventory}). We seek pixel-free maps $T_{i \to j}: z_i \mapsto \hat{z}_j$ (bypassing pixel-space reconstruction and re-encoding) for all $N(N{-}1)$ directed pairs at strictly $O(N)$ onboarding cost using only single-VAE anchor tuples $(z_k, u^*(x))$---never training on pairwise non-anchor source--target routes $(z_i, z_j)$.

\begin{figure}[t]
  \centering
  \includegraphics[width=\linewidth]{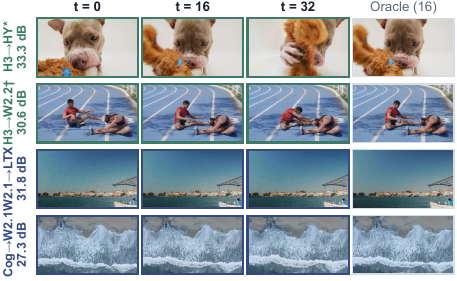}
  \caption{\textbf{Multi-frame $480\text{p}$ temporal consistency ($t{=}0,16,32$ vs.\ target oracle).} Phase-aligned continuous-basis cores preserve smooth motion without early-frame flicker or coprime ghosting across unseen-to-unseen$^*$, zero-shot $2$-hop$^\dagger$, and $32\times$ causal-lag routes.}
  \label{fig:sc_temporal}
\end{figure}

\subsection{Canonical Invariant Space and Frozen Shared Substrate}
\label{sec:method_backbone}

\paragraph{High-Bandwidth Canonical Anchor.}
Naive symmetric hubs collapse toward the lowest-bandwidth codec ($4$-ch SD~2.1 or $32\times$ DC-AE). We avoid this bottleneck by defining a fixed canonical space $\mathcal{U} \subset \mathbb{R}^{16 \times T_u \times (H/8) \times (W/8)}$ on the normalized lattice of a high-bandwidth $8\times$ spatiotemporal anchor (Wan~2.1, $p_u{=}4$):
\begin{equation}
  u^*(x) = \frac{E_{\text{anchor}}(x) - \mu_{\text{anchor}}}{\sigma_{\text{anchor}}},
  \label{eq:canon}
\end{equation}
where $\mu_{\text{anchor}}, \sigma_{\text{anchor}} \in \mathbb{R}^{16}$ are fixed anchor statistics and stills enter as $T{=}T_u{=}1$ clips for unified 2D/3D sharing.

\paragraph{Dual-Half Spatiotemporal Shared Substrate.}
We pretrain one $53.98\text{M}$ substrate $\mathcal{B}_\Theta = (f_{\text{enc}}, f_{\text{dec}})$ on six known VAEs (Table~\ref{tab:vae_inventory}) and freeze $W_0$ (Figure~\ref{fig:method}). Raw fidelity stems from our triad (Section~\ref{sec:exp_ablations}), while frozen $\mathcal{B}_\Theta$ acts as a wide sharing scaffold: $r{=}48/64$ cuts backbone storage $3.14\times$ ($1.68\times$ incl.\ I/O), and $r{=}16$ ($4.28\text{M}$/VAE; $105.3\text{M}$ total) stays $1.85\times$ smaller than $16.19\text{M}$ small scratch ($194.3\text{M}$) while matching or beating it (Table~\ref{tab:app_w1_compact}). Each $26.99\text{M}$ half runs at $8\times$ ($d_{\text{base}}{=}256$) across three tiers (Appendix~\ref{app:details}):
\begin{enumerate}
  \item \textbf{Pre-Norm STBlocks \& 2D-RoPE:} Reflect-padded convolutions ($3{\times}3$, DW $5{\times}5$, dilated $3{\times}3$) pair with zero-init $3{\times}3{\times}3$ temporal blocks (bypassed at $T{=}1$) and $8{\times}8$ shifted 2D-RoPE~\cite{su2024roformer}.
  \item \textbf{Anti-Aliased $16\times$ Context:} BlurPool~\cite{zhang2019blurpool} ($d_{\text{mid}}{=}384$) feeds bounded sliding temporal attention ($w_t{=}4$) for $O(T)$ long-video extrapolation.
  \item \textbf{Virtual-$4\times$ Sub-Pixel Synthesis:} Resize-conv upsampling to $4\times$ ($d_{\text{sub}}{=}112$) applies three refinement blocks with a training-only $4\times$-RGB head removed at test time.
\end{enumerate}

\begin{table}[t]
  \centering
  \caption{Heterogeneous 2D/3D open-weight VAE ecosystem bridged by one frozen substrate ($6$ known $+$ $7$ unseen; $12$ bidirectional $+$ enc-only Mochi-1$^\ddagger$ $= 144$ composable; $116/144$ [$80.6\%$] unique evaluated: $64{+}30{+}40{-}2{-}16$ removing Wan overlaps).}
  \label{tab:vae_inventory}
  \footnotesize
  \setlength{\tabcolsep}{3.2pt}
  \begin{tabular*}{\linewidth}{@{\extracolsep{\fill}}lcccc@{}}
    \toptoprule
    \rowcolor{HeaderBg}
    \shdr\textbf{VAE Model} & \textbf{Mod.} & \textbf{Ch.} & \textbf{Stride ($s, p$)} & \textbf{Split} \\
    \headmidrule
    Wan 2.1 & 3D+2D & 16 & $8\times$, $4\text{f}$ & Anchor \\
    Wan 2.2 & 3D+2D & 48 & $16\times$, $4\text{f}$ & Known \\
    CogVideoX & 3D & 16 & $8\times$, $4\text{f}$ & Known \\
    SD 2.1 & 2D & 4 & $8\times$, $1\text{f}$ & Known \\
    SDXL & 2D & 4 & $8\times$, $1\text{f}$ & Known \\
    DC-AE $32\times$ & 2D & 32 & $32\times$, $1\text{f}$ & Known \\
    \softmid
    FLUX.1 & 2D & 16 & $8\times$, $1\text{f}$ & \textbf{Unseen} \\
    MiniMax-H3 (ViT) & 3D & 24 & $16\times$, $17\text{f}$ & \textbf{Unseen} \\
    HunyuanVideo & 3D & 16 & $8\times$, $4\text{f}$ & \textbf{Unseen} \\
    LTX-2.3 & 3D & 128 & $32\times$, $8\text{f}$ & \textbf{Unseen} \\
    LTX-2 & 3D & 128 & $32\times$, $8\text{f}$ & \textbf{Unseen} \\
    LTX-Video & 3D & 128 & $32\times$, $8\text{f}$ & \textbf{Unseen} \\
    Mochi-1$^\ddagger$ & 3D & 12 & $8\times$, $6\text{f}$ & \textbf{Unseen} \\
    \botbottomrule
  \end{tabular*}
\end{table}

\subsection{Anchor-Only \texorpdfstring{$O(N)$}{O(N)} Onboarding via Mergeable High-Rank LoRA}
\label{sec:method_lora}

Sharing static weights across VAEs causes spectral conflict, while full fine-tuning forfeits sharing. Onboarding $\mathcal{V}_k$ freezes $W_0$ and attaches $(I_k, O_k, \Delta\Theta_k)$ with high-rank LoRA ($r{=}48$ standard; $r{=}64$ on H3, LTX-2.3, DC-AE~$32\times$; $11.5$--$15.5\text{M}$) across all $91$ layers via zero-init $\Delta W_k = \frac{\alpha}{r} B_k A_k$. Folding $\Delta W_k$ into $W_0$,
\begin{equation}
  W_k = W_0 + \frac{\alpha}{r} B_k A_k,
  \label{eq:lora_merge}
\end{equation}
yields dense kernels at \textbf{$0.0\text{\,ms}$ merged cost} (max bf16 diff $5.43\!\times\!10^{-4}$). Serving stores one $53.98\text{M}$ ($108\text{\,MB}$) base plus compact deltas, hot-swapping all $91$ layers in \textbf{$8.0\text{\,ms}$/half} on 910B3 and \textbf{$1.86$--$2.08\text{\,ms}$/half} on A800 (Appendix~\ref{app:details}). Each VAE trains solely on anchor tuples $(z_k, u^*(x))$ at $O(N)$ cost, routing any pair $(i, j)$ zero-shot via $\mathcal{U}$:
\begin{equation}
  \hat{z}_j = T_{i \to j}(z_i) = g_j \big( f_i(z_i) \big),
  \label{eq:routing}
\end{equation}
with $f_i: z_i\!\to\!u$ and $g_j: u\!\to\!\hat{z}_j$, separating direct anchor edges from zero-shot two-hop routes.

\begin{figure}[t]
  \centering
  \includegraphics[width=\linewidth]{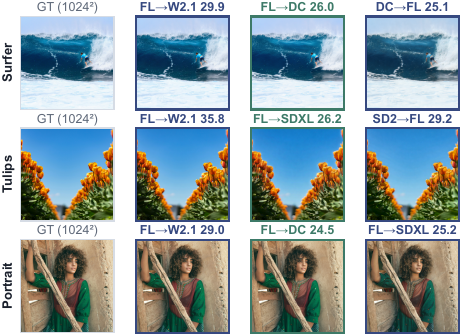}
  \caption{\textbf{Multi-domain native $1024^2$ 2D anchor-onboarded routes} (GT PSNR in dB). One frozen substrate preserves wave spray, macro petals, and embroidery across cross-modal and $32\times\!\leftrightarrow\!8\times$ routes.}
  \label{fig:sc_2d}
\end{figure}

\begin{figure}[t]
  \centering
  \includegraphics[width=\linewidth]{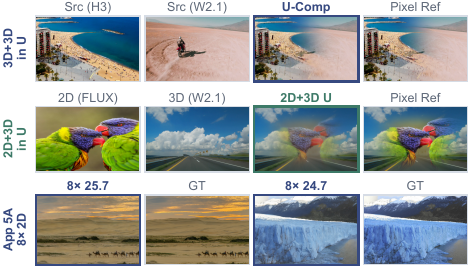}
  \caption{\textbf{Native $\mathcal{U}$-compositing (App~6) and $8\times$ 2D compression (App~5A, 4 exclusive scenes).} Distinct 3D codecs (MiniMax-H3$+$Wan~2.1) and cross-modal 2D$+$3D inputs (FLUX.1$+$Wan~2.1) blend inside $\mathcal{U}$ without decoding; $8\times$ 2D cycles match GT.}
  \label{fig:sc_ucomp}
\end{figure}

\subsection{Continuous-Phase Alignment and Trunk Grafting}
\label{sec:method_align}

\paragraph{Analytic $R{=}4$ Continuous-Phase Basis Cores.}
Heterogeneous video VAEs mismatch at boundaries ($t{=}0$, causal $t{=}1$, interior, end) and coprime strides such as MiniMax-H3 ($17\text{f}$) vs.\ Wan~2.1 ($4\text{f}$, beat cycle $\operatorname{lcm}(17,4){=}68\text{f}$). Each target slot $m$ extracts a center-aligned $K_t{=}5$ window $\mathcal{N}(m)$ with standardized phase descriptor $\tilde{\phi}_m$ (overlap widths, entropy, and offsets), clusters $\{\tilde{\phi}_m\}$ into $R{=}4$ prototypes $\{c_r\}$ (five phase-locked SVD highways on grafted H3; Appendix~\ref{app:details}), and solves closed-form fp64 Ridge cores $\{W_r\}$ in $<4\text{\,s}$/VAE:
\begin{equation}
\begin{aligned}
  u_{\text{lin},m} &= \textstyle\sum_{r=1}^{R}\alpha_{m,r}\,W_r z_{\mathcal{N}(m)}, \\[-1pt]
  \alpha_{m,r} &= \operatorname{softmax}_r\!\big({-}\|\tilde{\phi}_m{-}c_r\|_2^2/\tau + \text{MLP}(\phi_m)_r\big),
\end{aligned}
  \label{eq:phase_core}
\end{equation}
giving a phase-exact prior $u_{\text{lin}}$ so $f_{\text{enc}}, f_{\text{dec}}$ learn clean residuals ($\hat{u} = u_{\text{lin}} + \Delta u$; Figure~\ref{fig:sc_temporal}). Concretely, $\phi_m \in \mathbb{R}^{19}$ (padded to $24$) concatenates normalized target support width, causal boundary flags ($\mathbf{1}_{m=0}, \mathbf{1}_{m=T_{\text{tgt}}-1}$), overlap entropy $H(O_m)$, and per-neighbor offsets, widths, and overlap weights; adaptive temperature $\tau$ tracks the median inter-prototype distance (Appendix~\ref{app:details}). Because $\alpha_{m,r}$ depends only on local relative overlap geometry, the same basis extrapolates cleanly beyond training horizon and instantiates five phase-locked SVD linear highways on coprime $17\text{f}\!\leftrightarrow\!4\text{f}$ MiniMax-H3.

\paragraph{Symmetric Mid-Hierarchy Trunk Grafting vs.\ Pure-IO.}
Under sharp spatial stride mismatches ($32\times \leftrightarrow 8\times$), UniLatent supports two regimes on the same frozen backbone:
\begin{itemize}
  \item \textbf{Pure-IO (Decoder-Free):} Runs only $(I_k, O_k)$ on raw latents for peak speed (up to $32.8\times$ on H3$\to$W21 video; $1.16\times$--$3.68\times$ on 2D stills; $2.3$--$3.6\text{\,GB}$ HBM).
  \item \textbf{Symmetric Grafting (Full):} Truncates the frozen source decoder at an intermediate trunk ($4\times$/$2\times$ CNN or H3 ViT layer~$18$) into $I_k$, and bridges $O_k$ into the frozen target encoder tail, bypassing pixel synthesis while removing aliasing (Figure~\ref{fig:sc_2d}); widened projections lift LTX-2.3 and FLUX.1.
\end{itemize}

\subsection{Manifold-Faithful Supervision}
\label{sec:method_loss}

\begin{figure*}[t]
  \centering
  \includegraphics[width=\textwidth]{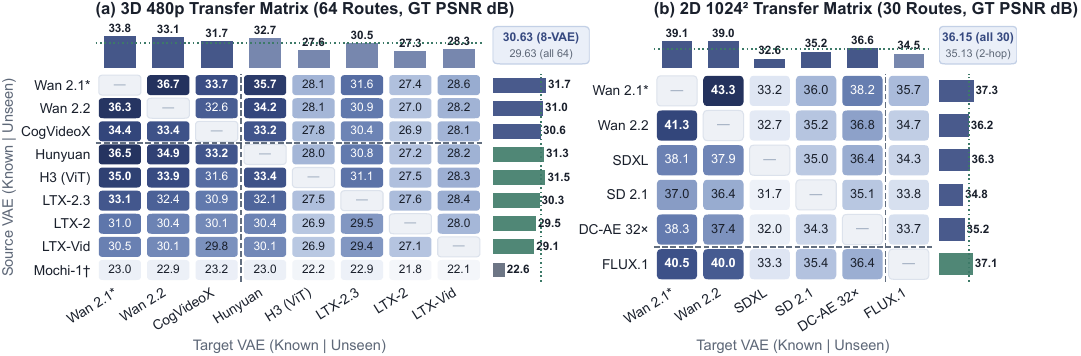}
  \caption{\textbf{Cross-VAE transfer matrices (GT PSNR dB$\uparrow$; $94$ intra-modal shown; $116/144$ [$80.6\%$] unique pairs incl.\ Table~\ref{tab:app_crossmodal}).} \textbf{(a)}~$64$ $480\text{p}$ 3D routes ($8$-VAE mean $30.63\text{\,dB}$; $42$ zero-shot $2$-hop $29.92$; $20$ unseen-to-unseen $28.94$; $9$-VAE incl.\ Pure-IO Mochi-1$^\dagger$ $29.63\text{\,dB}$). \textbf{(b)}~$30$ $1024^2$ 2D routes ($36.15\text{\,dB}$ all; $35.13\text{\,dB}$ $2$-hop). Dashed lines split known/unseen ($^*$ anchor).}
  \label{fig:matrices}
\end{figure*}

\begin{table*}[t]
  \centering
  \renewcommand{\arraystretch}{0.96}
  \caption{\textbf{3D video interoperability benchmark} across $12$-clip $480\text{p}$ OOD-HR, $65\text{f}$ OOD-Long, and bright-daylight InsAVE-4 (GT PSNR$\uparrow$ / tP: temporal PSNR$\uparrow$ / LP: Alex LPIPS$\downarrow$; Oracle PSNR in parentheses). Models: H3 (MiniMax-H3), W21/W22 (Wan~2.1/2.2), HY (HunyuanVideo), Cog (CogVideoX), PW-G4x (PW Graft-$4\times$). \textbf{Bold}: best; \second{underline}: second-best ($\ge 3$ methods).}
  \label{tab:video_main}
  \footnotesize
  \setlength{\tabcolsep}{3.0pt}
  \begin{tabular*}{\textwidth}{@{\extracolsep{\fill}}llcccc@{}}
    \toptoprule
    \rowcolor{HeaderBg}
    \shdr\textbf{3D Route} & \textbf{Method (Scaling)} & \thdr{480p 12-Clip}{GT (Ora) / tP / LP} & \thdr{65f Long}{GT / LP} & \thdr{InsAVE-4}{GT (Ora) / LP} & \thdr{480p Bridge}{ms (Spd)} \\
    \headmidrule
    H3 $\to$ W21 & Anchor Hub ($O(N)$) & 28.12 / --- / .1550 & --- & --- & --- \\
    H3 $\to$ W21 & PW Spectral ($O(N^2)$) & \second{33.75} / --- / \second{.0442} & 27.09 / .1086 & 28.26 / --- & --- \\
    \rowcolor{OursBg}
    H3 $\to$ W21 & \textbf{UniLatent ($O(N)$)} & \textbf{34.97} \tref{(35.69)} / \textbf{42.27} / \textbf{.0371} & \textbf{29.95} / \textbf{.0754} & \textbf{29.73} \tref{(30.86)} / \textbf{.0784} & 1469 (4.12$\times$) \\
    \softmid
    LTX-2.3 $\to$ W21 & Anchor Hub ($O(N)$) & 28.13 / --- / .1640 & --- & --- & --- \\
    LTX-2.3 $\to$ W21 & PW Graft-$4\times$ ($O(N^2)$) & \second{31.72} / \textbf{41.95} / .1322\tref{$^\text{v}$} & 26.60 / --- & 28.10 / --- & --- \\
    \rowcolor{OursBg}
    LTX-2.3 $\to$ W21 & \textbf{UniLatent ($O(N)$)} & \textbf{33.06} \tref{(33.43)} / \second{41.43} / \textbf{.116}\tref{$^\text{v}$(.055)} & \textbf{29.04} / \textbf{.1067} & \textbf{29.19} \tref{(30.02)} / \textbf{.1144} & 627 (1.98$\times$) \\
    \softmid
    Cog $\to$ W21 & PW Direct ($O(N^2)$) & 33.84 / --- / .0378 & --- & --- & --- \\
    \rowcolor{OursBg}
    Cog $\to$ W21 & \textbf{UniLatent ($O(N)$)} & \textbf{34.39} \tref{(35.06)} / \textbf{42.11} / \textbf{.0274} & \textbf{30.15} / \textbf{.0631} & \textbf{30.16} \tref{(31.66)} / \textbf{.0534} & 690 (---) \\
    \softmid
    W21 $\to$ H3 & Anchor Hub ($O(N)$) & 27.22 / --- / .1680 & --- & --- & --- \\
    W21 $\to$ H3 & PW Spectral ($O(N^2)$) & \second{27.98} / --- / \second{.1561} & 21.80 / --- & --- & --- \\
    \rowcolor{OursBg}
    W21 $\to$ H3 & \textbf{UniLatent ($O(N)$)} & \textbf{28.11} \tref{(28.75)} / \textbf{36.61} / \textbf{.1435} & \textbf{23.03} / \textbf{.2027} & 23.50 \tref{(23.88)} / .2302 & 227 (---) \\
    \softmid
    W21 $\to$ LTX-2.3 & PW Graft-$4\times$ Cmp. & 29.41 / --- / --- & --- & 27.10 / --- & --- \\
    W21 $\to$ LTX-2.3 & PW + 2-Step Flow & \textbf{32.57} / \textbf{41.28} / \textbf{.1068}\tref{$^\text{v}$} & --- & \textbf{29.60} / --- & --- \\
    \rowcolor{OursBg}
    W21 $\to$ LTX-2.3 & \textbf{UniLatent (1-pass)} & \second{31.56} \tref{(32.26)} / \second{40.72} / .194\tref{$^\text{v}$(.076)} & \textbf{27.82} / \textbf{.1419} & \second{28.65} \tref{(30.07)} / .1135 & 858 (2.31$\times$) \\
    \softmid
    H3 $\to$ W22\tref{$^\dagger$} & Prior Hub / PW & 27.61 / .119 \enspace|\enspace 27.90 / .142 & --- & --- & --- \\
    H3 $\to$ W22\tref{$^\dagger$} & Matched PW ($O(N^2)$) & \second{33.57} / \second{41.37} / \textbf{.0431} & \second{27.67} / \textbf{.0810} & --- & --- \\
    \rowcolor{OursBg}
    H3 $\to$ W22\tref{$^\dagger$} & \textbf{UniLatent (0-shot)} & \textbf{33.88} \tref{(34.18)} / \textbf{41.71} / \second{.0442} & \textbf{29.21} / \second{.0868} & \textbf{28.73} \tref{(29.23)} / \textbf{.0921} & 1865 (2.97$\times$) \\
    \rowcolor{OursBg}
    H3 $\to$ HY\tref{$^*$} & \textbf{UniLatent (0-shot)} & \textbf{33.40} \tref{(33.70)} / \textbf{41.26} / \textbf{.0500} & \textbf{28.83} / \textbf{.1023} & \textbf{28.60} \tref{(29.18)} / \textbf{.1143} & 2000 (3.27$\times$) \\
    \rowcolor{OursBg}
    H3 $\to$ LTX-2.3\tref{$^*$} & \textbf{UniLatent (0-shot)} & \textbf{31.15} \tref{(31.62)} / \textbf{40.03} / \textbf{.0803} & --- & --- & 2337 (---) \\
    \botbottomrule
  \end{tabular*}
  \vspace{-2pt}
  {\footnotesize $^\text{v}$\,Same-backbone VGG-LPIPS shown first wherever the baseline uses VGG (Alex-LPIPS in gray parentheses). $^\dagger$\,Zero-shot $2$-hop (unseen-to-known); $^*$\,strictly unseen-to-unseen $2$-hop.}
\end{table*}

Each per-VAE adapter $(I_k, O_k, \Delta\Theta_k)$ trains in two stages using only single-VAE anchor tuples $(z_k, u^*(x))$:

\paragraph{Stage 1: Offline Spectral Pullback and Structural Fidelity.}
Isotropic latent MSE wastes gradient capacity on decoder nullspaces---acute on MiniMax-H3, whose perceptual decoder gain spans $545.6\times$ ($135.0\times$ pixel-only; vs.\ $1.6\times$ on Wan~2.1). Avoiding memory-heavy online 3D decoder backprop, we precompute resolution-invariant 2D/3D-FFT bin covariances $M_b$ using $K{=}8$ Rademacher VJP probes $\hat{g} = \mathcal{F}(J_{\Psi\circ D_k}(z)^\top v)$ (Appendix~\ref{app:details}) and minimize $\bar{G}_k(\omega) =$ $w_{\text{pre}}(r(\omega))\,M_{b(\omega)}$:
\begin{equation}
\begin{aligned}
  M_b &= \tfrac{1}{|b|}\textstyle\sum_{\omega\in b}\!\big(\operatorname{Re}\hat{g}\operatorname{Re}\hat{g}^\top + \operatorname{Im}\hat{g}\operatorname{Im}\hat{g}^\top\big) + \varepsilon I_{C_k}, \\[-1pt]
  \mathcal{L}_{\text{S1}} &= \mathbb{E}\big[\delta^{\!\top}\!\bar{G}_k \delta\big] + \lambda_{\text{grad}} \mathcal{L}_{\text{grad}} + \lambda_{\text{aux}} \mathcal{L}_{\text{aux4x}},
\end{aligned}
  \label{eq:s1_loss}
\end{equation}
where $\delta$ is the RMS-equalized residual ($\delta^{\!\top}$ its transpose), $w_{\text{pre}}(r) = 1 + 2.8\,\operatorname{clip}(r/0.5, 0, 1.5)^{1.5}$ boosts high-frequency detail, $\mathcal{L}_{\text{grad}}$ matches spatial/temporal differences, and $\mathcal{L}_{\text{aux4x}}$ supervises the $4\times$ RGB head. Encoding ($z_k\!\to\!u$) supervises against the smooth anchor metric $\bar{G}_{\text{wan21}}$, while decoding ($u\!\to\!z_k$) uses target $\bar{G}_k$. One-shot offline collection takes $<25\text{\,s}$ per 3D VAE even on $2.6\text{B}$ MiniMax-H3, where $K{=}8$ probes already converge to $8.67\%$ relative Frobenius error vs.\ $K{=}32$ (Spearman $\rho{=}0.9983$, confirming Proposition~\ref{prop:pullback}iii).

\begin{proposition}[Pullback Unbiasedness, Anisotropy \& Probe Rate]
\label{prop:pullback}
Let $H_k(z) = J_{\Psi\circ D_k}(z)^\top J_{\Psi\circ D_k}(z) \succeq 0$ with condition number $\kappa(H_k) = \lambda_{\max}/\lambda_{\min}$. For stationary, reflection-symmetric radial bins $b$ and $K$ i.i.d.\ Rademacher probes: (i)~$M_b|_{\varepsilon=0}$ in Eq.~\eqref{eq:s1_loss} is unbiased for $\mathbb{E}[\|J_{\Psi\circ D_k}\delta\|_2^2]$; (ii)~unit-norm errors suffer up to $\kappa(H_k)\times$ distortion under MSE ($545.6\times$ on H3) vs.\ $O(1)$ under $H_k{+}\varepsilon I$; and (iii)~each $C_k{\times}C_k$ mode block $S_k$ (and $H_k$) obeys $\mathbb{E}[\|\widehat{S}_K{-}S_k\|_F^2]/\|S_k\|_F^2 \le (r_{\text{eff}}{+}1)/K$, $r_{\text{eff}}{=}(\operatorname{tr} S_k)^2/\|S_k\|_F^2 \le C_k$ (Appendix~\ref{app:proofs}).
\end{proposition}

\begin{figure*}[t]
  \centering
  \includegraphics[width=\textwidth]{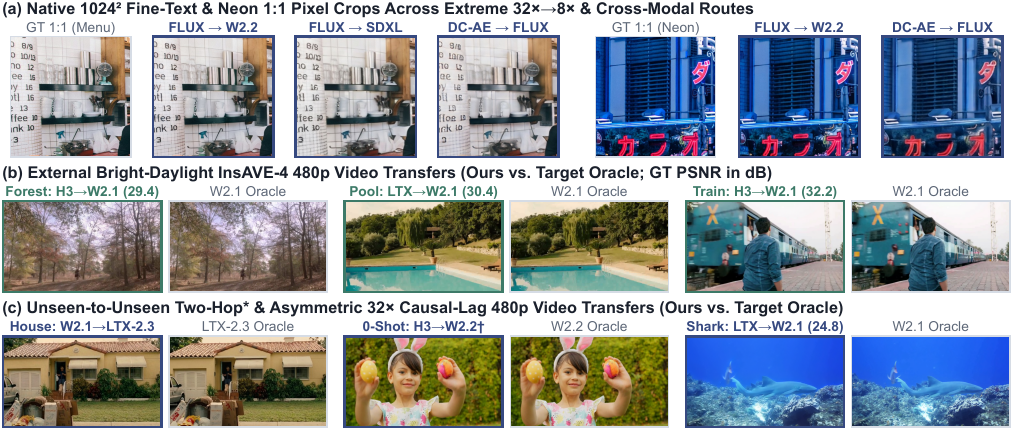}
  \caption{\textbf{Expanded 2D $1024^2$ and 3D $480\text{p}$ qualitative fidelity audit (8 exclusive scenes, anchor-only onboarding).} \textbf{(a)}~$1{:}1$ crops verify crisp menu numerals and neon kanji across $32\times\!\to\!8\times$ and cross-modal bridges. \textbf{(b)}~Bright-daylight InsAVE-4 clips match oracles. \textbf{(c)}~Zero-shot $2$-hop$^\dagger$ and $32\times$ causal-lag $480\text{p}$ transfers remove ghosting and seams (galleries in Appendix~\ref{app:visual_gallery}).}
  \label{fig:qualitative}
\end{figure*}

\begin{table*}[t]
  \centering
  \caption{\textbf{2D $1024^2$ OOD-HR cross-VAE benchmark} ($24$ held-out images; GT PSNR$\uparrow$ / LP: Alex LPIPS$\downarrow$; Oracle PSNR in parentheses; ``cal.'' denotes post-hoc affine channel calibration on 2D-DCT48). UniLatent uses one frozen 2D/3D substrate with anchor-only onboarding (zero pairwise non-anchor data), achieving a $30$-route mean of $36.15\text{\,dB}$ ($36.81\text{\,dB}$ Oracle, $0.0361$ LPIPS).}
  \label{tab:2d_main}
  \footnotesize
  \setlength{\tabcolsep}{3.4pt}
  \begin{tabular*}{\textwidth}{@{\extracolsep{\fill}}lcccc@{}}
    \toptoprule
    \rowcolor{HeaderBg}
    \shdr\textbf{2D $1024^2$ Route} & \thdr{2D-DCT48 Hub}{($O(N)$, GT / LP)} & \thdr{Pairwise / BiCyc}{($O(N^2)$, GT / LP)} & \thdr{UniLatent ($O(N)$)}{GT (Ora) / LP} & \thdr{Relative Gain}{(PSNR / LPIPS)} \\
    \headmidrule
    FLUX.1 $\to$ DC-AE $32\times$ & 29.60 / --- & 31.80 / .1301 \tref{(BiCyc)} & \textbf{36.35} \tref{(38.50)} / \textbf{.0308} & $+4.55\text{\,dB}$ / $-76\%$ LP \\
    FLUX.1 $\to$ SDXL \tref{(0-shot)} & 32.35 / .138 \tref{(33.41 cal.)} & --- & \textbf{33.33} \tref{(33.63)} / \textbf{.0485} & $-65\%$ LP vs.\ $O(N)$ \\
    DC-AE $32\times$ $\to$ SDXL \tref{(0-shot)} & 31.41 / .174 & --- & \textbf{32.04} \tref{(31.97)} / \textbf{.0674} & $+0.63\text{\,dB}$ / $-61\%$ LP \\
    DC-AE $32\times$ $\to$ FLUX.1 \tref{(0-shot)} & 33.26 / .116 & \textbf{36.50} / \textbf{.0368} \tref{(Pro)} & \second{33.74} \tref{(33.65)} / \second{.0623} & $+0.48\text{\,dB}$ / $-46\%$ LP \\
    SDXL $\to$ FLUX.1 \tref{(0-shot)} & 34.56 / .068 & \textbf{34.70} / .0620 \tref{(Base)} & 34.34 \tref{(34.53)} / \textbf{.0490} & $-21\%$ LP vs.\ PW \\
    SD 2.1 $\to$ FLUX.1 \tref{(0-shot)} & 35.29 / .063 & \textbf{36.73} / \textbf{.0391} \tref{(Pro)} & 33.75 \tref{(33.28)} / \second{.0546} & $-13\%$ LP vs.\ $O(N)$ \\
    FLUX.1 $\to$ SD 2.1 \tref{(0-shot)} & \textbf{35.95} / .058 & --- & 35.37 \tref{(36.38)} / \textbf{.0291} & $-50\%$ LP vs.\ $O(N)$ \\
    \softmid
    \rowcolor{OursBg}
    FLUX.1 $\to$ Wan 2.1 & --- & --- & \textbf{40.54} \tref{(41.68)} / \textbf{.0092} & Near-lossless 2D$\to$3D \\
    \rowcolor{OursBg}
    FLUX.1 $\to$ Wan 2.2 & --- & --- & \textbf{40.01} \tref{(40.62)} / \textbf{.0116} & Near-lossless 2D$\to$3D \\
    \botbottomrule
  \end{tabular*}
\end{table*}

Three refinements eliminate residual artifacts: (i)~\emph{self-cycle noise} ($u{+}\epsilon$, with $p{=}0.35$, $\sigma{=}0.045$; Table~\ref{tab:app_training}) inoculates $f_{\text{dec}}$ against upstream two-hop residuals; (ii)~\emph{source-consistent 2D targets} ($0.8\,z_{\text{rt}} + 0.2\,z_{\text{in}}$) suppress nullspace color jitter; and (iii)~\emph{anti-grid and channel-balanced losses} remove $4\text{px}$ seams on LTX-2.3.

\paragraph{Stage 2: Perceptual Polish, DiT-Norm Guard, and Generator Alignment.}
Stage~2 adds target-decoder perceptual losses (LPIPS~\cite{zhang2018lpips}, DISTS~\cite{ding2022dists}, R3GAN~\cite{huang2024r3gan}) with CMuon~\cite{chen2026cmuon}. Two safeguards protect DiTs: replacing adversarial loss with $0.08\sigma$ DiT-norm on Wan~2.2 stabilizes $5\text{B}$ rollouts, while mixing $28\%$ disjoint $28$-step generator latents ($z_{\text{gen}}$) on MiniMax-H3 closes diffusion shift.

\begin{proposition}[Two-Hop Error Bound \& Self-Cycle Penalty]
\label{prop:twohop}
Let $g_j$ be locally $L_{g_j}$-Lipschitz in $\|\cdot\|_{G_j}$ near $u^*$, with $\varepsilon_{\text{enc},i} = \|f_i(z_i){-}u^*\|_{G_{\text{anc}}}$ and $\varepsilon_{\text{dec},j} = \|g_j(u^*){-}z_j^*\|_{G_j}$. Then: (i)~any zero-shot route $T_{i\to j} = g_j\circ f_i$ obeys $\|T_{i\to j}(z_i){-}z_j^*\|_{G_j} \le \varepsilon_{\text{dec},j} + L_{g_j}\lambda_{\min}(G_{\text{anc}})^{-1/2}\varepsilon_{\text{enc},i}$, bounding amplification tightly for smooth anchors ($\kappa{=}1.6$); and (ii)~self-cycle noise $\epsilon \sim \mathcal{N}(0,\sigma^2 I)$ adds an explicit sensitivity penalty $\sigma^2\|G_j^{1/2}J_{g_j}(u^*)\|_F^2 + O(\sigma^2\varepsilon_{\text{dec},j}{+}\sigma^4)$, contracting $L_{g_j}$ without pairs (Appendix~\ref{app:proofs}).
\end{proposition}

\subsection{Native Cross-Model Compositing in \texorpdfstring{$\mathcal{U}$}{U}}
\label{sec:method_comp}

Because all 2D/3D VAEs share $\mathcal{U}$, latents $z_A \in \mathcal{V}_A$ and $z_B \in \mathcal{V}_B$ (including 2D stills at $T{=}1$ and 3D clips at $T{=}33$) blend under mask $M \in [0,1]^{1 \times T_u \times H_8 \times W_8}$ before one decode to $\mathcal{V}_C$ (Figure~\ref{fig:sc_ucomp}):
\begin{equation}
  \hat{z}_C = g_C \!\Big( M \odot f_A(z_A) + (1 - M) \odot f_B(z_B) \Big).
  \label{eq:compositing}
\end{equation}
Target-space blending ($\tilde{z}_C = M_C \odot T_{A\to C}(z_A) +$ $(1{-}M_C)\odot T_{B\to C}(z_B)$) quantizes seams on coarse $32\times,8\text{f}$ grids and costs $O(M{+}MK)$ decodes; blending in $\mathcal{U}$ at $8\times,4\text{f}$ ($O(M{+}K)$) lifts LTX-2.3 $+0.98$--$+1.16\text{\,dB}$ ($-21\%$ LP) and speeds $K{=}3$ broadcast $1.47\times$/$2.79\times$ vs.\ cached/pairwise (Table~\ref{tab:app_ucomp}).

\section{Experiments}
\label{sec:exp}

\begin{figure*}[t]
  \centering
  \includegraphics[width=\textwidth]{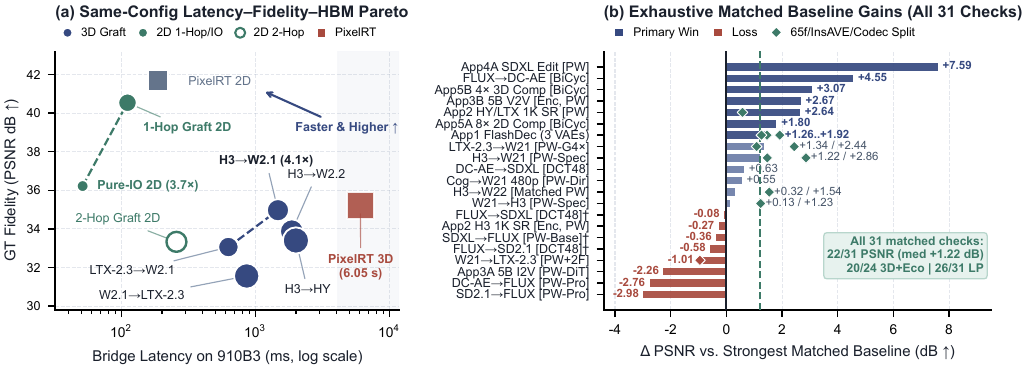}
  \caption{\textbf{Same-configuration Pareto frontier and exhaustive matched gains.} \textbf{(a)}~910B3 latency (log scale), GT PSNR, and peak HBM (area), separating 3D Graft, 2D Pure-IO ($3.7\times$), 2D $1$-hop ($1.69\times$), and $2$-hop Graft ($257\text{\,ms}$). \textbf{(b)}~All $31$ matched checks in Tables~\ref{tab:video_main}--\ref{tab:downstream} vs.\ strongest matched baseline (incl.\ full-budget matched-recipe direct $O(N^2)$ H3$\to$W22; $22/31$ PSNR, med.\ $+1.22\text{\,dB}$; $26/31$ LPIPS; $^\dagger$\,$-21\%$--$65\%$ LPIPS).}
  \label{fig:pareto}
\end{figure*}

\begin{table*}[t]
  \centering
  \renewcommand{\arraystretch}{0.96}
  \caption{\textbf{Pixel-free downstream ecosystem deployment} across six frozen open-weight stacks on one UniLatent substrate (App~1 uses cloud--edge split serving, $0\text{\,MB}$ host trunk on edge; App~6 speeds $K{=}3$ broadcast $1.47\times$ vs.\ cached / $2.79\times$ vs.\ pairwise).}
  \label{tab:downstream}
  \footnotesize
  \setlength{\tabcolsep}{3.0pt}
  \begin{tabular*}{\textwidth}{@{\extracolsep{\fill}}llll@{}}
    \toptoprule
    \rowcolor{HeaderBg}
    \shdr\textbf{Application (Frozen Stack)} & \textbf{Route / Protocol} & \textbf{Matched Baseline} & \textbf{UniLatent ($O(N)$)} \\
    \headmidrule
    \textbf{App 1}: 23\,MB FlashDecoder & H3/HY/LTX $\to$ Flash & 31.44/33.01/31.18\,dB & \textbf{33.36/34.47/32.44} ($414\times$; $2.66\times$ e2e) \\
    \textbf{App 2}: 1K Video SR \textbf{[Enc]} & H3/HY/Cog/LTX & 35.57/34.18/---/32.39 & 35.30/\textbf{36.82/35.63/32.97\,dB} \\
    \rowcolor{OursBg}
    \textbf{App 2}: 1K Video SR \textbf{[Gen]} & 28-step H3-DiT ($6$ clips) & --- & \textbf{30.23\,dB} / SS .934 / tP 39.4 / LP .062 \\
    \softmid
    \textbf{App 3A}: 5B Wan~2.2 I2V & FLUX $\to$ W22 (OOD-8, $24$) & \textbf{22.43\,dB} / LP .146 (0 div.) & 20.17\,dB / .247 (2 div.; Cur.\,22.71) \\
    \textbf{App 3B}: 5B Wan~2.2 V2V \textbf{[Enc]} & H3 $\to$ W22 ($18$ runs) & 29.83\,dB / LP .150 & \textbf{32.50\,dB} / SS .914 / tP 41.1 / \textbf{LP .074} \\
    \rowcolor{OursBg}
    \textbf{App 3B}: 5B Wan~2.2 V2V \textbf{[Gen]} & 28-step H3-DiT ($16$ runs) & 19.88\,dB \tref{(0-[Gen] self-abl.)} & \textbf{26.30\,dB} / \textbf{$R^2{=}.918$} / \textbf{LP .091} \\
    \softmid
    \textbf{App 4A/B}: SDXL $1024^2$ Edit & FLUX/DC-AE $\to$ SDXL & 24.23\,dB Edit & \textbf{31.82/32.03} Edit; 24.81/23.93 Inp. \\
    \textbf{App 4C}: 3D$\to$2D V2V (SD 2.1) & H3/HY/Cog $\to$ SD~2.1 & --- & SS \textbf{.884/.884/.892}, LP .149/.152/.144 \\
    \textbf{App 5}: Latent Compression & $8\times$ 2D / $4\times$ 3D cycle & 31.28 / 27.79\,dB \tref{(BiCyc)} & \textbf{33.08\,dB} ($8\times$ 2D) / \textbf{30.86\,dB} ($4\times$ 3D) \\
    \rowcolor{OursBg}
    \textbf{App 6}: Native $\mathcal{U}$ Comp. & $32\times$ LTX / $8\times$ W21 / 2D+3D & Tgt-Blend: 27.68/26.71 & \textbf{28.66/27.87} (\textbf{1.47/2.79$\times$}); 29.98; .922 \\
    \botbottomrule
  \end{tabular*}
\end{table*}

\subsection{Experimental Setup}
\label{sec:exp_setup}

\paragraph{Splits, Metrics, and Baselines.}
Splits are source-video disjoint and fixed by ID before training (sizes in Appendix~\ref{app:details}). We report PSNR, SSIM, tPSNR, Alex/VGG LPIPS vs.\ ground truth (\textbf{GT}) and target-VAE (\textbf{Oracle}), latency, and memory against our controlled suite (Table~\ref{tab:app_baselines}): $O(N)$ hubs (\emph{Anchor Hub}, \emph{2D-DCT48}), \emph{BiCyc}, and $O(N^2)$ bridges (\emph{PW Spectral/Direct}, \emph{PW Graft-$4\times$}/Pro/Base, \emph{PW+2-Step Flow}, \emph{PW DiT-Norm}, and \emph{Matched-Recipe PW}).

\subsection{3D Video Interoperability and Long-Horizon Extrapolation}
\label{sec:exp_3d}

\paragraph{One Frozen $O(N)$ Hub Beats Pairwise $O(N^2)$ Bridges.}
Across eight $480\text{p}$ video VAEs, UniLatent averages $30.63\text{\,dB}$ PSNR (Figure~\ref{fig:matrices}a) and outperforms dedicated $O(N^2)$ bridges on nearly every route (Table~\ref{tab:video_main}). Gains hold in matched regimes: Pure-IO beats Anchor Hub on H3$\to$W21 ($+0.81\text{\,dB}$), while grafted UniLatent beats PW Graft-$4\times$ on LTX-2.3 $\to$ W21 ($+1.34\text{\,dB}$; VGG LP $.116$ vs.\ $.132$) and PW Spectral on H3$\to$W21 ($+1.22\text{\,dB}$) at $4.12\times$ NPU ($2.47\times$ A800) speedup. Single-pass W21 $\to$ LTX-2.3 beats Compact Graft-$4\times$ ($+2.15\text{\,dB}$), trailing $2$-step flow by $1.01\text{\,dB}$. Decoding into H3 ($28.11\text{\,dB}$ vs.\ $34.97\text{\,dB}$ encoding) reflects the ill-conditioned $17\text{f}$ ViT inverse problem ($545.6\times$ anisotropy); Mochi-1 stays Pure-IO.

\begin{figure*}[t]
  \centering
  \includegraphics[width=\textwidth]{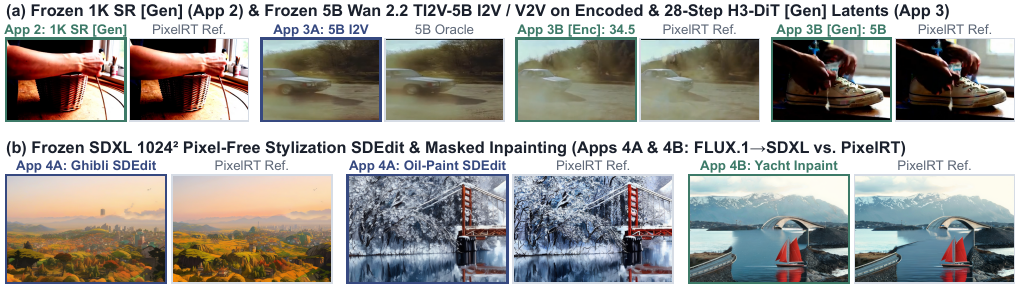}
  \caption{\textbf{Expanded pixel-free generative and editing ecosystem reuse (7 exclusive scenes).} \textbf{(a)}~$28$-step H3-DiT \textbf{[Gen]} $1\text{K}$ SR (App~2) and $5\text{B}$ Wan~2.2 I2V/V2V (App~3A/3B). \textbf{(b)}~SDXL $1024^2$ Ghibli/oil SDEdit and yacht inpainting (App~4A/4B) match PixelRT.}
  \label{fig:ecosystem}
\end{figure*}

\paragraph{Zero-Shot Two-Hop Routing, Full-Budget $O(N^2)$ Control, and Extrapolation.}
Per-VAE LoRA prevents interference in $\mathcal{U}$ on zero-shot two-hop routes (Figures~\ref{fig:sc_temporal}, \ref{fig:qualitative}c). On H3$\to$W22, upgrading a direct $O(N^2)$ bridge with our exact ViT-18 graft, five-phase Ridge, and $2{,}800$-step budget lifts it from $27.90$ to $33.57\text{\,dB}$ (peak at step~$2{,}000$; Stage-2 pixel backprop destabilizes even with DiT-norm), isolating our triad's impact. Without paired (H3, W22) data, zero-shot UniLatent matches and edges this specialist ($+0.32\text{\,dB}$ at $480\text{p}$, $7/12$ clips; $+1.54\text{\,dB}$ at $65\text{f}$; Appendix~\ref{app:details}). Unseen routes stay ghost-free across $46$ clips (Table~\ref{tab:app_perclip}), extrapolating past two $68\text{f}$ beat cycles ($137\text{f}$) with $\le 0.21\text{\,dB}$ drift (Figure~\ref{fig:app_multicycle}).

\subsection{High-Resolution 2D and Cross-Modal Interoperability}
\label{sec:exp_2d}

\begin{figure}[t]
  \centering
  \includegraphics[width=\linewidth]{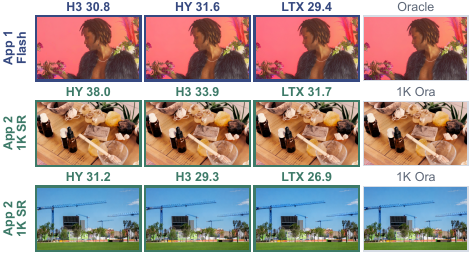}
  \caption{\textbf{Pixel-free edge decoding and $1\text{K}$ video SR (3 exclusive scenes).} App~1 $23\,\text{MB}$ FlashDecoder (top; edge holds only $23\,\text{MB}$) and App~2 UltraFlash $1\text{K}$ SR (middle/bottom; up to $38.0\text{\,dB}$) match target oracles cleanly across three codecs.}
  \label{fig:sc_apps}
\end{figure}

Across thirty $1024^2$ routes, the frozen backbone averages $36.15\text{\,dB}$ GT PSNR (Figure~\ref{fig:matrices}b). Across all forty cross-modal $2\text{D}\!\leftrightarrow\!3\text{D}$ routes on causal $t{=}0$ frames ($116$ unique pairs; Table~\ref{tab:app_crossmodal}), non-anchor routes average $32.09\text{\,dB}$ ($3\text{D}\!\to\!2\text{D}$) and $30.02\text{\,dB}$ ($2\text{D}\!\to\!3\text{D}$). FLUX.1$\to$W21 hits $40.54\text{\,dB}$ on OOD-HR (within $0.70\text{\,dB}$ of PixelRT on Curated-$16$; Table~\ref{tab:app_curated2d}), FLUX.1$\to$DC-AE~$32\times$ beats BiCyc by $+4.55\text{\,dB}$ (Table~\ref{tab:2d_main}), and grafting cuts LPIPS on every route vs.\ 2D-DCT48 (Figures~\ref{fig:sc_2d}, \ref{fig:qualitative}a); PW Pro into FLUX.1 trades $O(N)$ modularity for paired PSNR.

\subsection{Pixel-Free Downstream Ecosystem Deployment}
\label{sec:exp_apps}

\begin{table}[t]
  \centering
  \renewcommand{\arraystretch}{0.92}
  \caption{\textbf{Controlled mechanism ablations} (Table~\ref{tab:app_w3}) isolating phase prior, pullback, frozen+LoRA vs.\ scratch, and Pareto ($f_{0\text{--}8}$: early PSNR; tP: temporal PSNR; HY: $\text{flow}_{\text{mag}}\downarrow$).}
  \label{tab:ablations}
  \footnotesize
  \setlength{\tabcolsep}{3.0pt}
  \begin{tabular*}{\linewidth}{@{\extracolsep{\fill}}lcc@{}}
    \toptoprule
    \rowcolor{HeaderBg}
    \shdr\textbf{Controlled Variant} & \textbf{Primary} & \textbf{Secondary / Cost} \\
    \headmidrule
    \multicolumn{3}{@{}l}{\textit{1. Phase Prior (480p H3$\to$W21 S1, $17\text{f}\!\leftrightarrow\!4\text{f}$)}} \\
    No Prior (Random) & 21.39 / .310 & $f_{0\text{--}8}$ 20.5 / tP 33.6 \\
    $R{=}1$ Pooled Ridge & 28.85 / .100 & $f_{0\text{--}8}$ 26.2 / tP 35.3 \\
    \rowcolor{OursBg}
    \textbf{Multi-Phase (Ours)} & \textbf{31.75 / .050} & \textbf{30.3 / tP 40.0} \\
    \softmid
    \multicolumn{3}{@{}l}{\textit{2. Pullback (480p W21$\to$H3 S1, $545.6\times$ aniso.)}} \\
    Isotropic MSE & 22.77 / .217 & $f_{0\text{--}8}$ 20.8 / tP 31.7 \\
    Channel-Diag Only & 24.19 / .202 & $f_{0\text{--}8}$ 23.4 / tP 32.7 \\
    \rowcolor{OursBg}
    \textbf{Full 3D-FFT (Ours)} & \textbf{24.66 / .196} & \textbf{24.1 / tP 33.3} \\
    \softmid
    \multicolumn{3}{@{}l}{\textit{3. Backbone Attribution (Graft / 65f / Few-Shot)}} \\
    Cold-Start (27.3M) & 31.79 / .934 & 65f 28.25 / HY .189 \\
    Small Scratch (8.2M) & 31.70 / .932 & 65f 28.05 / copy \\
    Rand.\ Frozen+LoRA & \textbf{31.86} / .932 & Dec 24.56 / shared \\
    \rowcolor{OursBg}
    \textbf{Pre.\ Frozen+LoRA} & 31.75 / \textbf{.937} & \textbf{65f 28.22 / HY .134} \\
    \softmid
    \multicolumn{3}{@{}l}{\textit{4. Self-Cycle ($\to$SDXL) \& Graft Pareto (2D / 480p H3)}} \\
    Self-Cycle ($p{=}0/.35$) & F: 31.81/\textbf{33.33} & D: 31.08/\textbf{32.04} \\
    Pure-IO (Dec.-Free) & 31.88 / .105 & 28.93 (\textbf{184ms, 32.8$\times$}) \\
    \rowcolor{OursBg}
    \textbf{Full Graft (Ours)} & \textbf{36.15 / .036} & \textbf{34.97} (1469ms, 4.1$\times$) \\
    \botbottomrule
  \end{tabular*}
\end{table}

\paragraph{Frozen Ecosystem Reuse Across Six Applications.}
Table~\ref{tab:downstream} evaluates six unmodified stacks. Under cloud--edge split serving (server maps $f_i$ into $\mathcal{U}$; edge holds $23\,\text{MB}$ with zero host trunk), FlashDecoder~\cite{zhu2026flashvaed} (App~1) and UltraFlash $1\text{K}$ SR~\cite{huang2026ultraflash} (App~2; Figure~\ref{fig:sc_apps}) beat pairwise bridges by up to $+1.92$ and $+2.64\text{\,dB}$. Finally, $\mathcal{U}$-chaining beats BiCyc (App~5; Figure~\ref{fig:sc_ucomp}), leads SDXL editing (App~4A) by $+7.59\text{\,dB}$ with higher CLIP-T than Oracle (Figure~\ref{fig:ecosystem}b), drives SD~2.1 V2V, and lifts $32\times$ LTX-2.3 compositing (Table~\ref{tab:app_ucomp}).

\paragraph{Generator Off-Manifold Shift (\textbf{[Gen]}) and Trajectory Validity.}
Audits on genuine diffusion latents (Table~\ref{tab:app_genshift}) reveal a clear anisotropy scaling law. On well-conditioned codecs, strictly encoder-only adapters (zero \textbf{[Gen]} data) transfer nearly losslessly: SDXL~1.0 shifts only $-0.13$ to $-0.31\text{\,dB}$, and $16\times$ $5\text{B}$ Wan~2.2 shifts $-0.63$/$-0.33\text{\,dB}$ (lower LPIPS on \textbf{[Gen]}; $<1.8\%$ RGB DC bias, $<1.4/255$, matching 2D-FFT low/mid/high energy $28.3/29.6/42.1\%$ vs.\ $29.5/29.8/40.8\%$). Only $545.6\times$-anisotropic MiniMax-H3 drifts off-manifold, closed by $72$ \textbf{[Gen]} clips ($+6.42\text{\,dB}$ in $5\text{B}$ V2V; Figure~\ref{fig:ecosystem}a). On $24$-step I2V (App~3A), OOD-HR-$8$ shows $2/24$ reference shifts (Table~\ref{tab:downstream}), while Curated-$8$ OpenCLIP ($0/24$ $<14\text{\,dB}$; Table~\ref{tab:app_clip}) verifies matched prompt adherence and higher temporal coherence than PixelRT.

\subsection{Diagnostic Ablations and Pareto}
\label{sec:exp_ablations}

\paragraph{Controlled Mechanism Attribution.}
Tables~\ref{tab:ablations}, \ref{tab:app_w3}, and~\ref{tab:app_w1_compact} isolate every factor across $28$ runs. Phase cores ($+10.36\text{\,dB}$) and 3D-FFT pullback ($+1.89\text{\,dB}$, Proposition~\ref{prop:pullback}) drive fidelity. Across three unseen Pure-IO suites (Table~\ref{tab:app_w1_compact}), compact $r{=}16$ LoRA ($4.28\text{M}$/VAE; $105.3\text{M}$ total vs.\ $194.3\text{M}$ small scratch, $1.85\times$ smaller) beats small scratch on every decoding suite ($3/3$ best LPIPS/$R^2$, $+0.61\text{\,dB}$ vs.\ $W_{\text{rand}}$ on W21$\to$FLUX, $-15.1\%$ HY drift), while $W_{\text{rand}}$ edges $W_0$ on encoding---confirming $\mathcal{B}_\Theta$ acts as a wide sharing scaffold with decoding/warp regularization from $W_0$. Strict three-rule defaults across three regimes beat $O(N^2)$ PW Graft-$4\times$ on LTX-2.3$\to$W21 ($31.94$ vs.\ $31.72\text{\,dB}$), stay within $0.40$--$0.70\text{\,dB}$ on Curated-$16$ FLUX$\leftrightarrow$W21 (LP $.059$ vs.\ $.074$), and reach $28.25\text{\,dB}$ on $32\times$ W21$\to$LTX-2.3 decoding (polish $+3.31\text{\,dB}$).

\paragraph{Truncated Graft Compute, Hot-Swap Serving, and Decoding Asymmetry.}
PyTorch FLOP accounting (Table~\ref{tab:app_params}) shows mid-hierarchy grafting touches $46\%$--$89\%$ of host parameters yet executes only \textbf{$11.5\%$--$44.2\%$ of full pixel-VAE FLOPs}---skipping $55.8\%$--$88.5\%$ of pixel-side compute (Wan~2.1 decode runs $5.1\%$; MiniMax-H3 runs $20.9\%$ with $2.42\text{\,GB}$ active weights vs.\ $5.21\text{\,GB}$ full). Dynamically folding LoRA into one shared $53.98\text{M}$ base takes $8.01\text{\,ms}$/half on 910B3 and $1.86$--$2.08\text{\,ms}$/half on A800 ($<0.2\%$ of a $480\text{p}$ bridge). Finally, the MiniMax-H3 encoding-vs.-decoding gap ($34.97$ vs.\ $28.11\text{\,dB}$; $23.03\text{\,dB}$ at $65\text{f}$) reflects the ill-posed inverse map into a $545.6\times$-anisotropic $17\text{f}$ ViT manifold, mirroring why optional Wide/Anti-Grid polish concentrates its $+3.31\text{\,dB}$ gain on $32\times$ $128$-ch decoding.

\paragraph{Self-Cycles, Pareto Frontier, and Full Tally.}
Self-cycle noise lifts two-hop SDXL routing $+1.52\text{\,dB}$ (confirming Proposition~\ref{prop:twohop}). Grafting spans a clean Pareto frontier on 910B3/A800 (Figure~\ref{fig:pareto}a; Table~\ref{tab:app_sameconfig}): Pure-IO speeds video up to $32.8\times$ ($18.97\times$ A800) and all 2D routes without host trunks, while Full Graft speeds all 3D routes ($1.98$--$4.12\times$ NPU; $1.69$--$2.47\times$ A800, $-7.3\text{\,GB}$ VRAM) and 2D $1$-hop $1.69\times$ ($2.17\times$ A800), adding $+6.04\text{\,dB}$ on H3 and $+4.27\text{\,dB}$ across 2D. Across $31$ checks (Tables~\ref{tab:video_main}--\ref{tab:downstream}), UniLatent wins $22$ by PSNR (med.\ $+1.22\text{\,dB}$; $20/24$ 3D+Eco) and $26$ by LPIPS (Figure~\ref{fig:pareto}b).

\section{Conclusion}
\label{sec:conclusion}

We presented \textbf{UniLatent}, a canonical-space $O(N)$ hub unifying thirteen 2D/3D VAEs via anchor-only onboarding without non-anchor pairs. Phase cores, symmetric grafting, offline 3D-FFT pullback, and mergeable LoRA ($3.14\times$ backbone / $1.68\times$ total; $1.85\times$ below small standalone scratch at compact rank) compose $144$ routes ($116$ evaluated), matching $O(N^2)$ bridges while speeding video and $\mathcal{U}$-compositing on NPU/A800. Propositions~\ref{prop:pullback}--\ref{prop:twohop} establish unbiased pullback convergence and two-hop contraction under self-cycle noise (limitations in Appendix~\ref{app:limitations}).

\clearpage
{\fontsize{7.8}{8.95}\selectfont
\setlength{\bibsep}{0.65pt plus 0.2pt}
\bibliography{references}

@inproceedings{rombach2022ldm,
  title={High-Resolution Image Synthesis with Latent Diffusion Models},
  author={Rombach, Robin and Blattmann, Andreas and Lorenz, Dominik and Esser, Patrick and Ommer, Bj{\"o}rn},
  booktitle={Proceedings of the IEEE/CVF Conference on Computer Vision and Pattern Recognition (CVPR)},
  pages={10684--10695},
  year={2022}
}

@inproceedings{podell2024sdxl,
  title={{SDXL}: Improving Latent Diffusion Models for High-Resolution Image Synthesis},
  author={Podell, Dustin and English, Zion and Lacey, Kyle and Blattmann, Andreas and Dockhorn, Tim and M{\"u}ller, Jonas and Penna, Joe and Rombach, Robin},
  booktitle={International Conference on Learning Representations (ICLR)},
  year={2024}
}

@inproceedings{chen2025dcae,
  title={Deep Compression Autoencoder for Efficient High-Resolution Diffusion Models},
  author={Chen, Junyu and Cai, Han and Chen, Junsong and Xie, Enze and Yang, Shang and Tang, Haotian and Li, Muyang and Lu, Yao and Han, Song},
  booktitle={International Conference on Learning Representations (ICLR)},
  year={2025}
}

@article{wan2025wan,
  title={Wan: Open and Advanced Large-Scale Video Generative Models},
  author={{Team Wan} and Wang, Ang and Ai, Baole and Wen, Bin and Mao, Chaojie and Xie, Chen-Wei and Chen, Di and Yu, Feiwu and Zhao, Haiming and Yang, Jianxiao and others},
  journal={arXiv preprint arXiv:2503.20314},
  year={2025}
}

@inproceedings{yang2025cogvideox,
  title={{CogVideoX}: Text-to-Video Diffusion Models with An Expert Transformer},
  author={Yang, Zhuoyi and Teng, Jiayan and Zheng, Wendi and Ding, Ming and Huang, Shiyu and Xu, Jiazheng and Yang, Yuanming and Hong, Wenyi and Zhang, Xiaohan and Feng, Guanyu and Yin, Da and Zhang, Yuxuan and Wang, Weihan and Cheng, Yean and Xu, Bin and Gu, Xiaotao and Dong, Yuxiao and Tang, Jie},
  booktitle={International Conference on Learning Representations (ICLR)},
  year={2025}
}

@misc{bfl2024flux,
  title={{FLUX.1}: Open-Weight Rectified Flow Transformer for Text-to-Image Generation},
  author={{Black Forest Labs}},
  howpublished={\url{https://github.com/black-forest-labs/flux}},
  year={2024}
}

@inproceedings{kingma2014vae,
  title={Auto-Encoding Variational Bayes},
  author={Kingma, Diederik P. and Welling, Max},
  booktitle={International Conference on Learning Representations (ICLR)},
  year={2014}
}

@inproceedings{esser2021taming,
  title={Taming Transformers for High-Resolution Image Synthesis},
  author={Esser, Patrick and Rombach, Robin and Ommer, Bj{\"o}rn},
  booktitle={Proceedings of the IEEE/CVF Conference on Computer Vision and Pattern Recognition (CVPR)},
  pages={12873--12883},
  year={2021}
}

@inproceedings{hu2022lora,
  title={{LoRA}: Low-Rank Adaptation of Large Language Models},
  author={Hu, Edward J. and Shen, Yelong and Wallis, Phillip and Allen-Zhu, Zeyuan and Li, Yuanzhi and Wang, Shean and Wang, Lu and Chen, Weizhu},
  booktitle={International Conference on Learning Representations (ICLR)},
  year={2022}
}

@inproceedings{zhang2018lpips,
  title={The Unreasonable Effectiveness of Deep Features as a Perceptual Metric},
  author={Zhang, Richard and Isola, Phillip and Efros, Alexei A. and Shechtman, Eli and Wang, Oliver},
  booktitle={Proceedings of the IEEE/CVF Conference on Computer Vision and Pattern Recognition (CVPR)},
  pages={586--595},
  year={2018}
}

@inproceedings{blau2018perception,
  title={The Perception-Distortion Tradeoff},
  author={Blau, Yochai and Michaeli, Tomer},
  booktitle={Proceedings of the IEEE/CVF Conference on Computer Vision and Pattern Recognition (CVPR)},
  pages={6228--6237},
  year={2018}
}

@inproceedings{lenc2015understanding,
  title={Understanding Image Representations by Measuring Their Equivariance and Equivalence},
  author={Lenc, Karel and Vedaldi, Andrea},
  booktitle={Proceedings of the IEEE/CVF Conference on Computer Vision and Pattern Recognition (CVPR)},
  pages={991--999},
  year={2015}
}

@inproceedings{bansal2021stitching,
  title={Revisiting Model Stitching to Compare Neural Representations},
  author={Bansal, Yamini and Nakkiran, Preetum and Barak, Boaz},
  booktitle={Advances in Neural Information Processing Systems (NeurIPS)},
  volume={34},
  pages={225--236},
  year={2021}
}

@inproceedings{moschella2023relative,
  title={Relative Representations Enable Zero-Shot Latent Space Communication},
  author={Moschella, Luca and Maiorca, Valentino and Fumero, Marco and Norelli, Antonio and Locatello, Francesco and Rodol{\`a}, Emanuele},
  booktitle={International Conference on Learning Representations (ICLR)},
  year={2023}
}

@inproceedings{kornblith2019cka,
  title={Similarity of Neural Network Representations Revisited},
  author={Kornblith, Simon and Norouzi, Mohammad and Lee, Honglak and Hinton, Geoffrey},
  booktitle={International Conference on Machine Learning (ICML)},
  pages={3519--3529},
  year={2019}
}

@inproceedings{arvanitidis2018latent,
  title={Latent Space Oddity: On the Curvature of Deep Generative Models},
  author={Arvanitidis, Georgios and Hansen, Lars Kai and Hauberg, S{\o}ren},
  booktitle={International Conference on Learning Representations (ICLR)},
  year={2018}
}

@inproceedings{liu2023rectified,
  title={Flow Straight and Fast: Learning to Generate and Transfer Data with Rectified Flow},
  author={Liu, Xingchao and Gong, Chengyue and Liu, Qiang},
  booktitle={International Conference on Learning Representations (ICLR)},
  year={2023}
}

@inproceedings{lipman2023flow,
  title={Flow Matching for Generative Modeling},
  author={Lipman, Yaron and Chen, Ricky T. Q. and Ben-Hamu, Heli and Nickel, Maximilian and Le, Matt},
  booktitle={International Conference on Learning Representations (ICLR)},
  year={2023}
}

@article{su2024roformer,
  title={{RoFormer}: Enhanced Transformer with Rotary Position Embedding},
  author={Su, Jianlin and Ahmed, Murtadha and Lu, Yu and Pan, Shengfeng and Bo, Wen and Liu, Yunfeng},
  journal={Neurocomputing},
  volume={568},
  pages={127063},
  year={2024}
}

@inproceedings{peebles2023dit,
  title={Scalable Diffusion Models with Transformers},
  author={Peebles, William and Xie, Saining},
  booktitle={Proceedings of the IEEE/CVF International Conference on Computer Vision (ICCV)},
  pages={4195--4205},
  year={2023}
}

@article{ahmed1974dct,
  title={Discrete Cosine Transform},
  author={Ahmed, Nasir and Natarajan, T. and Rao, Kamisetty R.},
  journal={IEEE Transactions on Computers},
  volume={C-23},
  number={1},
  pages={90--93},
  year={1974}
}

@inproceedings{yu2024magvit2,
  title={Language Model Beats Diffusion -- Tokenizer is Key to Visual Generation},
  author={Yu, Lijun and Lezama, Jos{\'e} and Gundavarapu, Nitesh B. and Versari, Luca and Sohn, Kihyuk and Minnen, David and Cheng, Yong and Birodkar, Vighnesh and Gupta, Agrim and Gu, Xiuye and Hauptmann, Alexander G. and others},
  booktitle={International Conference on Learning Representations (ICLR)},
  year={2024}
}

@inproceedings{meng2022sdedit,
  title={{SDEdit}: Guided Image Synthesis and Editing with Stochastic Differential Equations},
  author={Meng, Chenlin and He, Yutong and Song, Yang and Song, Jiaming and Wu, Jiajun and Zhu, Jun-Yan and Ermon, Stefano},
  booktitle={International Conference on Learning Representations (ICLR)},
  year={2022}
}

@inproceedings{huang2024r3gan,
  title={The {GAN} is Dead; Long Live the {GAN}! A Modern {GAN} Baseline},
  author={Huang, Yiwen and Gokaslan, Aaron and Kuleshov, Volodymyr and Tompkin, James},
  booktitle={Advances in Neural Information Processing Systems (NeurIPS)},
  year={2024}
}

@inproceedings{kouzelis2025eqvae,
  title={{EQ-VAE}: Equivariance Regularized Latent Space for Improved Generative Image Modeling},
  author={Kouzelis, Theodoros and Kakogeorgiou, Ioannis and Gidaris, Spyros and Komodakis, Nikos},
  booktitle={International Conference on Machine Learning (ICML)},
  year={2025}
}

@inproceedings{leng2025repae,
  title={{REPA-E}: Unlocking {VAE} for End-to-End Tuning with Latent Diffusion Transformers},
  author={Leng, Xingjian and Singh, Jaskirat and Hou, Yunzhong and Xing, Zhenchang and Xie, Saining and Zheng, Liang},
  booktitle={Proceedings of the IEEE/CVF International Conference on Computer Vision (ICCV)},
  year={2025}
}

@inproceedings{zhu2017cyclegan,
  title={Unpaired Image-to-Image Translation Using Cycle-Consistent Adversarial Networks},
  author={Zhu, Jun-Yan and Park, Taesung and Isola, Phillip and Efros, Alexei A.},
  booktitle={Proceedings of the IEEE International Conference on Computer Vision (ICCV)},
  year={2017}
}

@inproceedings{chen2026cmuon,
  title={{CMuon}: Accelerating and Stabilizing Diffusion Transformer Training via Chunked Momentum Orthogonalization},
  author={Chen, Chuyan and Sun, Peng and Yuan, Kun},
  booktitle={European Conference on Computer Vision (ECCV)},
  year={2026},
  note={arXiv:2608.02502}
}

@article{hacohen2025ltxvideo,
  title={{LTX-Video}: Realtime Video Latent Diffusion},
  author={HaCohen, Yoav and Chiprut, Nisan and Brazowski, Benny and Shalem, Daniel and Moshe, Dudu and Richardson, Eitan and Levin, Eran and Shiran, Guy and Zabari, Nir and Gordon, Ori and Panet, Poriya and Weissbuch, Sapir and Kulikov, Victor and Bitterman, Yaki and Melumian, Zeev and Bibi, Ofir},
  journal={arXiv preprint arXiv:2501.00103},
  year={2025}
}

@article{hacohen2026ltx2,
  title={{LTX-2}: Efficient Joint Audio-Visual Foundation Model},
  author={HaCohen, Yoav and Brazowski, Benny and Chiprut, Nisan and others},
  journal={arXiv preprint arXiv:2601.03233},
  year={2026}
}

@article{kong2024hunyuanvideo,
  title={{HunyuanVideo}: A Systematic Framework for Large Video Generative Models},
  author={Kong, Weijie and Tian, Qi and Zhang, Zijian and Min, Rox and Dai, Zuozhuo and Zhou, Jin and Xiong, Jiangfeng and Li, Xin and Wu, Bo and Zhang, Jianwei and others},
  journal={arXiv preprint arXiv:2412.03603},
  year={2024}
}

@misc{genmo2024mochi1,
  title={{Mochi 1}: Open-Weight Video Generation Model with Asymmetric Diffusion Transformer},
  author={{Genmo Team}},
  howpublished={\url{https://github.com/genmoai}},
  year={2024}
}

@inproceedings{zhang2019blurpool,
  title={Making Convolutional Networks Shift-Invariant Again},
  author={Zhang, Richard},
  booktitle={International Conference on Machine Learning (ICML)},
  volume={97},
  pages={7324--7334},
  year={2019}
}

@article{ding2022dists,
  title={Image Quality Assessment: Unifying Structure and Texture Similarity},
  author={Ding, Keyan and Ma, Kede and Wang, Shiqi and Simoncelli, Eero P.},
  journal={IEEE Transactions on Pattern Analysis and Machine Intelligence (TPAMI)},
  volume={44},
  number={5},
  pages={2567--2581},
  year={2022}
}

@inproceedings{nguyen2026crossspace,
  title={{Cross-Space Distillation}: Teaching One-Step Students with Modern Diffusion Teachers},
  author={Nguyen, Anh and Nguyen, Ngan and Vu, Duc and Dao, Trung and Nguyen, Viet and Dao, Quan and Nguyen, Kien and Tran, Chi and Nguyen, Phong and Nguyen, Khoi and Pham, Cuong and Metaxas, Dimitris and Patel, Vishal M. and Tran, Anh},
  booktitle={European Conference on Computer Vision (ECCV)},
  year={2026},
  note={arXiv:2606.32020}
}

@misc{minimax2026h3,
  title={{MiniMax-H3}: Open-Weight Omni-Modal Video Generation Model},
  author={{MiniMax Team}},
  howpublished={\url{https://huggingface.co/MiniMaxAI/MiniMax-H3}},
  year={2026}
}

@misc{lightricks2026ltx23,
  title={{LTX-2.3}: Open-Weights Audio-Video Foundation Model},
  author={{Lightricks}},
  howpublished={\url{https://huggingface.co/Lightricks/LTX-2.3}},
  year={2026}
}

@inproceedings{zhu2026flashvaed,
  title={{Flash-VAED}: Plug-and-Play {VAE} Decoders for Efficient Video Generation},
  author={Zhu, Lunjie and Huang, Yushi and Ge, Xingtong and Xue, Yufei and Liu, Zhening and Zhang, Yumeng and Lin, Zehong and Zhang, Jun},
  booktitle={International Conference on Machine Learning (ICML)},
  year={2026},
  note={arXiv:2602.19161}
}

@article{huang2026ultraflash,
  title={{Ultra Flash}: Scaling Real-Time Streaming Video Generation to High Resolutions},
  author={Huang, Jie and Lu, Xin and Fan, Zihao and Ma, Xiaoxiao and Zhuang, Jun-hao and Li, Yuming and Xue, Zeyue and Fu, Siming and Li, Haoran and Zhong, Mingchen and others},
  journal={arXiv preprint arXiv:2606.09150},
  year={2026}
}

@inproceedings{he2025buff,
  title={{BUFF}: Bayesian Uncertainty Guided Diffusion Probabilistic Model for Single Image Super-Resolution},
  author={He, Zihao and Zhang, Shengchuan and Hu, Runze and Shen, Yunhang and Zhang, Yan},
  booktitle={Proceedings of the AAAI Conference on Artificial Intelligence (AAAI)},
  year={2025},
  note={arXiv:2504.03490}
}

@inproceedings{he2026bend,
  title={Bend the Basics: Degradation-Aware Deformable Tokenization for All-in-One Image Restoration},
  author={He, Zihao and Wu, Yunfeng and Wang, Xinchao and Liu, Songhua},
  booktitle={International Conference on Machine Learning (ICML)},
  year={2026},
  note={arXiv:2608.06832}
}

@inproceedings{he2026form,
  title={Flow-Map Distillation on Relation Manifolds for Image Restoration},
  author={He, Zihao and Liu, Songhua},
  booktitle={Proceedings of the ACM International Conference on Multimedia (ACM MM)},
  year={2026},
  note={arXiv:2608.05769}
}

@article{he2026omnih3img,
  title={{Omni-H3-Image}: Constrained Foundation Priors Usher in a New Era of All-in-One Blind Image Restoration},
  author={He, Zihao and Liu, Songhua},
  journal={arXiv preprint arXiv:2611.28836},
  year={2026}
}

@article{he2026omnih3av,
  title={{Omni-H3-AV}: Scaling Universal Audio-Video Restoration to Infinite Horizons},
  author={He, Zihao and Liu, Songhua},
  journal={arXiv preprint arXiv:2612.10365},
  year={2026}
}
\bibliographystyle{plainnat}
}

%%%%%%%%%%%%%%%%%%%%%%%%%%%%%%%%%%%%%%%%%%%%%%%%%%%%%%%%%%%%%%%%%%%%%%%%%%%%%%%
% APPENDIX (stays crisp two-column with full-width table*/figure* for uniform density)
%%%%%%%%%%%%%%%%%%%%%%%%%%%%%%%%%%%%%%%%%%%%%%%%%%%%%%%%%%%%%%%%%%%%%%%%%%%%%%%
\clearpage
\appendix

\section{Limitations and Boundary Conditions}
\label{app:limitations}

We document five concrete boundary conditions observed across our thirteen-VAE evaluation:
\begin{enumerate}
  \item \textbf{Single-Pass $O(N)$ vs.\ Iterative Diffusion Refinement on $32\times$ Causal-Lag Video Targets.} On Wan~2.1$\to$LTX-2.3 ($8\times,4\text{f} \to 32\times,8\text{f}$), single-pass UniLatent achieves $31.56\text{\,dB}$ GT ($32.26\text{\,dB}$ Oracle) and $32.13\text{\,dB}$ on fast-motion Clip~05, narrowing the gap to a pairwise Graft-$4\times$ bridge augmented with $2$-step rectified-flow refinement ($32.57\text{\,dB}$) to $1.01\text{\,dB}$ without iterative denoising overhead. Adding an optional lightweight flow head in $\mathcal{U}$ could recover this final decibel when extra latency is acceptable.
  \item \textbf{Two-Hop Anchor Ceiling vs.\ Direct $1024^2$ Pairwise Bridges.} Routing extreme $32\times$ or $4$-channel 2D codecs (DC-AE~$32\times$, SD~2.1) into FLUX.1 via the Wan~2.1 anchor yields superior perceptual LPIPS relative to analytical $O(N)$ hubs, yet trails dedicated Pairwise Direct Pro models ($36.50$/$36.73\text{\,dB}$) that bypass the intermediate anchor and train directly on paired $1024^2$ images.
  \item \textbf{Multi-Step Diffusion Trajectory Sensitivity on Two-Hop 5B I2V Conditioning.} On frozen $5\text{B}$ Wan~2.2 TI2V-5B image-to-video (App~3A; $24$ denoising steps, $\text{CFG}{=}5.0$, identical prompt and initial noise across $8$ scenes $\times$ $3$ seeds), two-hop FLUX.1$\to$Wan~2.2 conditioning achieves high first-frame fidelity ($38.01\text{\,dB}$, $0.0156$ Alex-LPIPS, zero NaN/norm explosion) on the primary OOD-HR-$8$ split (Table~\ref{tab:downstream}: $20.17\text{\,dB}$ PSNR, $0.790$ SSIM, $29.72\text{\,dB}$ tPSNR, $0.247$ Alex-LPIPS vs.\ $22.43\text{\,dB}$ / $0.146$ for a pairwise DiT-norm specialist), and $22.71\text{\,dB}$ / $0.088$ LPIPS ($0/24$ $<14\text{\,dB}$) on the independent Curated-$8$ OpenCLIP audit split (Table~\ref{tab:app_clip}). Here, the $2/24$ flagged OOD-HR-$8$ rollouts ($\text{PSNR}_{\text{vs.\ PixelRT}} < 14.0\text{\,dB}$ under fixed seed/prompt) reflect \emph{reference-trajectory divergence} amplified by $24$-step CFG on subtle initial-latent differences (rather than non-finite activation collapse or broken conditioning); distinguishing trajectory consistency from visual validity highlights direct DiT-trajectory alignment for 2D$\to$3D conditioning as valuable future work.
  \item \textbf{Pure-Latent Outlier Codec (Mochi-1) and 2D Graft Latency.} To avoid decoder-side artifacts in Mochi-1, we keep Mochi-1 in Pure-IO mode ($23.02\text{\,dB}$ to Wan~2.1), leaving it below grafted video codecs. Additionally, while Pure-IO accelerates all 2D $1024^2$ bridges ($1.16\times$--$3.68\times$ on 910B3; $2.81\times$--$6.69\times$ on A800) and Full Symmetric Graft accelerates all 3D $480\text{p}$ bridges ($1.98\times$--$4.12\times$), executing two-hop mid-hierarchy trunks on 2D $1024^2$ images adds trunk compute ($257$--$340\text{\,ms}$ vs.\ $145$--$163\text{\,ms}$ PixelRT on 910B3; $214$ vs.\ $161\text{\,ms}$ on A800), making Pure-IO preferable when strict 2D latency budgets dominate.
  \item \textbf{Anchor Selection Sensitivity and Onboarding Automation.} All thirteen codecs route through a fixed Wan~2.1 anchor ($16$-ch, $8\times,4\text{f}$); evaluating alternative anchors (e.g., a higher-bandwidth 2D-first or $16\times$ video hub) and automating graft-layer discovery via neural architecture search when onboarding unseen future codecs remain important directions for future work.
\end{enumerate}

\section{Proofs of Theoretical Propositions}
\label{app:proofs}

\begin{proof}[Proof of Proposition~\ref{prop:pullback}]
Let $F_k = \Psi \circ D_k : \mathbb{R}^{d_k} \to \mathbb{R}^m$ be $C^2$-smooth around $z \in \mathbb{R}^{d_k}$, with Jacobian $J_k(z) = \partial F_k(z)/\partial z \in \mathbb{R}^{m \times d_k}$ and pullback Gram matrix $H_k(z) = J_k(z)^\top J_k(z) \succeq 0$. For a small latent perturbation $\delta \in \mathbb{R}^{d_k}$, first-order Taylor expansion gives the induced perceptual distortion $\|F_k(z{+}\delta) - F_k(z)\|_2^2 = \|J_k(z)\delta\|_2^2 + O(\|\delta\|_2^3) = \delta^\top H_k(z)\,\delta + O(\|\delta\|_2^3)$.

\textbf{(i) Unbiasedness and Frequency-Domain Reality.}
For i.i.d.\ Rademacher probes $v_j \sim \operatorname{Unif}(\{\pm 1\}^m)$, we have $\mathbb{E}[v_j v_j^\top] = I_m$. Setting $g_j = J_k(z)^\top v_j$, the empirical Gram estimator $\widehat{H}_K(z) = \frac{1}{K}\sum_{j=1}^K g_j g_j^\top$ satisfies
\begin{equation}
  \mathbb{E}_{v}\!\big[\widehat{H}_K(z)\big] = J_k(z)^\top \mathbb{E}_v[v_1 v_1^\top] J_k(z) = J_k(z)^\top J_k(z) = H_k(z).
\end{equation}
Let $\mathcal{F}$ denote the unitary 2D/3D DFT applied per latent channel ($\mathcal{F}^*\mathcal{F} = I$), with $\hat{\delta} = (\mathcal{F}\otimes I_{C_k})\delta$ and $\hat{g}_j = (\mathcal{F}\otimes I_{C_k})g_j$. By Parseval's theorem, $\mathbb{E}_{z,v}[\|J_k(z)\delta\|_2^2] = \hat{\delta}^*\,\mathbb{E}_{z,v}[\hat{g}\hat{g}^*]\,\hat{\delta}$. Under convolutional shift-invariance (so distinct spatial-temporal frequencies $\omega \neq \omega'$ decouple in expectation: $\mathbb{E}_{z,v}[\hat{g}(\omega)\hat{g}(\omega')^*] = 0$), the expected pullback operator block-diagonalizes across frequencies into $C_k \times C_k$ Hermitian PSD matrices $S_k(\omega) = \mathbb{E}_{z,v}[\hat{g}(\omega)\hat{g}(\omega)^*]$. Decomposing $\hat{g}(\omega) = a(\omega) + i b(\omega)$ gives
\begin{equation}
\begin{aligned}
  S_k(\omega) &= \mathbb{E}\big[a(\omega)a(\omega)^\top + b(\omega)b(\omega)^\top\big] \\
  &\quad + i\,\mathbb{E}\big[b(\omega)a(\omega)^\top - a(\omega)b(\omega)^\top\big].
\end{aligned}
\end{equation}
Because each radial frequency bin $b$ is closed under spatial-temporal reflection ($\omega \mapsto -\omega$, under which real-signal conjugates obey $a(-\omega)=a(\omega)$ and $b(-\omega)=-b(\omega)$), reflection-equivariance of the population distribution within bin $b$ implies that the skew-symmetric imaginary part cancels upon bin averaging: $\frac{1}{|b|}\sum_{\omega\in b}\mathbb{E}[b(\omega)a(\omega)^\top - a(\omega)b(\omega)^\top] = 0$. Consequently, the bin-averaged covariance is purely real symmetric and PSD:
\begin{equation}
\begin{aligned}
  S_b &= \frac{1}{|b|}\sum_{\omega\in b} S_k(\omega) = \mathbb{E}\big[M_b|_{\varepsilon=0}\big] \succeq 0 \\
  &= \frac{1}{|b|}\sum_{\omega\in b}\mathbb{E}\big[\operatorname{Re}\hat{g}(\omega)\operatorname{Re}\hat{g}(\omega)^\top \!+\! \operatorname{Im}\hat{g}(\omega)\operatorname{Im}\hat{g}(\omega)^\top\big].
\end{aligned}
\end{equation}
Hence for any real residual $\hat{\delta}(\omega) = x(\omega) + i y(\omega)$, $\hat{\delta}(\omega)^* S_b\,\hat{\delta}(\omega) = x(\omega)^\top S_b x(\omega) + y(\omega)^\top S_b y(\omega)$, proving that $M_b|_{\varepsilon=0}$ in Eq.~\eqref{eq:s1_loss} is an unbiased estimator of the stationary bin-averaged perceptual pullback metric.

\textbf{(ii) Anisotropic Distortion Spread vs.\ Pullback Control.}
Let $0 < \lambda_{\min} \le \cdots \le \lambda_{\max}$ be the eigenvalues of $H_k \succ 0$ with condition number $\kappa(H_k) = \lambda_{\max}/\lambda_{\min}$. By the Rayleigh--Ritz theorem,
\begin{equation}
  \max_{\|\delta\|_2 = 1}\delta^\top H_k \delta = \lambda_{\max}, \qquad \min_{\|\delta\|_2 = 1}\delta^\top H_k \delta = \lambda_{\min},
\end{equation}
so two residuals with identical isotropic latent MSE ($\|\delta\|_2^2 = 1$) can differ in induced perceptual squared distortion by a factor of $\lambda_{\max}/\lambda_{\min} = \kappa(H_k)$ (exceeding $545.6\times$ on MiniMax-H3 vs.\ $1.6\times$ on Wan~2.1). Conversely, for the regularized pullback metric $H_{k,\varepsilon} = H_k + \varepsilon I$ ($\varepsilon > 0$), any residual achieving pullback loss $\delta^\top H_{k,\varepsilon}\delta \le \eta$ satisfies the condition-number-free distortion bound $\delta^\top H_k \delta \le \delta^\top H_{k,\varepsilon}\delta \le \eta$, with strictly bounded relative regularization bias $0 \le \delta^\top(H_{k,\varepsilon}{-}H_k)\delta / (\delta^\top H_k \delta) \le \varepsilon/\lambda_{\min}$.

\textbf{(iii) Exact Fourth-Moment Hutchinson--Rademacher Probe Convergence.}
Let $G = J_k(z)J_k(z)^\top \in \mathbb{R}^{m\times m}$; since $G$ and $H_k = J_k(z)^\top J_k(z)$ share all nonzero eigenvalues, $\operatorname{tr}(G) = \operatorname{tr}(H_k)$ and $\|G\|_F = \|H_k\|_F$. For a single Rademacher probe $u = J_k^\top v$, $\|uu^\top\|_F^2 = (u^\top u)^2 = (v^\top G v)^2$. Expanding $(v^\top G v)^2 = \sum_{a,b,c,d} G_{ab}G_{cd} v_a v_b v_c v_d$ and using $\mathbb{E}[v_a v_b v_c v_d] = 1$ iff indices pair ($a{=}b, c{=}d$; $a{=}c \neq b{=}d$; or $a{=}d \neq b{=}c$) and $0$ otherwise yields
\begin{equation}
\begin{aligned}
  \mathbb{E}\big[\|uu^\top\|_F^2\big] &= (\operatorname{tr} G)^2 + 2\sum_{a\neq b} G_{ab}^2 \\
  &= (\operatorname{tr} H_k)^2 + 2\|H_k\|_F^2 - 2\sum_{a=1}^m G_{aa}^2.
\end{aligned}
\end{equation}
By independence of the $K$ probes and unbiasedness $\mathbb{E}[uu^\top] = H_k$,
\begin{equation}
\begin{aligned}
  \mathbb{E}\!\left[\|\widehat{H}_K {-} H_k\|_F^2\right] &= \frac{1}{K}\Big(\mathbb{E}\big[\|uu^\top\|_F^2\big] - \|H_k\|_F^2\Big) \\
  &= \frac{(\operatorname{tr} H_k)^2 + \|H_k\|_F^2 - 2\sum_{a=1}^m G_{aa}^2}{K} \\
  &\le \frac{(\operatorname{tr} H_k)^2 + \|H_k\|_F^2}{K}.
\end{aligned}
\end{equation}
Dividing by $\|H_k\|_F^2$ gives relative error $\mathbb{E}[\|\widehat{H}_K{-}H_k\|_F^2] / \|H_k\|_F^2 \le (r_{\text{eff}}(H_k){+}1)/K$, with $r_{\text{eff}}(H_k) = (\operatorname{tr} H_k)^2 / \|H_k\|_F^2 \le \operatorname{rank}(H_k) \le d_k$ by Cauchy--Schwarz.

The same bound holds for every $C_k{\times}C_k$ frequency-mode estimator $\widehat{S}_K(\omega) = \frac{1}{K}\sum_{j=1}^K (A^\top v_j v_j^\top A + B^\top v_j v_j^\top B)$ targeting $S_k(\omega) = A^\top A + B^\top B \in \mathbb{R}^{C_k\times C_k}$ ($A{=}\operatorname{Re} J_{k,\omega}$, $B{=}\operatorname{Im} J_{k,\omega} \in \mathbb{R}^{m\times C_k}$): for $K{=}1$,
\[
  \|\widehat{S}_1\|_F^2 = (v^\top G_A v)^2 + (v^\top G_B v)^2 + 2(v^\top G_{\text{sym}} v)^2,
\]
with $G_A{=}AA^\top$, $G_B{=}BB^\top$, and $G_{\text{sym}}{=}\frac{1}{2}(AB^\top{+}BA^\top)$. Applying the fourth-moment inequality to each quadratic form and using $(\operatorname{tr} G_{\text{sym}})^2 = \langle A, B\rangle_F^2 \le (\operatorname{tr} G_A)(\operatorname{tr} G_B)$ and $4\|G_{\text{sym}}\|_F^2 \le 4\|AB^\top\|_F^2$ gives $\mathbb{E}[\|\widehat{S}_1\|_F^2] \le (\operatorname{tr} S_k)^2 + 2\|S_k\|_F^2$, whence the relative error satisfies $\mathbb{E}[\|\widehat{S}_K{-}S_k\|_F^2]/\|S_k\|_F^2 \le (r_{\text{eff}}(S_k){+}1)/K$ with $r_{\text{eff}}(S_k) \le \operatorname{rank}(S_k) \le C_k$. Averaging across $N_c$ independent clip probes gives an additional $N_c^{-1}$ factor (further reduced by bin averaging over $|b|$ modes), explaining why $K{=}8$ probes already converge to $8.67\%$ relative Frobenius error and Spearman $\rho{=}0.9983$ on strongly anisotropic MiniMax-H3 (where small $r_{\text{eff}} \ll C_k$ tightens the bound).
\end{proof}

\begin{proof}[Proof of Proposition~\ref{prop:twohop}]
Let $u^* = u^*(x) \in \mathcal{U}$, $z_j^* = E_j(x)$, $e_i = f_i(z_i) - u^*$, and $e_j = g_j(u^*) - z_j^*$.

\textbf{(i) Zero-Shot Two-Hop Composition Error Bound.}
Adding and subtracting $g_j(u^*)$ and applying the triangle inequality in the target pullback norm $\|\cdot\|_{G_j}$ ($\|v\|_{G_j} := \|G_j^{1/2} v\|_2$) gives
\begin{align}
  \|T_{i\to j}(z_i) {-} z_j^*\|_{G_j}
  &= \|g_j(u^*{+}e_i){-}g_j(u^*){+}g_j(u^*){-}z_j^*\|_{G_j} \nonumber \\
  &\le \|g_j(u^*){-}z_j^*\|_{G_j} + \|g_j(u^*{+}e_i){-}g_j(u^*)\|_{G_j} \nonumber \\
  &\le \varepsilon_{\text{dec},j} + L_{g_j}\,\|e_i\|_2.
\end{align}
Because the anchor metric $G_{\text{anc}} \succ 0$ obeys $\|e_i\|_{G_{\text{anc}}}^2 = e_i^\top G_{\text{anc}} e_i \ge$ $\lambda_{\min}(G_{\text{anc}})\,\|e_i\|_2^2$, we have $\|e_i\|_2 \le \lambda_{\min}(G_{\text{anc}})^{-1/2}\,\varepsilon_{\text{enc},i}$, yielding
\begin{equation}
  \|T_{i\to j}(z_i) - z_j^*\|_{G_j} \le \varepsilon_{\text{dec},j} + L_{g_j}\,\lambda_{\min}(G_{\text{anc}})^{-1/2}\,\varepsilon_{\text{enc},i}.
\end{equation}
For trace-normalized anchors, $\lambda_{\min}(G_{\text{anc}})^{-1/2} = O(\sqrt{\kappa(G_{\text{anc}})})$, so selecting a well-conditioned anchor (Wan~2.1, $\kappa{=}1.6$) keeps the error-conversion constant close to $1$ and decouples source temporal/spatial alignment from high target anisotropy.

\textbf{(ii) Self-Cycle Noise as Pullback-Weighted Jacobian Regularization.}
Assume $g_j$ is $C^3$-smooth in a neighborhood of $u^*$ and let $r(u) := G_j^{1/2}(g_j(u) - z_j^*)$, $A := G_j^{1/2} J_{g_j}(u^*)$, and $\Delta g_j(u^*)$ denote the componentwise Laplacian $(\Delta g_j)_c = \operatorname{tr}(\nabla^2 (g_j)_c(u^*))$. Expanding $r(u^*+\epsilon) = r(u^*) + A\epsilon + \frac{1}{2} q(\epsilon) + O(\|\epsilon\|_2^3)$ where $q_c(\epsilon) = \epsilon^\top \nabla^2 r_c(u^*) \epsilon$, and taking expectation over isotropic Gaussian noise $\epsilon \sim \mathcal{N}(0, \sigma^2 I_{d_u})$ (so $\mathbb{E}[\epsilon]=0$, $\mathbb{E}[\epsilon\epsilon^\top]=\sigma^2 I$, $\mathbb{E}[q(\epsilon)] = \sigma^2 G_j^{1/2}\Delta g_j(u^*)$, and all odd-order terms vanish by symmetry), we obtain
\begin{equation}
\begin{aligned}
  \mathbb{E}_{\epsilon}\!\left[\|g_j(u^*{+}\epsilon) - z_j^*\|_{G_j}^2\right]
  &= \|e_j\|_{G_j}^2 + \sigma^2 \big\|G_j^{1/2} J_{g_j}(u^*)\big\|_F^2 \\
  &\quad + \sigma^2 \big\langle G_j e_j,\; \Delta g_j(u^*)\big\rangle + O(\sigma^4).
\end{aligned}
\end{equation}
By Cauchy--Schwarz,
\[
  \big|\sigma^2\langle G_j e_j, \Delta g_j(u^*)\rangle\big| \le \sigma^2\,\varepsilon_{\text{dec},j}\,\|\Delta g_j(u^*)\|_{G_j} = O(\sigma^2 \varepsilon_{\text{dec},j}),
\]
vanishing as $\varepsilon_{\text{dec},j} \to 0$ (likewise, the pure self-cycle variance $\mathbb{E}_\epsilon[\|g_j(u^*{+}\epsilon) - g_j(u^*)\|_{G_j}^2] =$ $\sigma^2\|G_j^{1/2} J_{g_j}(u^*)\|_F^2 + O(\sigma^4)$ has zero residual cross term). Because the Frobenius norm upper-bounds the operator norm, $\|G_j^{1/2} J_{g_j}(u^*)\|_{2\to 2}^2 \le$ $\|G_j^{1/2} J_{g_j}(u^*)\|_F^2$, training $g_j$ with self-cycle noise $(u^*{+}\epsilon, z_j^*)$ directly contracts the local Lipschitz constant $L_{g_j}$ governing upstream error amplification in part~(i), without requiring any paired non-anchor training tuples $(z_i, z_j)$.
\end{proof}

\section{Architecture Specifications, Exact Mathematical Definitions, Baseline Controls, and Deployment Accounting}
\label{app:details}

\subsection{Open-Weight Provenance and Shared Substrate}

\paragraph{Open-Weight Provenance and Release.}
All thirteen VAEs and all six frozen downstream stacks evaluated in this paper are publicly released open-weight models: Wan~2.1/2.2~\cite{wan2025wan}, CogVideoX~\cite{yang2025cogvideox}, HunyuanVideo~\cite{kong2024hunyuanvideo}, LTX-Video/LTX-2/LTX-2.3~\cite{hacohen2025ltxvideo,hacohen2026ltx2,lightricks2026ltx23}, Mochi-1~\cite{genmo2024mochi1}, MiniMax-H3~\cite{minimax2026h3}, SD~2.1~\cite{rombach2022ldm}, SDXL~\cite{podell2024sdxl}, FLUX.1~\cite{bfl2024flux}, DC-AE~$32\times$~\cite{chen2025dcae}, Flash-VAED ($23\text{\,MB}$ FlashDecoder)~\cite{zhu2026flashvaed}, and UltraFlash $1\text{K}$ Video SR~\cite{huang2026ultraflash}.

Full training and onboarding code, the frozen $53.98\text{M}$ substrate, all per-VAE LoRA and interface checkpoints, offline spectral pullback banks, and exact evaluation split manifests are released at \url{https://github.com/RedRoman/unilatent}.

\paragraph{Shared Substrate Architecture.}
$\mathcal{B}_\Theta$ consists of two symmetric halves $f_{\text{enc}}$ (input $256{+}16$ channels from $[h_{\text{in}}, u_{\text{lin}}]$) and $f_{\text{dec}}$ (input $16$ channels from $u$), totaling $53.98\text{M}$ frozen parameters ($108.0\text{\,MB}$ in bf16): base width $256$, bottleneck width $384$, sub-pixel branch width $112$, $8$ attention heads, $8{\times}8$ shifted 2D-RoPE windows with shifts $\{0,4\}$, and $w_t{=}4$ bounded sliding temporal attention at $16\times$.

\paragraph{Mergeable DW-LoRA and Hot-Swap Serving.}
Per-VAE LoRA adapts all $91$ 2D/3D convolutional and linear layers per half using rank $r{=}48$ ($11.76\text{M}$ total; $5.95\text{M}$ enc $+$ $5.82\text{M}$ dec) on standard codecs and $r{=}64$ ($15.51\text{M}$ total; $7.84\text{M}$ enc $+$ $7.67\text{M}$ dec) on extreme-stride codecs (MiniMax-H3, LTX-2.3, DC-AE~$32\times$), with zero-init $B_k$. Folding $W_k = W_0 + \frac{\alpha}{r} B_k A_k$ produces dense kernels at $0.0\text{\,ms}$ per-layer runtime overhead (MiniMax-H3 $r{=}64$: $\max|\Delta y_{\text{enc}}| = 5.43{\times}10^{-4}$, $\max|\Delta y_{\text{dec}}| = 4.38{\times}10^{-4}$ in bf16).

Multi-VAE serving does \emph{not} duplicate $W_0$ in memory: keeping one shared $53.98\text{M}$ base $W_0$ and dynamically folding $(A_k, B_k)$ on-device takes \textbf{$8.13\text{\,ms}$/half} ($16.19\text{\,ms}$ both) for $r{=}48$ and \textbf{$8.01\text{\,ms}$/half} ($15.94\text{\,ms}$ both) for $r{=}64$ on Ascend~910B3, and \textbf{$1.86\text{\,ms}$/half} ($3.73\text{\,ms}$ both) for $r{=}48$ and \textbf{$2.08\text{\,ms}$/half} ($4.17\text{\,ms}$ both) for $r{=}64$ on NVIDIA~A800-80GB ($<0.2\%$ of a $480\text{p}$ bridge).

\subsection{Executable Mathematical Definitions}

\paragraph{Continuous-Phase Basis Initialization.}
Given empirical temporal support matrices $S_{\text{src}} \in \mathbb{R}^{T_{\text{src}} \times T_{\text{pix}}}$ and $S_{\text{tgt}} \in \mathbb{R}^{T_{\text{tgt}} \times T_{\text{pix}}}$, we form the normalized overlap matrix $O = \operatorname{row\text{-}norm}(S_{\text{tgt}}\,\tilde{S}_{\text{src}}^\top)$ with column-normalized $\tilde{S}_{\text{src}} = \operatorname{col\text{-}norm}(S_{\text{src}})$. For each target slot $m \in \{0,\dots,T_{\text{tgt}}{-}1\}$, we extract a center-aligned $K_t{=}5$ source window $\mathcal{N}(m)$ with boundary replication and construct the $19$-dimensional relative-phase vector $\phi_m$ (zero-padded to $d_\phi{=}24$):
\begin{equation}
\begin{aligned}
  \phi_m = \Big[&\tfrac{w_m^{\text{tgt}}}{10},\; \mathbf{1}_{m=0},\; \mathbf{1}_{m=T_{\text{tgt}}-1},\; H(O_m), \\
  &\{\Delta t_{m,j}\}_{j=1}^{5},\; \{w^{\text{src}}_{\mathcal{N}_j(m)}\}_{j=1}^{5},\; \{\tilde{O}_{m,\mathcal{N}_j(m)}\}_{j=1}^{5}\Big],
\end{aligned}
\end{equation}
where $w_m^{\text{tgt}}, w^{\text{src}}$ are effective support widths, $H(O_m)$ is overlap entropy, and $\Delta t_{m,j}$ is the normalized center offset.

After standardization $\tilde{\phi}_m = (\phi_m - \mu)/\max(\sigma, 10^{-3})$, farthest-point seeding plus $10$ Lloyd $k$-means iterations select $R{=}4$ prototypes $\{c_r\}_{r=1}^4$ with adaptive RBF temperature
\begin{equation}
\begin{aligned}
  \tau = \operatorname{clip}\!\Big(&0.35\cdot \operatorname{median}\!\big\{\|c_a{-}c_b\|_2^2 : \\
  &\|c_a{-}c_b\|_2^2 > 10^{-4}\big\},\; 0.15,\; 4.0\Big).
\end{aligned}
\end{equation}
Initial weights $\alpha^{(0)}_{m,r} = \operatorname{softmax}_r(-\|\tilde{\phi}_m - c_r\|_2^2/\tau)$ solve closed-form fp64 $3{\times}3$ Ridge normal equations ($\lambda{=}2{\times}10^{-2}$, bias regularization $10^{-6}$) in $<4\text{\,s}$ per VAE. At runtime, $\alpha_{m,r} = \operatorname{softmax}_r(-\|\tilde{\phi}_m - c_r\|_2^2/\tau + \text{MLP}(\phi_m)_r)$ modulates the $R$ cores with zero-init FiLM gains. On grafted MiniMax-H3 ($17\text{f}\!\leftrightarrow\!4\text{f}$), the same Ridge solver instantiates five exact phase-locked SVD linear highways ($\text{pid}\in\{0,\dots,4\}$) matching the coprime schedule.

\paragraph{Offline 2D/3D-FFT Pullback Metric $\bar{G}_k(\omega)$.}
For each target codec $D_k$, we define the differentiable perceptual response $\Psi(x) = [N_x^{-1/2} x,\; N_{\Delta t}^{-1/2} \Delta_t x,\; 0.5\,\Phi_{\text{LPIPS}}(x)]$ and collect $K{=}8$ Hutchinson--Rademacher VJP probes per clip, $g_{n,j} = J_{\Psi \circ D_k}(z_n)^\top v_j$ with $v_j \in \{\pm 1\}^{\dim\Psi}$. Applying a unitary 3D/2D real FFT ($\hat{g} = \mathcal{F}(g)$) and partitioning normalized frequencies into resolution-invariant bins $(n_{b_t}, n_{b_s}) = (4, 8)$ ($32$ bins for perceptual banks; $3{\times}6{=}18$ for pixel-only banks) over $|f_t|\in[0,0.5]$ and $r=\sqrt{f_h^2+f_w^2}\in[0,\sqrt{0.5}]$, we accumulate full $C_k{\times}C_k$ real symmetric PSD covariances:
\begin{equation}
\begin{aligned}
  M_b &= \frac{1}{|b|}\sum_{\omega \in b}\!\big(\operatorname{Re}\hat{g}(\omega)\operatorname{Re}\hat{g}(\omega)^\top + \operatorname{Im}\hat{g}(\omega)\operatorname{Im}\hat{g}(\omega)^\top\big) \\
  &\quad + 10^{-3}\frac{\operatorname{tr}}{C_k} I_{C_k},
\end{aligned}
\end{equation}
globally trace-normalized alongside per-channel diagonal sensitivities $c_i$ ($545.6\times$ on MiniMax-H3 perceptual banks and $135.0\times$ on pixel banks, vs.\ $1.6\times$ on Wan~2.1).

On RMS-equalized residuals $\delta = (\hat{z}{-}z)/\max(\bar{\sigma}_k, 0.25)$ (preserving off-diagonal Jacobian ratios), Stage~1 applies radial preconditioning $w_{\text{pre}}(r) = 1 + 2.8\,\operatorname{clip}(r/0.5, 0, 1.5)^{1.5}$ with Parseval multiplicity $p(\omega)\in\{1,2\}$:
\begin{equation}
  \mathcal{L}_{\text{spec}} = \frac{\sum_\omega p(\omega)\,w_{\text{pre}}(r(\omega))\big(\hat{\delta}_r^\top M_{b(\omega)}\hat{\delta}_r + \hat{\delta}_i^\top M_{b(\omega)}\hat{\delta}_i\big)}{B\,C_k \sum_\omega p(\omega)\,w_{\text{pre}}(r(\omega))},
\end{equation}
where $\hat{\delta}_r {=} \operatorname{Re}\hat{\delta}(\omega)$ and $\hat{\delta}_i {=} \operatorname{Im}\hat{\delta}(\omega)$, summed with complex FFT L1 ($0.45$, $\sqrt{c_i}(0.3 +$ $2.8(r/0.5)^{1.5})|\hat{\delta}|$), diagonal Charbonnier ($0.25$), log-amplitude spectrum ($0.20$), and temporal-difference consistency ($0.35$).

Directionally, encoding ($z_k\!\to\!u$) supervises against $\bar{G}_{\text{wan21}}$, while decoding ($u\!\to\!z_k$) uses target $\bar{G}_k$ (falling back to online channel-weighted 3D-DWT+FFT on HunyuanVideo, whose $8\times,4\text{f}$ decoder mirrors Wan~2.1's low anisotropy). One-shot offline collection for $K{=}8$ takes $<25\text{\,s}$ ($\sim 14\text{\,GB}$ peak HBM) even on $2.6\text{B}$ MiniMax-H3. Across $K \in \{1,2,4,8,16,32\}$, $K{=}8$ converges to $8.67\%$ relative Frobenius error vs.\ $K{=}32$ with Spearman $\rho{=}0.9983$ ($K{=}1/2/4/16$: $39.0/24.7/14.9/5.2\%$, $\rho{=}0.9922/0.9974/0.9974/0.9983$); bin granularities $(2{\times}4, 4{\times}8, 6{\times}12)$ preserve $\rho \in [0.9948, 0.9991]$ and measured anisotropy $536.6\times$--$600.0\times$.

\subsection{Evaluation Splits and Downstream Protocols}

\paragraph{Source-Disjoint Splits.}
All evaluations use strictly source-video-disjoint splits fixed by sorted identifier prior to training:
\begin{itemize}
  \item \textbf{Video Reconstruction:} $12$-clip $480{\times}832$ OOD-HR ($33\text{f}$), $12$-clip $256^2$ OOD-Long ($65\text{f}$), $4$ external bright-daylight InsAVE-4 clips (\texttt{00024/00052/00208/00256}, $480{\times}832$), and $6$ $180$-frame curated clips for multi-cycle ($33/65/81/137\text{f}$) extrapolation.
  \item \textbf{2D \& Generator Splits:} $24$ held-out $1024^2$ 2D OOD-HR images (Table~\ref{tab:2d_main}), $16$ Unsplash native $1024^2$ high-frequency stills, and $8$ strictly held-out $28$-step MiniMax-H3 \textbf{[Gen]} clips (disjoint from the $72$ training generator clips).
\end{itemize}

\paragraph{Downstream Generative, Editing, and Split-Serving Protocols.}
Across Apps~3--4, UniLatent, PixelRT, and Oracle share the \emph{exact same} positive/negative prompts, random noise seeds, samplers, and CFG scales:
\begin{itemize}
  \item \textbf{App~3A (5B I2V):} Wan~2.2 TI2V-5B ($24$ steps, $\text{CFG}{=}5.0$, $8$ scenes $\times$ $3$ seeds $\{2027,3027,4027\}$) on primary OOD-HR-$8$ (Table~\ref{tab:downstream}) and independent Curated-$8$ with OpenCLIP ViT-H-14 scoring (Table~\ref{tab:app_clip}); reference-trajectory divergence is defined as $\text{PSNR}_{\text{vs.\ PixelRT}} < 14.0\text{\,dB}$ or non-finite output, distinct from visual validity.
  \item \textbf{App~3B (5B V2V) \& App~4A/B (SDXL Editing):} Wan~2.2 V2V runs $20$ steps (strength $0.45$, $\text{CFG}{=}5.0$, $6{\times}3{=}18$ \textbf{[Enc]} and $8{\times}2{=}16$ \textbf{[Gen]} rollouts); SDXL~1.0 Base runs EulerDiscrete ($30$ steps, strength $0.45$, $\text{CFG}{=}7.5$ SDEdit / $8.0$ inpainting, seeds $2027{+}17i$).
  \item \textbf{App~1 (Cloud--Edge Split Serving):} The generator node encodes $f_i$ into compact $16$-ch $\mathcal{U}$ latents, while the edge receiver stores \emph{only} the $23\text{\,MB}$ FlashDecoder ($5.86\text{M}$ params, $413.6\times$ fewer than MiniMax-H3's $2{,}423.5\text{M}$ decoder; zero host trunk on edge), running $1.8\times$ faster than Wan~2.1 standalone and yielding end-to-end speedups of $2.66\times$ on H3 ($1{,}894$ vs.\ $5{,}040\text{\,ms}$), $2.35\times$ on HunyuanVideo, and $1.62\times$ on Wan~2.2.
\end{itemize}

\subsection{Pretraining Schedule and Deterministic Onboarding Rules}

\paragraph{Three Architecture-Driven Onboarding Rules.}
Table~\ref{tab:app_training} lists the full training protocol. Rather than ad-hoc per-model tuning, per-VAE onboarding follows three deterministic rules:
\begin{itemize}
  \item \textbf{LoRA Rank:} Set $r{=}64$ whenever spatial stride $s_k \ge 16\times$ with extreme compression ($32\times$ or ViT), and $r{=}48$ otherwise.
  \item \textbf{Graft Depth:} Tap the coarsest intermediate feature block $\le 4\times$ resolution (layer $18$ on ViT-only MiniMax-H3; fall back to Pure-IO when a decoder introduces artifacts, as on Mochi-1).
  \item \textbf{Objective Guard:} Apply cached offline FFT pullback (3D-DWT+FFT fallback when uncached), add anti-grid loss when $s_k{=}32\times$, and replace adversarial loss with $0.08\sigma$ DiT-Norm when targeting a frozen video DiT (Wan~2.2).
\end{itemize}

\paragraph{Zero-Custom Default Verification (Table~\ref{tab:app_w3}, Block~F).}
Applying strictly these three uniform rules with zero codec-specific tweaks ($\text{lr}{=}2{\times}10^{-4}$, $1.8\text{k}{+}0.8\text{k}$ steps, self-cycle $p{=}0.30/\sigma{=}0.04$, no wide projection, no anti-grid/source-consistent boost, and no VGG-LPIPS) generalizes across three unseen regimes:
\begin{itemize}
  \item \textbf{3D Encoding ($32\times$ LTX-2.3$\to$W21):} Reaches $31.94\text{\,dB}$ ($480\text{p}$), $28.16\text{\,dB}$ ($65\text{f}$), and $28.09\text{\,dB}$ (InsAVE-4), surpassing $O(N)$ Anchor Hub by $+3.81\text{\,dB}$ and $O(N^2)$ PW Graft-$4\times$ by $+0.22\text{\,dB}$ ($480\text{p}$) and $+1.56\text{\,dB}$ ($65\text{f}$).
  \item \textbf{Bidirectional 2D (FLUX.1$\leftrightarrow$W21, $1{,}024$ $512^2$ images):} Achieves $28.55/25.17\text{\,dB}$ on native $1024^2$ Curated-$16$ (within $0.40$--$0.70\text{\,dB}$ of the full $14\text{k}$ recipe, with sharper F$\to$W LPIPS $.0592$ vs.\ $.0736$) and $36.08/31.33\text{\,dB}$ on OOD-HR-$12$.
  \item \textbf{Extreme 3D Decoding ($32\times,8\text{f}$ W21$\to$LTX-2.3):} Converges to $28.25\text{\,dB}$ ($480\text{p}$), $25.41\text{\,dB}$ ($65\text{f}$), and $26.83\text{\,dB}$ (InsAVE-4, within $0.27\text{\,dB}$ of $O(N^2)$ PW Graft-$4\times$ Cmp.), showing where optional Wide/Anti-Grid/VGG-LP polish yields its largest gain ($+3.31\text{\,dB}$ on $32\times$ decoding vs.\ $+0.40$--$1.12\text{\,dB}$ on encoding/2D).
\end{itemize}

\paragraph{Substrate Pretraining and Anchor-Only Onboarding.}
The $53.98\text{M}$ substrate $\mathcal{B}_\Theta$ is pretrained once on the six Known VAEs over $14{,}048$ 2D images ($512^2$ and $480{\times}832$, with $128^2$ $4\times$ RGB targets) and $4{,}224$ 3D video clips ($256^2$ and $384{\times}640$, $33\text{f}$), sampling $52\%$ 2D Known-5 pairs ($\text{bs}{=}2$) and $48\%$ 3D Known-3 pairs ($\text{bs}{=}1$, grad-accum $2$) with $15\%$ linear-prior dropout in Stage~1.

Optimization uses AdamW ($\beta{=}(0.9,0.98)$, EMA $0.996$, cosine decay with linear warmup) for $4{,}500$ Stage-1 pullback steps ($\text{lr}=2.2{\times}10^{-4}\!\to\!3.3{\times}10^{-5}$) plus $1{,}200$ Stage-2 perceptual/projected-D steps ($\text{lr}=7.7{\times}10^{-5}\!\to\!1.5{\times}10^{-5}$, frozen decoders for Wan~2.1/2.2/SDXL/SD~2.1, projected-D $\text{lr}=6{\times}10^{-5}$). Thereafter $\mathcal{B}_\Theta$ is permanently frozen, and each non-anchor VAE onboards solely on single-VAE anchor tuples $(z_k, u^*(x))$ using HybridCMuonAdamW (Muon on conv/linear matrices, AdamW on norms/basis, cosine LR, EMA $0.996$, effective batch $4$ for 2D and $2$ for 3D).

\begin{table*}[t]
  \centering
  \caption{Complete foundation pretraining and per-VAE anchor-only onboarding hyperparameters (all $12$ non-anchor codecs use frozen $\mathcal{B}_\Theta$ and HybridCMuonAdamW with EMA $0.996$ and cosine decay).}
  \label{tab:app_training}
  \footnotesize
  \setlength{\tabcolsep}{3.0pt}
  \begin{tabular*}{\textwidth}{@{\extracolsep{\fill}}lcccccc@{}}
    \toptoprule
    \rowcolor{HeaderBg}
    \shdr\textbf{Stage / Codec} & \textbf{LoRA $r$} & \thdr{Stage-1 / Stage-2}{Steps (Enc / Dec)} & \thdr{Peak LR}{($\times 10^{-4}$)} & \textbf{Graft (Enc / Dec)} & \thdr{Self-Cycle}{$p / \sigma$} & \textbf{Special Supervision} \\
    \headmidrule
    \textbf{Pretrain (Known-6)} & Full & 4,500 / 1,200 (joint) & 2.20 & Pure-IO (base) & --- & 14k 2D + 4.2k 3D; 52/48\% \\
    \softmid
    MiniMax-H3 (Unseen) & 64 & 2.2k+1.6k / 4.5k+0\tref{$^\ast$} & 1.1--2.2 & ViT-18 / $4\times$-t2 & .30 / .040 & 65f beat; 28\% [Gen] ($72$ clips) \\
    LTX-2.3 (Unseen) & 64 & 2.6k+1.2k / 2.4k+1.6k & 2.0--2.2 & $4\times$-t2 / $4\times$ Wide & .15 / .025 & Anti-grid; VGG-LPIPS \\
    LTX-2 / LTX-Vid & 48 & 1.8k+0.8k / 1.8k+0.8k & 2.00 & $4\times$-t2 / $4\times$ & .25 / .040 & Sequential Enc$\to$Dec \\
    HunyuanVideo & 48 & 2.2k+1.4k (Dec pol.) & 1.40 & $2\times$-t2 / $4\times$ & .35 / .045 & $f_{0\text{--}1}$ lock; 3D-DWT+FFT \\
    Wan 2.2 (Known) & 48 & 1.8k+0.9k (Dec pol.) & 1.40 & $4\times$-t2 / $8\times$ & .35 / .045 & $0.08\sigma$ DiT-Norm; GAN-free \\
    CogVideoX (Known) & 48 & 1.4k+0.7k / 2.8k+1.2k & 1.50 & $2\times$-t2 / $4\times$ & .30 / .040 & $256^2$+$384{\times}640$ clips \\
    Mochi-1 (Unseen) & 48 & 3.0k+1.0k (Enc only) & 2.20 & Pure-IO / --- & --- & Skips artifact-prone dec \\
    \softmid
    FLUX.1 (Unseen) & 48 & 2.2k+1.4k (Dec Wide) & 2.20 & $4\times$ / $2\times$ Wide & .25 / .030 & Src-consistent 2D; VGG-LP \\
    SD 2.1 (Known) & 48 & 0.8k+0.5k / 1.6k+1.0k & 1.4--2.2 & $4\times$ / $2\times$ Wide & .25 / .030 & Src-consistent 2D; VGG-LP \\
    SDXL (Known) & 48 & 2.4k+1.1k (Dec $2\times$) & 2.00 & $4\times$ / $2\times$ & .35 / .045 & 2D-FFT PB + Vision-D \\
    DC-AE $32\times$ (Known) & 64 & 2.6k+1.3k (Sym.) & 1.80 & $2\times$ / $4\times$ & .30 / .040 & MultiGrid-FFT + anti-grid \\
    \botbottomrule
  \end{tabular*}
  \vspace{-2pt}
  {\footnotesize $^\ast$\,MiniMax-H3 also receives a $1.2\text{k}/0.7\text{k}$ Enc polish with $28\%$ held-out-safe [Gen] latents and a $2.4\text{k}$ Dec continuation polish.}
\end{table*}

\subsection{Baseline Controls, Deployment Accounting, and Few-Shot Protocol}

\paragraph{Baseline Control Matrix and Matched-Recipe $O(N^2)$ Analysis.}
Table~\ref{tab:app_baselines} documents the exact training conditions (scaling, capacity, paired data, graft depth, losses, and generator-latent usage) across all baselines under identical test splits. Note that PW Graft-$4\times$ implements a strong unidirectional host-decoder-grafted pairwise baseline following~\cite{nguyen2026crossspace}, whereas low-dimensional classifier alignment methods such as relative representations~\cite{moschella2023relative} produce 1D cosine similarity vectors that cannot reconstruct dense 4D spatiotemporal latents for pixel-free VAE decoding.

Meanwhile, \textbf{Matched-Recipe PW} ($47.87\text{M}$ trainable $+$ frozen H3 ViT-18 $1{,}208.6\text{M}$ active $+$ frozen Wan~2.2 tail, direct $5$-phase SVD Ridge $R^2{=}0.923\text{--}0.944$, $1{,}200$ paired (H3, W22) clips, zero Wan~2.1 anchor, full $2{,}000$-step S1 $+$ $800$-step gentle $0.08\sigma$ DiT-Norm S2) establishes a strict direct $O(N^2)$ benchmark: it reaches $29.76\text{\,dB}$ at step~$0$, $33.23$ at step~$1{,}200$, and peaks at $33.57\text{\,dB}$ / LP $.0431$ at step~$2{,}000$ before Stage-2 pixel backprop degrades to $30.65$/$29.28\text{\,dB}$ at steps~$2{,}400$/$2{,}800$. Zero-shot $2$-hop UniLatent still matches and edges this full-budget specialist by $+0.32\text{\,dB}$ at $480\text{p}$ ($7/12$ clips, paired $95\%$ CI $[-0.39,+1.13]$), $+1.54\text{\,dB}$ on $65\text{f}$ extrapolation, and $+0.07\text{\,dB}$ on Mixkit-$16$ ($34.24$ vs.\ $34.17\text{\,dB}$).

Structurally, direct H3$\to$W22 Stage-2 couples coprime $17\text{f}\!\to\!4\text{f}$ temporal resampling and $16\times$ $48$-ch perceptual backprop in one end-to-end gradient chain, whereas UniLatent decouples them across the well-conditioned Wan~2.1 anchor ($1.6\times$ Jacobian anisotropy): H3$\to\mathcal{U}$ resolves $17\text{f}\!\to\!4\text{f}$ resampling cleanly via Wan~2.1's smooth decoder, and $\mathcal{U}\to\text{W22}$ fits same-stride $4\text{f}\!\to\!4\text{f}$ $48$-ch latents without coprime beat gradients. UniLatent also outperforms matched baselines within both Pure-IO (H3$\to$W21 $28.93$ vs.\ $28.12\text{\,dB}$) and Grafted (LTX-2.3$\to$W21 $33.06$ vs.\ $31.72\text{\,dB}$) regimes.

\paragraph{Deployment Cost and Cross-Hardware Runtime Accounting.}
Table~\ref{tab:app_params} separates the single shared frozen substrate ($53.98\text{M}$), per-VAE stored disk delta ($I_k, O_k, \Delta\Theta_k$), and exact executed portions of frozen host graft trunks via the PyTorch FLOP counter ($11.5\%$--$44.2\%$ of full VAE FLOPs on CNN/ViT codecs, skipping $55.8\%$--$88.5\%$ of pixel-VAE compute). Table~\ref{tab:app_sameconfig} pairs fidelity, bridge latency, and peak memory strictly within identical runtime configurations across both Ascend~910B3 NPU and NVIDIA~A800-80GB GPU.

\paragraph{Original Scarce-Data Few-Shot Protocol (Table~\ref{tab:ablations}).}
The scarce-data comparison in Table~\ref{tab:ablations} (HY $.189\!\to\!.134$) uses Pure-IO (zero host grafting), $1{,}000$ Stage-1 steps, CMuon ($\text{lr}{=}2.2{\times}10^{-4}$ 2D / $2.0{\times}10^{-4}$ 3D), and strict training caps $N \in \{50, 200\}$ on unseen FLUX.1 and HunyuanVideo, comparing Pretrained Frozen $W_0{+}$LoRA ($r{=}48$) against Cold-Start Full Scratch ($53.98\text{M}$) on OOD-HR.

On FLUX.1 ($N{=}50/200$), $W_0{+}$LoRA lifts decoder $R^2$ from $0.9037/0.9183$ to $0.9083/0.9223$. On same-stride $4\text{f}\!\to\!4\text{f}$ HunyuanVideo ($12$-clip OOD-HR), it cuts mean predicted motion-alignment warp magnitude $\text{flow}_{\text{mag}}$ (latent-grid pixels inside the interface deformable motion-alignment module; lower indicates less spurious spatial warping) by $29.1\%/28.9\%$ ($0.189/0.194 \to 0.134/0.138$) at matched $R^2$ ($0.9744/0.9780$ vs.\ $0.9761/0.9782$).

\begin{table*}[t]
  \centering
  \caption{Baseline control and protocol matrix. All methods are evaluated on identical source-disjoint test splits.}
  \label{tab:app_baselines}
  \footnotesize
  \setlength{\tabcolsep}{3.0pt}
  \begin{tabular*}{\textwidth}{@{\extracolsep{\fill}}lcccccc@{}}
    \toptoprule
    \rowcolor{HeaderBg}
    \shdr\textbf{Method Family} & \textbf{Scale} & \thdr{Params}{/ Unit} & \textbf{Paired Data} & \textbf{Graft} & \textbf{Losses} & \textbf{[Gen]} \\
    \headmidrule
    Anchor Hub (3D) & $O(N)$ & $22$--$26\text{M}$/half & Anchor $(z_k, z_{\text{w21}})$ & Pure-IO & Pullback+Perc. & No \\
    2D-DCT48 Hub & $O(N)$ & $21.5$--$25.8\text{M}$/half & Analytic DCT48 & Pure-IO & Spec.\ Pullback & No \\
    BiCyc Hub & $O(N^2)$ & $\sim 45\text{M}$/pair & Direct $(z_A, z_B)$ & Pure-IO & Cycle+L1/Perc. & No \\
    PW Spec./Dir. & $O(N^2)$ & $22$--$48\text{M}$/route & Direct $(z_A, z_B)$ & IO / $4\times$ & Pullback+Perc. & No \\
    PW Graft-$4\times$/Pro~\cite{nguyen2026crossspace} & $O(N^2)$ & $38.5$--$107.7\text{M}$ & Direct $1024^2$/$480\text{p}$ & $4\times$/$2\times$ & PB+DISTS+Grid & No \\
    PW+2-Step Flow & $O(N^2)$ & Graft-$4\times$+Flow & Direct (W21,LTX) & $4\times$ & 2-Step Flow & No \\
    PW DiT-Norm & $O(N^2)$ & $20.4\text{M}$/route & Direct FLUX$\to$W22 & $2\times$ & DiT-Norm $0.08\sigma$ & No \\
    Matched-Recipe PW & $O(N^2)$ & $47.9\text{M}$+ViT-18 & Direct $1.2\text{k}$ ($2.8\text{k}$s) & Full Sym. & $5$-Ph Ridge+PB+DiT & No \\
    \rowcolor{OursBg}
    \textbf{UniLatent (Ours)} & \textbf{$O(N)$} & \textbf{54M+30--64M} & \textbf{Anchor $(z_k, u^*)$} & \textbf{IO/Sym.} & \textbf{FFT-PB+Perc.+Cyc.} & \textbf{H3 ($72$)} \\
    \botbottomrule
  \end{tabular*}
\end{table*}

\begin{table*}[t]
  \centering
  \caption{Complete per-VAE deployment, truncated host-trunk, and exact executed-FLOPs accounting (measured via the PyTorch FLOP counter on A800-80GB at $480\text{p}, 33\text{f}$ 3D / $1024^2$ 2D) atop one shared frozen $53.98\text{M}$ ($108.0\text{\,MB}$ bf16) backbone. Across all $12$ non-anchor codecs, shared $W_0$ plus per-VAE LoRAs ($53.98 + 152.13 = 206.1\text{M}$) achieves a \textbf{$3.14\times$ backbone storage reduction} vs.\ $12$ duplicated $53.98\text{M}$ backbones ($647.8\text{M}$, saving $441.7\text{M}$ params), and a \textbf{$1.68\times$ total adapter storage reduction} when including all $12$ per-VAE I/O interfaces ($445.4\text{M}$ I/O: $651.6\text{M}$ vs.\ $1{,}093.2\text{M}$); compact $r{=}16$ LoRA ($4.28\text{M}$/VAE) totals only $105.3\text{M}$ ($1.85\times$ smaller than $194.3\text{M}$ Small Scratch, Table~\ref{tab:app_w1_compact}). Although mid-hierarchy grafting touches $46\%$--$89\%$ of CNN/ViT weights (deeper blocks carry more channels at low resolution), it executes only \textbf{$11.5\%$--$44.2\%$ of full pixel-VAE FLOPs} (skipping $55.8\%$--$88.5\%$ of pixel-side compute; e.g., Wan~2.1 executes $5.1\%$ decoder FLOPs [$61$ vs.\ $1{,}547\text{\,ms}$] and MiniMax-H3 executes $20.9\%$ total FLOPs [$1{,}208.6\text{M}$ active, $2.42\text{\,GB}$ truncated bf16 vs.\ $5.21\text{\,GB}$ full]). Patch-$4\times$ LTX-2.3 runs $100\%$ of its fast $193\text{\,ms}$ native trunk while bypassing $94.9\%$ of Wan~2.1's pixel decoder. Dynamic LoRA hot-swap takes $8.01$--$8.13\text{\,ms}$/half on 910B3 and $1.86$--$2.08\text{\,ms}$/half on A800.}
  \label{tab:app_params}
  \footnotesize
  \setlength{\tabcolsep}{3.0pt}
  \begin{tabular*}{\textwidth}{@{\extracolsep{\fill}}lccccccc@{}}
    \toptoprule
    \rowcolor{HeaderBg}
    \shdr\textbf{VAE Model} & \thdr{I/O}{(M)} & \textbf{$r$} & \thdr{LoRA}{(M)} & \thdr{Delta}{(MB)} & \textbf{Graft Mode} & \thdr{Trunc.\ Active Trunk}{Params (M) / bf16 MB} & \thdr{Exec.\ FLOPs}{Dec / Enc (Tot)} \\
    \headmidrule
    Wan 2.1 (Anchor) & 0.00 & --- & 0.00 & 0.0 & Identity ($\mathcal{U}$) & 90.7 / 126.9 (181\,MB) & 5.1\% / 24.5\% (\textbf{12.3\%}) \\
    Wan 2.2 (Known) & 31.33 & 48 & 11.76 & 86.2 & 3D $4\times$/$8\times$ & 625.6 / 704.7 (1.25\,GB) & 25.9\% / 23.9\% (\textbf{25.6\%}) \\
    CogVideoX (Known) & 31.42 & 48 & 11.76 & 86.4 & 3D $2\times$/$4\times$ & 183.5 / 215.6 (367\,MB) & 11.9\% / 10.7\% (\textbf{11.5\%}) \\
    HunyuanVideo (Un.) & 31.30 & 48 & 11.76 & 86.1 & 3D $2\times$/$4\times$ & 218.8 / 246.5 (438\,MB) & 18.9\% / 19.5\% (\textbf{19.1\%}) \\
    MiniMax-H3 (Un.) & 48.16 & 64 & 15.51 & 127.3 & ViT-18/$4\times$ & 1208.6 / 2603.9 (2.42\,GB) & 49.9\% / 0.0\% (\textbf{20.9\%}) \\
    LTX-2.3 (Un.) & 37.87 & 64 & 15.51 & 106.8 & 3D $4\times$ Wide & 726.1 / 726.1 (1.45\,GB) & 100\% / 100\% (patch-$4\times$) \\
    LTX-2 / LTX-Vid (Un.) & 26.73 & 48 & 11.76 & 77.0 & 3D $4\times$ & 1222.5 / 1246.9 (patch-$4\times$) & 100\% / 100\% (patch-$4\times$) \\
    Mochi-1 (Un.) & 18.39 & 48 & 11.52 & 59.8 & Pure-IO & 0.0 / 459.8 (0\,MB) & 0.0\% / 0.0\% (\textbf{0.0\%}) \\
    \softmid
    FLUX.1 (Un.) & 51.37 & 48 & 11.76 & 126.3 & 2D $2\times$/$4\times$ Wide & 60.6 / 83.8 (121\,MB) & 15.9\% / 72.9\% (\textbf{34.1\%}) \\
    SD 2.1 (Known) & 51.37 & 48 & 11.76 & 126.3 & 2D $2\times$/$4\times$ Wide & 60.5 / 83.7 (121\,MB) & 15.9\% / 72.9\% (\textbf{34.0\%}) \\
    SDXL (Known) & 41.25 & 48 & 11.76 & 106.0 & 2D $2\times$/$4\times$ & 60.5 / 83.7 (121\,MB) & 15.9\% / 72.9\% (\textbf{34.0\%}) \\
    DC-AE $32\times$ (Known) & 49.52 & 64 & 15.51 & 130.1 & 2D $2\times$/$4\times$ & 306.6 / 312.3 (613\,MB) & 70.4\% / 23.1\% (\textbf{44.2\%}) \\
    \botbottomrule
  \end{tabular*}
\end{table*}

\begin{table*}[t]
  \centering
  \caption{Strict same-configuration quality, bridge latency, and peak memory across \textbf{Ascend~910B3 NPU} (top) and complete \textbf{NVIDIA~A800-SXM4-80GB GPU} verification (bottom; all $12$ matching 3D+2D routes, CUDA~13.2, PyTorch~2.15, bf16; LoRA $91$-layer hot-swap $1.86$/$2.08\text{\,ms}$ per half for $r{=}48/64$). Every tested 3D route accelerates on both NPU ($1.98\times$--$32.8\times$) and A800 ($1.69\times$--$18.97\times$, saving up to $7.3\text{\,GB}$ VRAM on H3$\to$HY). Pure-IO and Full Graft are reported separately without mixing fidelity from one mode with speedup from another.}
  \label{tab:app_sameconfig}
  \footnotesize
  \setlength{\tabcolsep}{3.0pt}
  \begin{tabular*}{\textwidth}{@{\extracolsep{\fill}}llccccc@{}}
    \toptoprule
    \rowcolor{HeaderBg}
    \shdr\textbf{Route (Res., Hardware)} & \textbf{Mode} & \textbf{PSNR$\uparrow$} & \thdr{Alex}{LP$\downarrow$} & \thdr{Bridge}{(ms)} & \thdr{PixelRT}{(ms)} & \thdr{Speedup /}{Peak Mem.} \\
    \headmidrule
    \multicolumn{7}{@{}l}{\textit{Ascend 910B3 NPU (bf16, dynamic LoRA hot-swap $8.01$--$8.13\text{\,ms}$/half)}} \\
    H3 $\to$ W21 ($480\text{p}, 33\text{f}$) & Pure-IO & 28.93 & .110 & \textbf{184.4} & 6049 & \textbf{32.8$\times$} / 3.6\,GB \\
    \rowcolor{OursBg}
    H3 $\to$ W21 ($480\text{p}, 33\text{f}$) & Full Graft (ViT-18) & \textbf{34.97} & \textbf{.037} & 1469 & 6049 & \textbf{4.12$\times$} / 10.8\,GB \\
    H3 $\to$ W22 ($480\text{p}, 33\text{f}$) & Full Graft (2-hop) & \textbf{33.88} & \textbf{.044} & 1865 & 5533 & \textbf{2.97$\times$} / 12.3\,GB \\
    H3 $\to$ HY ($480\text{p}, 33\text{f}$) & Full Graft (2-hop) & \textbf{33.40} & \textbf{.050} & 2000 & 6530 & \textbf{3.27$\times$} / 15.1\,GB \\
    LTX-2.3 $\to$ W21 ($480\text{p}, 33\text{f}$) & Full Graft ($4\times$) & \textbf{33.06} & \textbf{.055} & 627 & 1242 & \textbf{1.98$\times$} / 9.2\,GB \\
    W21 $\to$ LTX-2.3 ($480\text{p}, 33\text{f}$) & Full Graft ($4\times$) & \textbf{31.56} & \textbf{.076} & 858 & 1980 & \textbf{2.31$\times$} / 14.1\,GB \\
    FLUX $\to$ W21 ($1024^2$ 2D) & Pure-IO & 36.22 & .034 & \textbf{50.7} & 186.7 & \textbf{3.68$\times$} / 2.3\,GB \\
    \rowcolor{OursBg}
    FLUX $\to$ W21 ($1024^2$ 2D) & Full Graft (1-hop) & \textbf{40.54} & \textbf{.009} & 110.7 & 186.7 & \textbf{1.69$\times$} / 5.7\,GB \\
    FLUX $\to$ SDXL ($1024^2$ 2D) & Pure-IO (2-hop) & 30.47 & .186 & \textbf{98.4} & 145.1 & \textbf{1.47$\times$} / 2.6\,GB \\
    FLUX $\to$ SDXL ($1024^2$ 2D) & Full Graft (2-hop) & \textbf{33.33} & \textbf{.049} & 256.7 & 145.1 & 0.57$\times$ / 6.6\,GB \\
    DC-AE $32\times$ $\to$ FLUX ($1024^2$ 2D) & Pure-IO (2-hop) & 31.33 & .112 & \textbf{140.2} & 162.7 & \textbf{1.16$\times$} / 2.9\,GB \\
    DC-AE $32\times$ $\to$ FLUX ($1024^2$ 2D) & Full Graft (2-hop) & \textbf{33.74} & \textbf{.062} & 340.3 & 162.7 & 0.48$\times$ / 7.2\,GB \\
    \softmid
    \multicolumn{7}{@{}l}{\textit{Complete Cross-Hardware Verification: NVIDIA A800-SXM4-80GB GPU (bf16, LoRA hot-swap $1.86$/$2.08\text{\,ms}$/half)}} \\
    H3 $\to$ W21 ($480\text{p}, 33\text{f}$) & Pure-IO & 28.93 & .110 & \textbf{153.4} & 2910 & \textbf{18.97$\times$} / 4.2\,GB \\
    \rowcolor{OursBg}
    H3 $\to$ W21 ($480\text{p}, 33\text{f}$) & Full Graft (ViT-18) & \textbf{34.97} & \textbf{.037} & 1176 & 2910 & \textbf{2.47$\times$} / 7.6\,GB \\
    H3 $\to$ W22 ($480\text{p}, 33\text{f}$) & Full Graft (2-hop) & \textbf{33.88} & \textbf{.044} & 1488 & 2511 & \textbf{1.69$\times$} / 7.6\,GB \\
    H3 $\to$ HY ($480\text{p}, 33\text{f}$) & Full Graft (2-hop) & \textbf{33.40} & \textbf{.050} & 1659 & 3449 & \textbf{2.08$\times$} / 11.6\,GB \\
    LTX-2.3 $\to$ W21 ($480\text{p}, 33\text{f}$) & Full Graft ($4\times$) & \textbf{33.06} & \textbf{.055} & 567 & 1168 & \textbf{2.06$\times$} / 4.3\,GB \\
    W21 $\to$ LTX-2.3 ($480\text{p}, 33\text{f}$) & Full Graft ($4\times$) & \textbf{31.56} & \textbf{.076} & 766 & 1786 & \textbf{2.33$\times$} / 8.6\,GB \\
    FLUX $\to$ W21 ($1024^2$ 2D) & Pure-IO & 36.22 & .034 & \textbf{29.3} & 193.4 & \textbf{6.61$\times$} / 1.6\,GB \\
    \rowcolor{OursBg}
    FLUX $\to$ W21 ($1024^2$ 2D) & Full Graft (1-hop) & \textbf{40.54} & \textbf{.009} & 89.0 & 193.4 & \textbf{2.17$\times$} / 2.3\,GB \\
    FLUX $\to$ SDXL ($1024^2$ 2D) & Pure-IO (2-hop) & 30.47 & .186 & \textbf{57.1} & 162.6 & \textbf{2.85$\times$} / 1.6\,GB \\
    FLUX $\to$ SDXL ($1024^2$ 2D) & Full Graft (2-hop) & \textbf{33.33} & \textbf{.049} & 217.9 & 162.6 & 0.75$\times$ / 2.7\,GB \\
    DC-AE $32\times$ $\to$ FLUX ($1024^2$ 2D) & Pure-IO (2-hop) & 31.33 & .112 & \textbf{59.4} & 196.7 & \textbf{3.31$\times$} / 1.6\,GB \\
    DC-AE $32\times$ $\to$ FLUX ($1024^2$ 2D) & Full Graft (2-hop) & \textbf{33.74} & \textbf{.062} & 300.6 & 196.7 & 0.65$\times$ / 2.9\,GB \\
    \botbottomrule
  \end{tabular*}
\end{table*}

\section{Extended Quantitative Matrices (Controlled Ablations, Multi-Cycle \texorpdfstring{$137\text{f}$}{137f}, App~6, Curated-\texorpdfstring{$16$}{16}, and Uncertainty)}
\label{app:extended}

\begin{figure*}[t]
  \centering
  \includegraphics[width=\textwidth]{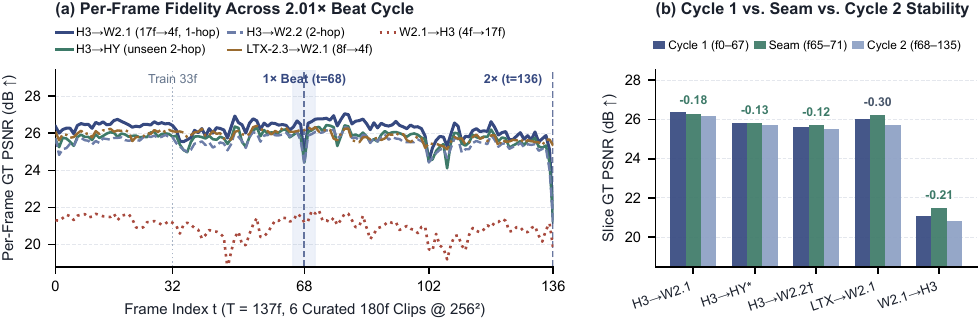}
  \caption{\textbf{Multi-cycle temporal extrapolation across $2.01\times$ the full $68$-frame $\operatorname{lcm}(17,4)$ beat period ($T{=}137\text{f}$, $6$ curated $180\text{f}$ clips at $256^2$).} \textbf{(a)}~Per-frame GT PSNR stays flat across both the $t{=}68$ beat boundary and Cycle~2 ($t{=}68\dots135$) on single-hop, unseen-to-known$^\dagger$, and unseen-to-unseen$^*$ two-hop routes. \textbf{(b)}~Cycle~1 vs.\ beat-seam ($f_{65\text{--}71}$) vs.\ Cycle~2 drift stays within $0.12$--$0.21\text{\,dB}$ across all coprime $17\text{f}\!\leftrightarrow\!4\text{f}$ routes.}
  \label{fig:app_multicycle}
\end{figure*}

Figure~\ref{fig:app_multicycle} and Tables~\ref{tab:app_w3}--\ref{tab:app_genshift} provide complete extended benchmarks covering the full $28$-run controlled mechanism attribution (including pretrained vs.\ random frozen substrate+LoRA and standalone small scratch backbones across high-rank coprime H3, compact $r{=}16$ unseen FLUX.1/HunyuanVideo in Table~\ref{tab:app_w1_compact}, phase-prior isolation, $3$D-FFT pullback decomposition, and $3$-regime strict zero-custom default onboarding), multi-cycle temporal extrapolation across $2.01\times$ the $68$-frame beat cycle ($T{=}33,65,81,137\text{f}$), App~6 native $\mathcal{U}$-compositing versus cached-source and pairwise target-space blending, Curated-$16$ native $1024^2$ stills against matched $O(N)$ 2D-DCT48 and PixelRT ceilings, full $65\text{f}$/InsAVE-$4$ routes, expanded $N{=}46$-clip $480\text{p}$ uncertainty audits, all $40$ cross-modal $2\text{D}\!\leftrightarrow\!3\text{D}$ routes, OpenCLIP ViT-H-14 semantic/temporal downstream audits, and cross-generator \textbf{[Gen]} off-manifold shift audits across SDXL~1.0, 5B Wan~2.2, and MiniMax-H3.

\begin{table*}[t]
  \centering
  \caption{Controlled mechanism attribution on coprime $17\text{f}\!\leftrightarrow\!4\text{f}$ MiniMax-H3 (Blocks~A--E: $16$ runs, identical split, seed, optimizer, and Stage-1 budget; $12$-clip $480\text{p}$ mean$\pm$std and $65\text{f}$ OOD-Long) and strict $3$-rule zero-custom default onboarding across \textbf{three distinct unseen regimes} (Block~F: uniform $\text{lr}{=}2{\times}10^{-4}$, $1.8\text{k}{+}0.8\text{k}$ steps, $p{=}0.30/\sigma{=}0.04$, zero Wide/Anti-Grid/Src-Consistent/VGG-LP tweaks: $32\times$ LTX-2.3 enc, $32\times$ LTX-2.3 hard dec, and bidirectional 2D FLUX.1$\leftrightarrow$W21 on Curated-$16$ $1024^2$ and OOD-HR-$12$ $480{\times}832$). On $65\text{f}$ Block~B, pullback trades overall PSNR ($18.30\!\to\!17.83\text{\,dB}$) for sharper perceptual/boundary fidelity (LP $.312\!\to\!.296$, $f_{0\text{--}8}$ $19.66\!\to\!21.00$, tP $27.30\!\to\!28.10\text{\,dB}$). Pure-IO OOD $R^2$ curves (steps $100\dots600$): $W_{\text{rand}}{+}$LoRA $.769/.806/.841/.866/.886/.899$ vs.\ $W_0{+}$LoRA $.768/.800/.830/.855/.874/.887$.}
  \label{tab:app_w3}
  \footnotesize
  \setlength{\tabcolsep}{3.0pt}
  \begin{tabular*}{\textwidth}{@{\extracolsep{\fill}}lcccccc@{}}
    \toptoprule
    \rowcolor{HeaderBg}
    \shdr\textbf{Controlled Variant (Trainable BB)} & \thdr{480p 1-Hop}{GT PSNR$\uparrow$} & \thdr{Boundary}{$f_{0\text{--}8}$ / tP$\uparrow$} & \thdr{480p LPIPS}{Alex / VGG$\downarrow$} & \thdr{0-Shot 2-Hop}{W22 / HY$\uparrow$} & \thdr{65f Long}{GT / LP} & \textbf{SSIM$\uparrow$} \\
    \headmidrule
    \multicolumn{7}{@{}l}{\textit{Block A: Phase Prior Isolation (Full Graft H3$\to$W21, 800 S1 steps, Frozen+LoRA 7.84M)}} \\
    No Phase Prior (Random Init) & $21.39\pm2.48$ & 20.54 / 33.62 & .3095 / .4567 & 21.64 / 21.35 & 20.76 / .402 & .7720 \\
    $R{=}1$ Pooled Ridge (Phase-Agnostic) & $28.85\pm4.27$ & 26.20 / 35.27 & .0995 / .1807 & 28.72 / 28.57 & 25.75 / .108 & .9054 \\
    \rowcolor{OursBg}
    \textbf{Multi-Phase Analytic Ridge (Ours)} & \textbf{31.75$\pm$2.67} & \textbf{30.31 / 40.03} & \textbf{.0499 / .1335} & \textbf{31.22 / 31.07} & \textbf{28.22 / .088} & \textbf{.9367} \\
    \softmid
    \multicolumn{7}{@{}l}{\textit{Block B: Offline 3D-FFT Pullback Isolation (Grafted W21$\to$H3, $545.6\times$ aniso., 1000 S1 steps, LoRA 7.67M)}} \\
    Isotropic Latent MSE & $22.77\pm3.67$ & 20.80 / 31.69 & .2167 / .3177 & --- & 18.30 / .312 & .7880 \\
    Channel-Diagonal Pullback Only & $24.19\pm3.07$ & 23.39 / 32.67 & .2017 / .3042 & --- & 18.00 / .308 & .7987 \\
    \rowcolor{OursBg}
    \textbf{Full 3D-FFT Pullback (Ours)} & \textbf{24.66$\pm$3.26} & \textbf{24.14 / 33.30} & \textbf{.1960 / .3033} & --- & 17.83 / \textbf{.296} & \textbf{.8073} \\
    \softmid
    \multicolumn{7}{@{}l}{\textit{Block C: Backbone Attribution under Full Graft (H3$\to$W21, 800 S1 steps, fixed graft + phase + pullback)}} \\
    Cold-Start Scratch (27.3M copy) & $31.79\pm2.70$ & 30.44 / 40.04 & .0499 / .1320 & 31.27 / 31.11 & 28.25 / .088 & .9340 \\
    Small Independent Scratch (8.17M copy) & $31.70\pm2.72$ & 30.43 / 39.99 & .0500 / .1338 & 31.22 / 31.06 & 28.05 / .086 & .9315 \\
    Pretrained Full-FT (27.3M, mutates $W_0$) & $31.75\pm2.64$ & 30.43 / 40.02 & .0503 / .1331 & 31.18 / 31.00 & 28.19 / .087 & .9323 \\
    Random Frozen $W_{\text{rand}}$ + LoRA (7.84M) & \textbf{31.86$\pm$2.61} & \textbf{30.59 / 40.05} & .0504 / \textbf{.1309} & \textbf{31.32 / 31.17} & 28.22 / \textbf{.087} & .9321 \\
    \rowcolor{OursBg}
    \textbf{Pretrained Frozen $W_0$ + LoRA (7.84M)} & $31.75\pm2.67$ & 30.31 / 40.03 & \textbf{.0499} / .1335 & 31.22 / 31.07 & 28.22 / .088 & \textbf{.9367} \\
    \softmid
    \multicolumn{7}{@{}l}{\textit{Block D: Graft-Free Pure-IO Backbone Attribution (H3$\to$W21, 600 S1 steps, zero host graft)}} \\
    Pure-IO Cold-Start Scratch (27.3M copy) & \textbf{25.45$\pm$3.34} & \textbf{24.01 / 33.94} & \textbf{.2280 / .3254} & \textbf{25.61 / 25.50} & \textbf{21.63 / .301} & .8265 \\
    Pure-IO Small Scratch (8.17M copy) & $25.18\pm3.36$ & 23.77 / 33.87 & .2352 / .3363 & 25.31 / 25.21 & 21.56 / .309 & \textbf{.8286} \\
    Pure-IO Pretrained Full-FT (27.3M) & $24.78\pm3.15$ & 23.40 / 33.79 & .2496 / .3535 & 24.88 / 24.76 & 21.39 / .326 & .8193 \\
    Pure-IO Rand.\ Frozen $W_{\text{rand}}$ + LoRA (7.84M) & $25.03\pm3.23$ & 23.69 / 33.91 & .2401 / .3449 & 25.20 / 25.08 & 21.44 / .315 & .8256 \\
    \rowcolor{OursBg}
    \textbf{Pure-IO Pre.\ Frozen $W_0$ + LoRA (7.84M)} & $24.73\pm3.19$ & 23.32 / 33.79 & .2512 / .3507 & 24.85 / 24.72 & 21.28 / .332 & .8163 \\
    \softmid
    \multicolumn{7}{@{}l}{\textit{Block E: Canonical-$\mathcal{U}$ Decoder Backbone Isolation (Grafted W21$\to$H3, 1000 S1 steps, LoRA 7.67M)}} \\
    Random Frozen $W_{\text{rand}}$ + LoRA (7.67M) & $24.56\pm3.27$ & 24.06 / \textbf{33.38} & .1963 / \textbf{.3023} & --- & \textbf{18.07 / .296} & \textbf{.8080} \\
    \rowcolor{OursBg}
    \textbf{Pretrained Frozen $W_0$ + LoRA (7.67M)} & \textbf{24.66$\pm$3.26} & \textbf{24.14} / 33.30 & \textbf{.1960} / .3033 & --- & 17.83 / \textbf{.296} & .8073 \\
    \softmid
    \multicolumn{7}{@{}l}{\textit{Block F: Strict 3-Rule Zero-Custom Default vs.\ Full Recipe Across Three Unseen Regimes (3D Enc, Hard 3D Dec, 2D Bidir.)}} \\
    LTX-2.3$\to$W21: 3-Rule Default & $31.94$ & --- / $40.52$ & $.0743$ / $.1591$ & InsAVE $28.09$ & $28.16$ / $.117$ & $.9170$ \\
    \rowcolor{OursBg}
    \textbf{LTX-2.3$\to$W21: Full Recipe} & \textbf{33.06} & --- / \textbf{41.43} & \textbf{.0551 / .1164} & \textbf{InsAVE 29.19} & \textbf{29.04 / .107} & \textbf{.9424} \\
    W21$\to$LTX-2.3: 3-Rule Default & $28.25$ & --- / $38.20$ & $.1491$ / $.2783$ & InsAVE $26.83$ & $25.41$ / $.187$ & $.8718$ \\
    \rowcolor{OursBg}
    \textbf{W21$\to$LTX-2.3: Full Recipe} & \textbf{31.56} & --- / \textbf{40.72} & \textbf{.0764 / .1940} & \textbf{InsAVE 28.65} & \textbf{27.82 / .142} & \textbf{.9214} \\
    FLUX$\leftrightarrow$W21: 3-Rule (Cur16) & $28.55$/$25.17$ & $36.1$/$31.3$ & \textbf{.059}/$.141$ & $31.3$/$25.6$ & \textbf{.098}/$.241$ & $.852$/$.776$ \\
    \rowcolor{OursBg}
    \textbf{FLUX$\leftrightarrow$W21: Full (Cur16)} & \textbf{29.25/25.57} & \textbf{38.8/33.4} & $.074$/\textbf{.114} & \textbf{32.3/26.2} & $.101$/\textbf{.200} & \textbf{.860/.799} \\
    \botbottomrule
  \end{tabular*}
\end{table*}

\begin{table*}[t]
  \centering
  \caption{Controlled $9$-run compact-$r{=}16$ LoRA attribution on unseen in-family 3D (HunyuanVideo, $12$-clip $480\text{p}$) and 2D (FLUX.1, Curated-$16$ $1024^2$ and OOD-HR-$12$ $480{\times}832$) codecs under Pure-IO (zero host graft, $800$ S1 steps, seed~$2027$). One frozen $53.98\text{M}$ substrate $+$ compact $r{=}16$ LoRA ($4.28\text{M}$/VAE) requires only \textbf{$105.3\text{M}$ total backbone parameters across $12$ non-anchor VAEs}---\textbf{$1.85\times$ smaller than $16.19\text{M}$ Small Independent Scratch ($194.3\text{M}$)} and $6.15\times$ smaller than $12$ full copies ($647.8\text{M}$). At $3.78\times$ fewer per-VAE backbone parameters, pretrained $W_0{+}$LoRA ($r{=}16$) beats Small Scratch on \textbf{all three decoding suites} ($3/3$ lowest Alex LPIPS and highest $\text{dec}\,R^2$, up to $+0.61\text{\,dB}$ over $W_{\text{rand}}$ on full OOD-12 W21$\to$FLUX) and cuts scarce-data Hunyuan warp drift ($\text{flow}_{\text{mag}}$) by $15.1\%$ vs.\ $W_{\text{rand}}$ ($0.1043$ vs.\ $0.1228$), whereas random frozen $W_{\text{rand}}{+}$LoRA already matches or beats Small Scratch on encoding---demonstrating that the frozen wide substrate primarily acts as a high-capacity parameter-sharing scaffold while Known-6 pretraining regularizes decoding perceptual quality and motion-warp drift.}
  \label{tab:app_w1_compact}
  \footnotesize
  \setlength{\tabcolsep}{3.0pt}
  \begin{tabular*}{\textwidth}{@{\extracolsep{\fill}}lcccccc@{}}
    \toptoprule
    \rowcolor{HeaderBg}
    \shdr\textbf{Suite \& Variant (Pure-IO, 800 S1)} & \thdr{BB / VAE}{(12-VAE)} & \thdr{Enc (Src$\to$W21)}{PSNR$\uparrow$ / LP$\downarrow$} & \thdr{Dec (W21$\to$Src)}{PSNR$\uparrow$ / LP$\downarrow$} & \thdr{Alt.\ Metric}{(OOD-12 / Drift)} & \textbf{Enc $R^2$} & \textbf{Dec $R^2$} \\
    \headmidrule
    \multicolumn{7}{@{}l}{\textit{Unseen 3D HunyuanVideo ($N{=}50$ Scarce Clips, $12$-Clip $480\text{p}$ OOD-HR Real-Pixel Eval)}} \\
    Small Independent Scratch & 16.2M (194M) & \textbf{28.97 / .1076} & 28.86 / .1096 & $\text{flow}$ \textbf{0.0979} & \textbf{.9528} & .9735 \\
    Rand.\ Frozen $W_{\text{rand}}$+$r{=}16$ & \textbf{4.28M (105M)} & 28.88 / .1097 & 28.82 / .1149 & $\text{flow}$ 0.1228 & .9497 & .9737 \\
    \rowcolor{OursBg}
    \textbf{Pre.\ Frozen $W_0$+$r{=}16$} & \textbf{4.28M (105M)} & 28.62 / .1241 & \textbf{28.91 / .1071} & $\text{flow}$ \textbf{0.1043} ($-15\%$) & .9473 & \textbf{.9748} \\
    \softmid
    \multicolumn{7}{@{}l}{\textit{Unseen 2D FLUX.1 ($N{=}50$ Scarce Images, Curated-$16$ $1024^2$ Primary / OOD-HR-$12$ $480{\times}832$ Alt.)}} \\
    Small Independent Scratch & 16.2M (194M) & 24.52 / \textbf{.1541} & 22.64 / .2458 & 31.05 / 27.52 (.132) & .9117 & .8238 \\
    Rand.\ Frozen $W_{\text{rand}}$+$r{=}16$ & \textbf{4.28M (105M)} & \textbf{24.53} / .1547 & \textbf{22.71} / .2476 & \textbf{31.40 / 28.00} (.136) & \textbf{.9126} & .8270 \\
    \rowcolor{OursBg}
    \textbf{Pre.\ Frozen $W_0$+$r{=}16$} & \textbf{4.28M (105M)} & 24.34 / .1655 & 22.70 / \textbf{.2440} & 30.29 / 27.68 (\textbf{.128}) & .9068 & \textbf{.8285} \\
    \softmid
    \multicolumn{7}{@{}l}{\textit{Unseen 2D FLUX.1 (Full $1{,}024$ Images, Curated-$16$ $1024^2$ Primary / OOD-HR-$12$ $480{\times}832$ Alt.)}} \\
    Small Independent Scratch & 16.2M (194M) & 24.69 / \textbf{.1564} & 23.00 / .2456 & \textbf{31.40} / 28.87 (.130) & \textbf{.9103} & .8315 \\
    Rand.\ Frozen $W_{\text{rand}}$+$r{=}16$ & \textbf{4.28M (105M)} & \textbf{24.72} / .1566 & \textbf{23.01} / .2472 & 31.23 / 28.37 (.131) & .9095 & .8312 \\
    \rowcolor{OursBg}
    \textbf{Pre.\ Frozen $W_0$+$r{=}16$} & \textbf{4.28M (105M)} & 24.53 / .1642 & 23.00 / \textbf{.2402} & 30.71 / \textbf{28.98} (\textbf{.122}) & .9091 & \textbf{.8355} \\
    \botbottomrule
  \end{tabular*}
\end{table*}

\begin{table*}[t]
  \centering
  \caption{App~6 native $\mathcal{U}$-compositing vs.\ target-space mapped blending ($\tilde{z}_C = M_C \odot T_{A\to C}(z_A) + (1{-}M_C)\odot T_{B\to C}(z_B)$) and target-space Oracle blend on $6$ $480\text{p}$ clips ($33\text{f}$). Seam PSNR measures pixels within $\pm 32\text{\,px}$ of the mask transition. Bottom: same-session $M{=}2\!\to\!K{=}3$ broadcast decomposition separating source encodes (H3 $1{,}658$, HY $996\text{\,ms}$), target decodes (W2.1 $10$, W2.2 $768$, LTX-2.3 $1{,}163$, HY $904\text{\,ms}$), and LoRA hot-swap ($8.0\text{\,ms}$/half).}
  \label{tab:app_ucomp}
  \footnotesize
  \setlength{\tabcolsep}{3.0pt}
  \begin{tabular*}{\textwidth}{@{\extracolsep{\fill}}lccccc@{}}
    \toptoprule
    \rowcolor{HeaderBg}
    \shdr\textbf{Compositing Task (Target)} & \thdr{Tgt-Space Blend}{PSNR / Seam / LP} & \thdr{Native $\mathcal{U}$-Comp (Ours)}{PSNR / Seam / LP} & \thdr{$\Delta$ PSNR}{/ Seam} & \thdr{$\Delta$ Alex}{LP} & \thdr{Tgt-Oracle}{PSNR / Seam} \\
    \headmidrule
    H3$+$HY $\to$ LTX-2.3 Split ($32\times$) & 27.68 / 25.11 / .1559 & \textbf{28.66 / 26.27 / .1237} & \textbf{$+0.98$/$+1.16$} & \textbf{$-20.7\%$} & 30.47 / 27.31 \\
    H3$+$HY $\to$ LTX-2.3 Box ($32\times$) & 26.71 / 24.84 / .2041 & \textbf{27.87 / 25.97 / .1614} & \textbf{$+1.16$/$+1.13$} & \textbf{$-20.9\%$} & 29.18 / 26.88 \\
    H3$+$W21 $\to$ W21 Split ($8\times$) & 29.98 / 26.72 / .0852 & 29.98 / 26.72 / .0852 & $0.00$/$0.00$ & $0.0\%$ & 30.57 / 26.60 \\
    HY$+$LTX $\to$ W22 Box ($16\times$) & \textbf{28.54 / 26.61 / .1474} & 28.33 / 26.22 / .1507 & $-0.21$/$-0.39$ & $+2.2\%$ & 29.02 / 26.06 \\
    \softmid
    \rowcolor{OursBg}
    \multicolumn{2}{@{}l}{\textbf{$K{=}3$ \{W2.1, W2.2, LTX-2.3\}}} & \textbf{4,452\,ms ($O(M{+}K)$)} & \multicolumn{2}{c}{6,540\,ms Cached / 12,432\,ms PW} & \textbf{1.47$\times$ / 2.79$\times$} \\
    \rowcolor{OursBg}
    \multicolumn{2}{@{}l}{\textbf{$K{=}3$ \{W2.2, LTX-2.3, HY\}}} & \textbf{5,744\,ms ($O(M{+}K)$)} & \multicolumn{2}{c}{8,072\,ms Cached / 14,236\,ms PW} & \textbf{1.41$\times$ / 2.48$\times$} \\
    \botbottomrule
  \end{tabular*}
\end{table*}

\begin{table*}[t]
  \centering
  \caption{Complete $65$-frame OOD-Long ($12$ clips, $65{\times}256^2$) and external bright-daylight InsAVE-4 ($4$ clips, $33{\times}480{\times}832$) results across anchor-onboarded UniLatent routes (GT PSNR$\uparrow$ / Oracle PSNR$\uparrow$ / Alex LPIPS$\downarrow$).}
  \label{tab:app_65f_insave}
  \footnotesize
  \begin{tabular*}{\textwidth}{@{\extracolsep{\fill}}lcccccc@{}}
    \toptoprule
    \rowcolor{HeaderBg}
    \shdr\textbf{Directed 3D Route} & \multicolumn{3}{c}{\textbf{65f OOD-Long (12 Clips)}} & \multicolumn{3}{c}{\textbf{InsAVE-4 Bright Daylight (4 Clips)}} \\
    \cgrule{2-4}\cgrule{5-7}
    \rowcolor{HeaderBg}
    \shdr & \textbf{GT PSNR$\uparrow$} & \textbf{Ora PSNR$\uparrow$} & \textbf{GT tP$\uparrow$ / LP$\downarrow$} & \textbf{GT PSNR$\uparrow$} & \textbf{Ora PSNR$\uparrow$} & \textbf{GT SSIM$\uparrow$ / LP$\downarrow$} \\
    \headmidrule
    HunyuanVideo $\to$ Wan 2.1 & 31.32 & 33.00 & 37.61 / .0555 & 30.94 & 32.73 & .9170 / .0482 \\
    Wan 2.1 $\to$ Wan 2.2 & 30.95 & 31.89 & 37.80 / .0571 & --- & --- & --- \\
    Wan 2.2 $\to$ Wan 2.1 & 30.76 & 32.07 & 37.48 / .0613 & 29.73 & 30.91 & .8915 / .0596 \\
    Wan 2.1 $\to$ HunyuanVideo & 30.60 & 31.50 & 37.40 / .0723 & --- & --- & --- \\
    CogVideoX $\to$ Wan 2.1 & 30.15 & 31.63 & 37.08 / .0631 & 30.16 & 31.66 & .9078 / .0534 \\
    MiniMax-H3 $\to$ Wan 2.1 & 29.95 & 31.00 & 37.33 / .0754 & 29.73 & 30.86 & .8878 / .0784 \\
    Wan 2.1 $\to$ CogVideoX & 29.90 & 31.90 & 37.03 / .0821 & --- & --- & --- \\
    MiniMax-H3 $\to$ Wan 2.2 & 29.21 & 29.67 & 36.76 / .0868 & 28.73 & 29.23 & .8654 / .0921 \\
    LTX-2.3 $\to$ Wan 2.1 & 29.04 & 29.69 & 36.59 / .1067 & 29.19 & 30.02 & .8760 / .1144 \\
    MiniMax-H3 $\to$ HunyuanVideo & 28.83 & 29.41 & 36.22 / .1023 & 28.60 & 29.18 & .8653 / .1143 \\
    Wan 2.1 $\to$ LTX-2.3 & 27.82 & 29.02 & 36.50 / .1419 & 28.65 & 30.07 & .8674 / .1135 \\
    LTX-Video $\to$ Wan 2.1 & 27.44 & 27.90 & 35.43 / .1411 & --- & --- & --- \\
    LTX-2 $\to$ Wan 2.1 & 26.86 & 27.26 & 35.51 / .1319 & --- & --- & --- \\
    Wan 2.1 $\to$ MiniMax-H3 & 23.03 & 23.71 & 31.50 / .2027 & 23.50 & 23.88 & .6687 / .2302 \\
    Mochi-1 $\to$ Wan 2.1 (Pure-IO) & 22.62 & 22.77 & 31.85 / .2865 & --- & --- & --- \\
    \botbottomrule
  \end{tabular*}
\end{table*}

\begin{table*}[t]
  \centering
  \caption{Curated-$16$ dense high-frequency native $1024^2$ stills (mean$\pm$std vs.\ GT, plus paired $10{,}000$-resample $95\%$ bootstrap CIs on $\Delta\text{PSNR}_{\text{Uni}-\text{DCT48}}$): direct comparison against matched $O(N)$ 2D-DCT48 Hub and PixelRT ceiling, plus $512^2$ ID and $1024^2$ OOD-HR $30$-route means.}
  \label{tab:app_curated2d}
  \footnotesize
  \setlength{\tabcolsep}{3.0pt}
  \begin{tabular*}{\textwidth}{@{\extracolsep{\fill}}lcccc@{}}
    \toptoprule
    \rowcolor{HeaderBg}
    \shdr\textbf{2D Route (Curated-16)} & \thdr{PixelRT Ceiling}{(PSNR / LP)} & \thdr{2D-DCT48 Hub}{($O(N)$, PSNR / LP)} & \thdr{UniLatent (Ours)}{($O(N)$, PSNR / LP)} & \thdr{LPIPS vs.\ DCT48}{(Paired $\Delta$ 95\% CI)} \\
    \headmidrule
    FLUX.1 $\to$ Wan 2.1 & $29.95\pm4.52$ / .0452 & --- & \textbf{29.25$\pm$4.33 / .0735} & $[-0.99,-0.44]$ vs.\ RT \\
    FLUX.1 $\to$ SD 2.1 & $26.70\pm4.50$ / .0691 & $25.47\pm4.20$ / .2626 & \textbf{25.80$\pm$3.73 / .1050} & \textbf{$-60.0\%$} ($[-0.28,+0.92]$) \\
    SDXL $\to$ FLUX.1 & $26.77\pm4.41$ / .0670 & $24.10\pm3.71$ / .3315 & \textbf{24.55$\pm$3.28 / .1631} & \textbf{$-50.8\%$} ($[-0.02,+1.10]$) \\
    SD 2.1 $\to$ FLUX.1 & $26.69\pm4.51$ / .0696 & $24.68\pm4.03$ / .3183 & $24.45\pm3.57$ / \textbf{.1615} & \textbf{$-49.3\%$} ($[-0.64,+0.25]$) \\
    FLUX.1 $\to$ SDXL & $26.80\pm4.44$ / .0666 & $23.58\pm3.45$ / .3544 & \textbf{24.19$\pm$3.35 / .1619} & \textbf{$-54.3\%$} ($[+0.18,+1.08]$) \\
    DC-AE $32\times$ $\to$ FLUX.1 & $25.17\pm4.71$ / .0850 & $23.01\pm3.53$ / .4157 & $22.23\pm2.57$ / \textbf{.2808} & \textbf{$-32.5\%$} ($[-1.52,0.00]$) \\
    DC-AE $32\times$ $\to$ SDXL & $25.37\pm4.70$ / .0998 & $22.48\pm3.30$ / .4603 & $21.84\pm2.56$ / \textbf{.2906} & \textbf{$-36.9\%$} ($[-1.32,+0.07]$) \\
    \softmid
    \rowcolor{OursBg}
    \textbf{30-Route Mean (ID / OOD)} & --- & --- & \textbf{31.55 (.061) / 36.15 (.036)} & Ora: 32.58 / 36.81 \\
    \botbottomrule
  \end{tabular*}
  \vspace{-2pt}
  {\footnotesize On dense native $1024^2$ stills, UniLatent cuts LPIPS by $32.5\%$--$60.0\%$ on every route vs.\ $O(N)$ 2D-DCT48 (while $32\times$ DC-AE two-hop trails DCT48 slightly in pixel PSNR by $0.64$--$0.78\text{\,dB}$).}
\end{table*}

\begin{table*}[t]
  \centering
  \caption{Cross-clip uncertainty and expanded $N{=}46$-clip $480\text{p}$ statistical power audit ($10{,}000$-resample $95\%$ bootstrap CIs): top shows $N{=}12$ OOD-HR (std reflects inter-clip scene difficulty) with Alex/VGG LPIPS; middle expands to $N{=}30$ GT-referenced clips ($12$ OOD-HR $+$ $14$ Curated $+$ $4$ InsAVE-4) including budget-matched paired Full Graft minus full-trained ($9.1\text{k}$-step) Pure-IO CI ($+5.40\text{\,dB}$, paired $95\%$ CI $[+4.76,+6.06]$, $30/30$ wins); bottom adds $N{=}16$ held-out Mixkit \texttt{val480} clips vs.\ target Oracle ($46$ independent $480\text{p}$ clips total).}
  \label{tab:app_perclip}
  \scriptsize
  \renewcommand{\arraystretch}{0.92}
  \setlength{\aboverulesep}{0.45pt}\setlength{\belowrulesep}{0.45pt}
  \setlength{\tabcolsep}{3.0pt}
  \begin{tabular*}{\textwidth}{@{\extracolsep{\fill}}lccccc@{}}
    \toptoprule
    \rowcolor{HeaderBg}
    \shdr\textbf{480p Route \& Evaluation Split} & \textbf{PSNR$\uparrow$} & \textbf{95\% CI / [min, max]} & \textbf{tPSNR$\uparrow$} & \textbf{Alex LP$\downarrow$} & \textbf{VGG LP / Note} \\
    \headmidrule
    \multicolumn{6}{@{}l}{\textit{Primary $N{=}12$ Held-Out $480\text{p}$ OOD-HR Clips (GT-Referenced)}} \\
    H3 $\to$ W2.1 (1-hop) & $34.97 \pm 2.60$ & $[33.45,36.36]$ / $[30.48,38.80]$ & $42.27 \pm 4.46$ & $.0371 \pm .0176$ & $.1008$ \\
    H3 $\to$ W2.2 (2-hop$^\dagger$) & $33.88 \pm 2.76$ & $[32.32,35.43]$ / $[29.57,37.34]$ & $41.71 \pm 5.54$ & $.0442 \pm .0210$ & $.1081$ \\
    H3 $\to$ HY (unseen$^*$) & $33.40 \pm 2.85$ & $[31.80,34.99]$ / $[29.55,36.80]$ & $41.26 \pm 5.88$ & $.0500 \pm .0225$ & $.1159$ \\
    LTX-2.3 $\to$ W2.1 (1-hop) & $33.06 \pm 2.98$ & $[31.37,34.69]$ / $[28.20,36.61]$ & $41.43 \pm 5.17$ & $.0551 \pm .0238$ & $.1164$ \\
    W2.1 $\to$ LTX-2.3 (1-hop) & $31.56 \pm 3.07$ & $[29.79,33.20]$ / $[26.17,34.88]$ & $40.72 \pm 5.32$ & $.0764 \pm .0234$ & $.1940$ \\
    W2.1 $\to$ H3 (1-hop) & $28.11 \pm 2.97$ & $[26.40,29.72]$ / $[23.40,32.30]$ & $36.61 \pm 6.16$ & $.1435 \pm .0761$ & $.2575$ \\
    \softmid
    \multicolumn{6}{@{}l}{\textit{Expanded $N{=}30$ GT-Referenced $480\text{p}$ Clips ($12$ OOD-HR $+$ $14$ Curated $+$ $4$ InsAVE-4)}} \\
    H3 $\to$ W2.1 (Full Graft) & $32.16 \pm 3.97$ & $[30.73,33.57]$ & $39.32$ & $.0570$ & SSIM $.908$ \\
    H3 $\to$ W2.1 (Pure-IO, Full $9.1\text{k}$s) & $26.76 \pm 3.90$ & $[25.40,28.17]$ & $34.52$ & $.1424$ & $\Delta{=}{+}5.40$ ($30/30$) \\
    H3 $\to$ W2.2 (0-shot 2-hop$^\dagger$) & $31.15 \pm 3.96$ & $[29.73,32.55]$ & $38.74$ & $.0640$ & SSIM $.893$ \\
    H3 $\to$ HY (unseen 2-hop$^*$) & $30.96 \pm 3.79$ & $[29.60,32.32]$ & $38.64$ & $.0780$ & SSIM $.896$ \\
    LTX-2.3 $\to$ W2.1 (1-hop) & $31.01 \pm 3.69$ & $[29.70,32.32]$ & $38.63$ & $.0860$ & SSIM $.901$ \\
    W2.1 $\to$ LTX-2.3 (1-hop) & $29.80 \pm 3.57$ & $[28.52,31.06]$ & $38.27$ & $.0980$ & SSIM $.881$ \\
    \softmid
    \multicolumn{6}{@{}l}{\textit{Additional $N{=}16$ Held-Out Mixkit \texttt{val480} Clips vs.\ Target Oracle (Total $N{=}46$ Clips)}} \\
    H3 $\to$ W2.1 (Mixkit-16) & $35.66 \pm 3.35$ & $[33.97,37.27]$ & --- & $.0390$ & Oracle-ref \\
    H3 $\to$ W2.2 (Mixkit-16) & $34.24 \pm 3.35$ & $[32.55,35.87]$ & --- & $.0460$ & vs.\ MPW $34.17$ \\
    H3 $\to$ HY (Mixkit-16) & $34.61 \pm 3.35$ & $[32.93,36.23]$ & --- & $.0550$ & Oracle-ref \\
    \botbottomrule
  \end{tabular*}
\end{table*}

\begin{table*}[t]
  \centering
  \caption{True cross-modal $2\text{D}\!\leftrightarrow\!3\text{D}$ interoperability across all $40$ directed pairs ($4$ 2D $\times$ $5$ 3D VAEs, $32$ zero-shot non-anchor routes) on $12$ held-out $480{\times}832$ OOD-HR causal $t{=}0$ frames (GT PSNR dB$\uparrow$ / Alex LPIPS$\downarrow$), expanding unique benchmarked pairs to $116/144$ ($80.6\%$). Extracting interior compressed temporal tokens ($t \in \{16,32\}$) into still 2D decoders averages $4$-frame motion ($22.35\text{\,dB}$ across $t{=}0,16,32$), whereas causal $t{=}0$ frames decode cleanly at $32.34\text{\,dB}$ ($32.09\text{\,dB}$ non-anchor).}
  \label{tab:app_crossmodal}
  \scriptsize
  \renewcommand{\arraystretch}{0.92}
  \setlength{\aboverulesep}{0.45pt}\setlength{\belowrulesep}{0.45pt}
  \setlength{\tabcolsep}{3.0pt}
  \begin{tabular*}{\textwidth}{@{\extracolsep{\fill}}lccccc@{}}
    \toptoprule
    \rowcolor{HeaderBg}
    \shdr\textbf{3D $\to$ 2D ($t{=}0$ Keyframe)} & \textbf{FLUX.1} & \textbf{SDXL} & \textbf{SD 2.1} & \textbf{DC-AE $32\times$} & \textbf{Row Mean} \\
    \headmidrule
    MiniMax-H3 (Unseen) & 31.39 / .0664 & 30.15 / .0710 & 32.09 / .0477 & 33.27 / .0419 & 31.73 / .0568 \\
    HunyuanVideo (Unseen) & 32.64 / .0489 & 30.57 / .0590 & 33.06 / .0336 & 34.02 / .0308 & 32.57 / .0431 \\
    LTX-2.3 (Unseen, $32\times$) & 31.13 / .0658 & 29.83 / .0671 & 31.80 / .0507 & 32.36 / .0494 & 31.28 / .0583 \\
    Wan 2.2 (Known) & 32.47 / .0519 & 30.67 / .0596 & 33.42 / .0346 & 34.49 / .0307 & 32.76 / .0442 \\
    Wan 2.1 (Anchor) & 33.38 / .0461 & 30.99 / .0570 & 33.85 / .0316 & 35.29 / .0284 & 33.38 / .0408 \\
    \rowcolor{OursBg}
    \textbf{3D$\to$2D Mean (Non-Anchor / All)} & \multicolumn{4}{c}{\textbf{16 Non-Anchor: 32.09\,dB / .0506 LPIPS}} & \textbf{32.34 / .0486} \\
    \softmid
    \rowcolor{HeaderBg}
    \shdr\textbf{2D $\to$ 3D ($t{=}0$ Still)} & \textbf{Wan 2.1 (Anc.)} & \textbf{Wan 2.2} & \textbf{HunyuanVideo} & \textbf{MiniMax-H3} & \textbf{LTX-2.3 ($32\times$)} \\
    \headmidrule
    FLUX.1 (Unseen) & 38.73 / .0120 & 37.38 / .0153 & 33.92 / .0248 & 29.70 / .1215 & 26.90 / .2165 \\
    SDXL (Known) & 35.41 / .0312 & 35.31 / .0310 & 32.44 / .0412 & 29.32 / .1250 & 26.64 / .2173 \\
    SD 2.1 (Known) & 35.41 / .0327 & 34.85 / .0332 & 32.84 / .0432 & 29.70 / .1264 & 26.68 / .2161 \\
    DC-AE $32\times$ (Known) & 27.47 / .1159 & 26.00 / .1237 & 26.87 / .1292 & 26.39 / .1881 & 25.30 / .1804 \\
    \rowcolor{OursBg}
    \textbf{2D$\to$3D Mean (Non-Anchor / All)} & \multicolumn{4}{c}{\textbf{16 Non-Anchor: 30.02\,dB / .1146 LPIPS (All 20: 30.86 / .1012)}} & \textbf{116/144 Uniq.} \\
    \botbottomrule
  \end{tabular*}
\end{table*}

\begin{table*}[t]
  \centering
  \caption{Reference-free semantic and temporal quality audit using OpenCLIP ViT-H-14 (\texttt{laion2B-s32B-b79K}) on frozen downstream generators: App~3A ($5\text{B}$ Wan~2.2 TI2V-5B I2V on the independent \textbf{Curated-$8$} split, $8$ scenes $\times$ $3$ seeds $= 24$ rollouts, $0/24$ $<14\text{\,dB}$; distinct from the primary OOD-HR-$8$ split in Table~\ref{tab:downstream}) and App~4A (SDXL~1.0 Base $1024^2$ SDEdit on $12$ native high-frequency stills). Even when $24$-step CFG shifts pixel trajectories ($<18\text{\,dB}$, $n{=}3$), UniLatent preserves prompt adherence ($\text{CLIP-T}$) and achieves higher temporal frame coherence ($\text{CLIP-F}$) than PixelRT.}
  \label{tab:app_clip}
  \scriptsize
  \renewcommand{\arraystretch}{0.92}
  \setlength{\aboverulesep}{0.45pt}\setlength{\belowrulesep}{0.45pt}
  \setlength{\tabcolsep}{3.0pt}
  \begin{tabular*}{\textwidth}{@{\extracolsep{\fill}}lccccc@{}}
    \toptoprule
    \rowcolor{HeaderBg}
    \shdr\textbf{Downstream Stack \& Subset} & \textbf{CLIP-T$\uparrow$} & \textbf{CLIP-F / CLIP-I$\uparrow$} & \textbf{CLIP-Sim Ref.$\uparrow$} & \thdr{vs.\ PixelRT}{PSNR / LP} & \textbf{Outcome} \\
    \headmidrule
    \multicolumn{6}{@{}l}{\textit{App 3A: Frozen 5B Wan 2.2 TI2V-5B I2V (Curated-$8$ Split, $24$ Rollouts, FLUX.1 $\to$ Wan 2.2)}} \\
    PixelRT Reference ($24$ rollouts) & 0.1223 & 0.9815 (F) & 0.9860 (I0) & --- & Reference \\
    \rowcolor{OursBg}
    \textbf{UniLatent All $24$ ($0/24$ $<14\text{\,dB}$)} & \textbf{0.1206} & \textbf{0.9866 (F)} & 0.9685 (I0) & 22.71 / .088 & Matches T, +F \\
    \quad Aligned ($\ge 18\text{\,dB}$, $n{=}21$) & 0.1208 \tref{(.1218)} & \textbf{0.9883} \tref{(.9876)} & 0.9694 & 23.57 / .072 & Tight match \\
    \quad Shifted ($<18\text{\,dB}$, $n{=}3$) & 0.1199 \tref{(.1260)} & \textbf{0.9752} \tref{(.9382)} & 0.9619 & 16.73 / .202 & Valid rollout \\
    \softmid
    \multicolumn{6}{@{}l}{\textit{App 4A: Frozen SDXL 1.0 Base $1024^2$ SDEdit ($12$ Curated Native High-Frequency Stills)}} \\
    SDXL Oracle / FLUX PixelRT & .1084 / .1039 & .826 / .824 (I) & 1.00 / .979 (Ora) & --- & Reference \\
    \rowcolor{OursBg}
    \textbf{UniLatent FLUX.1 $\to$ SDXL} & \textbf{0.1108} & 0.800 (I) & \textbf{.952} (RT) / .945 (Ora) & 24.75 / .165 & Beats Ora T \\
    \textbf{UniLatent DC-AE $32\times$ $\to$ SDXL} & 0.1021 & 0.768 (I) & .899 (RT) / .888 (Ora) & 22.74 / .305 & $32\times$ preserved \\
    \botbottomrule
  \end{tabular*}
\end{table*}

\begin{table*}[t]
  \centering
  \caption{Cross-generator off-manifold \textbf{[Gen]} shift audit using strictly \emph{encoder-only} UniLatent adapters (zero \textbf{[Gen]} training data for SDXL and Wan~2.2): $16$ genuine $30$-step SDXL~1.0 Base $1024^2$ T2I images and $8$ genuine $24$-step 5B Wan~2.2 TI2V-5B $480\text{p}$ clips, compared against re-encoding the \emph{exact same} generated pixels (\textbf{[Enc]}) and PixelRT (Wan~2.2 decoder sanity check: $50.95\text{\,dB}$). Off-manifold shift is negligible on both well-conditioned image ($8\times$ SDXL: $-0.13$ to $-0.31\text{\,dB}$) and $16\times$ 48-ch video ($5\text{B}$ Wan~2.2: $-0.63\text{\,dB}$ $1$-hop, $-0.33\text{\,dB}$ $2$-hop with lower LPIPS on \textbf{[Gen]}; error decomposition confirms negligible RGB DC bias [$1.2\%$--$1.8\%$ of MSE, $<1.4/255$, $\Delta\text{PSNR}{=}{+}0.05\text{\,dB}$ after DC removal], consistent $t{=}0$/$t{>}0$ balance [$30.62$/$27.47$ vs.\ $31.05$/$28.10\text{\,dB}$], and identical 2D-FFT low/mid/high energy splits [$28.3/29.6/42.1\%$ vs.\ $29.5/29.8/40.8\%$]). Only $545.6\times$-anisotropic MiniMax-H3 exhibits strong off-manifold drift, closed by $72$ \textbf{[Gen]} clips ($+6.42\text{\,dB}$, Table~\ref{tab:downstream}).}
  \label{tab:app_genshift}
  \scriptsize
  \renewcommand{\arraystretch}{0.92}
  \setlength{\aboverulesep}{0.45pt}\setlength{\belowrulesep}{0.45pt}
  \setlength{\tabcolsep}{3.0pt}
  \begin{tabular*}{\textwidth}{@{\extracolsep{\fill}}llcccc@{}}
    \toptoprule
    \rowcolor{HeaderBg}
    \shdr\textbf{Generator \& Route} & \textbf{Domain} & \thdr{vs.\ Src. Gen}{PSNR$\uparrow$ / LP$\downarrow$} & \thdr{vs.\ PixelRT}{PSNR$\uparrow$ / LP$\downarrow$} & \thdr{[Gen]$-$[Enc]}{(vs.\ RT)} & \textbf{Takeaway} \\
    \headmidrule
    SDXL $\to$ W2.1 ($1024^2$) & \textbf{[Gen]} (0 [Gen]) & $27.75\pm3.27$ / \textbf{.074} & $29.08\pm3.22$ / \textbf{.053} & $-0.13\text{\,dB}$ & No shift \\
    SDXL $\to$ W2.1 ($1024^2$) & \textbf{[Enc]} (same $16$) & $27.83\pm2.97$ / .085 & $29.21\pm2.91$ / .060 & --- & Reference \\
    \rowcolor{OursBg}
    SDXL $\to$ FLUX (2-hop) & \textbf{[Gen]} (0 [Gen]) & $25.45\pm2.22$ / \textbf{.118} & $25.78\pm2.29$ / \textbf{.115} & $-0.31\text{\,dB}$ & Zero collapse \\
    SDXL $\to$ FLUX (2-hop) & \textbf{[Enc]} (same $16$) & $25.66\pm2.24$ / .128 & $26.09\pm2.32$ / .124 & --- & Reference \\
    \softmid
    W2.2 5B $\to$ W2.1 ($480\text{p}$) & \textbf{[Gen]} (0 [Gen]) & $26.43\pm4.27$ / \textbf{.050} & $27.53\pm4.18$ / .039 & $-0.63\text{\,dB}$ & $1.2\%$ DC; matched FFT \\
    W2.2 5B $\to$ W2.1 ($480\text{p}$) & \textbf{[Enc]} (same $8$) & $26.81\pm4.22$ / .051 & $28.16\pm4.13$ / .037 & --- & Same-$8$ ref. \\
    \rowcolor{OursBg}
    W2.2 5B $\to$ HY (2-hop) & \textbf{[Gen]} (0 [Gen]) & $25.82\pm3.85$ / \textbf{.075} & $26.55\pm3.59$ / \textbf{.062} & $-0.33\text{\,dB}$ & Lower LP; $1.8\%$ DC \\
    W2.2 5B $\to$ HY (2-hop) & \textbf{[Enc]} (same $8$) & $26.06\pm3.81$ / .078 & $26.88\pm3.54$ / .062 & --- & Same-$8$ ref. \\
    \softmid
    H3-DiT $\to$ W2.2 (App~3B) & \textbf{[Gen]} (0$\to$72) & --- & 19.88 $\to$ \textbf{26.30} & \textbf{$+6.42\text{\,dB}$} & $545.6\times$ aniso. \\
    \botbottomrule
  \end{tabular*}
\end{table*}

\clearpage

\clearpage
\onecolumn

\section{Extended Multi-Domain Qualitative Gallery}
\label{app:visual_gallery}

\begin{figure}[!ht]
  \centering
  \includegraphics[width=\textwidth,height=0.81\textheight,keepaspectratio]{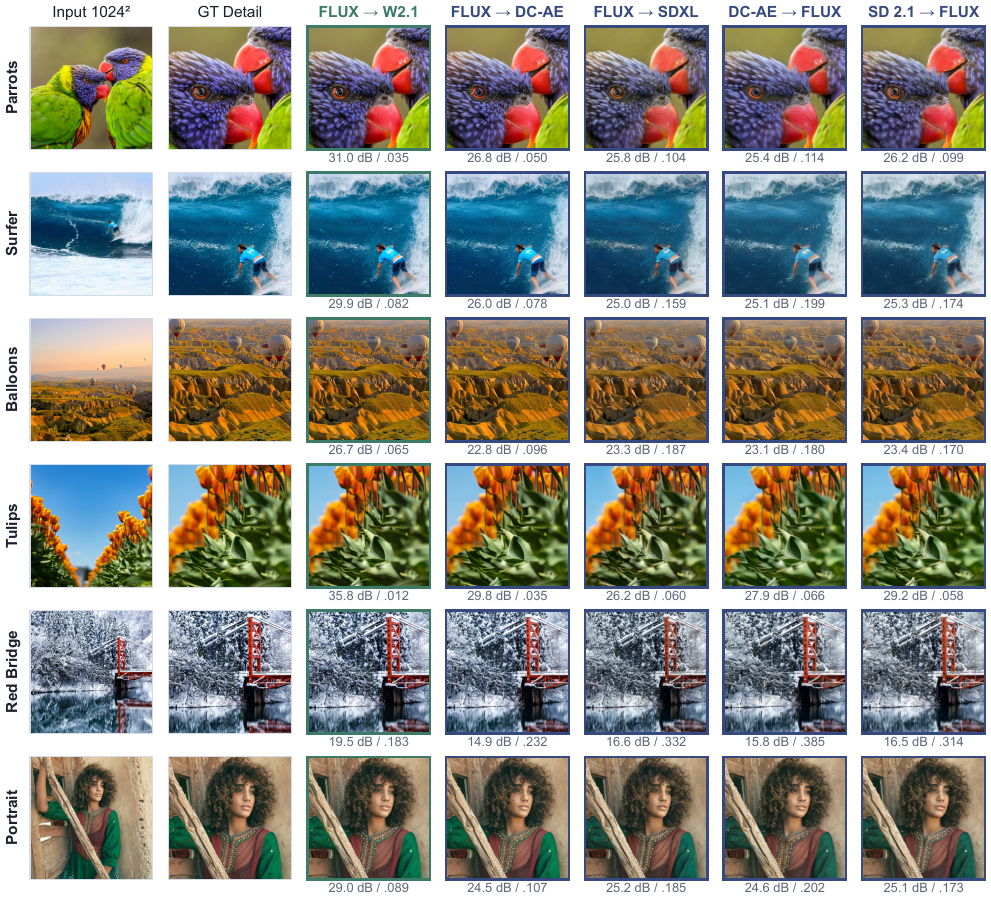}
  \caption{\textbf{Extended multi-domain native $1024^2$ 2D cross-VAE gallery} presenting full five-route comparisons and $1{:}1$ detail crops across six distinct visual domains (zero overlap with Figures~\ref{fig:teaser} and~\ref{fig:qualitative}; per-image GT PSNR / Alex LPIPS beneath each panel).}
  \label{fig:app_2d}
\end{figure}

\begin{figure}[!t]
  \centering
  \includegraphics[width=\textwidth,height=0.81\textheight,keepaspectratio]{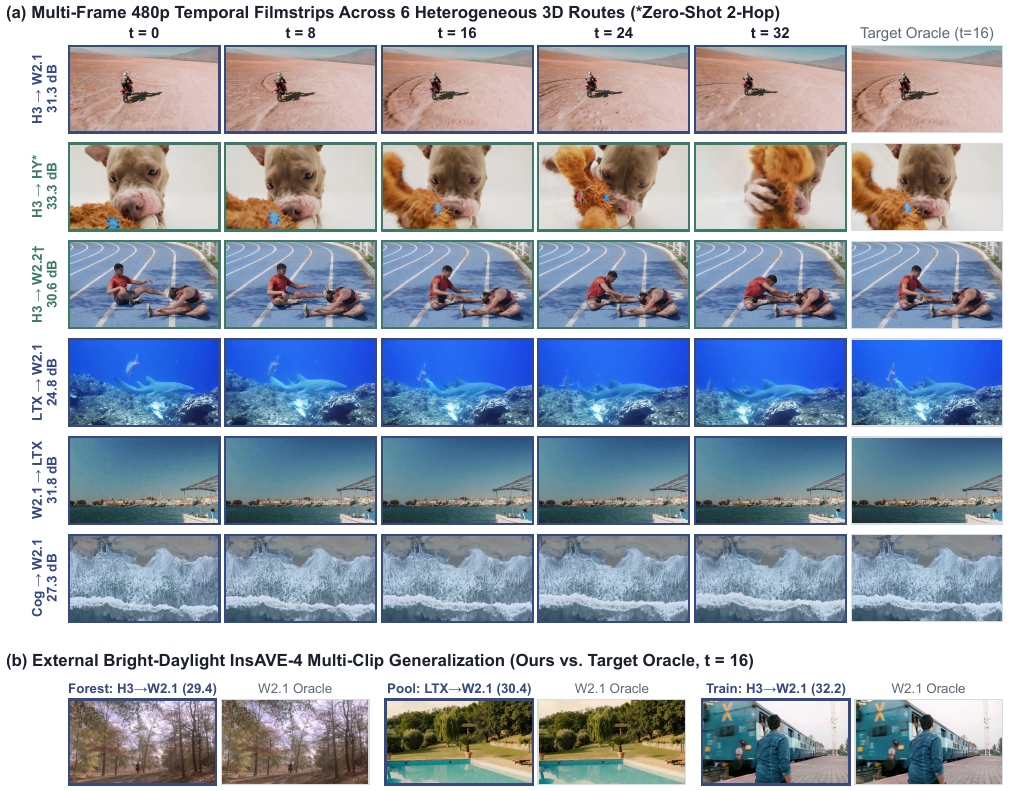}
  \caption{\textbf{Multi-frame $480\text{p}$ temporal consistency ($t \in \{0,8,16,24,32\}$) and InsAVE-4 bright-daylight gallery.} \textbf{(a)}~Five-frame filmstrips across six dynamic scenes and heterogeneous 3D routes (including unseen-to-unseen$^*$ and unseen-to-known$^\dagger$ two-hop transfers) confirm smooth motion without flicker, odd-even jitter, or coprime-stride ghosting. \textbf{(b)}~External bright-daylight InsAVE-4 clips match target-VAE oracles cleanly.}
  \label{fig:app_3d}
\end{figure}

\begin{figure}[!t]
  \centering
  \includegraphics[width=\textwidth,height=0.80\textheight,keepaspectratio]{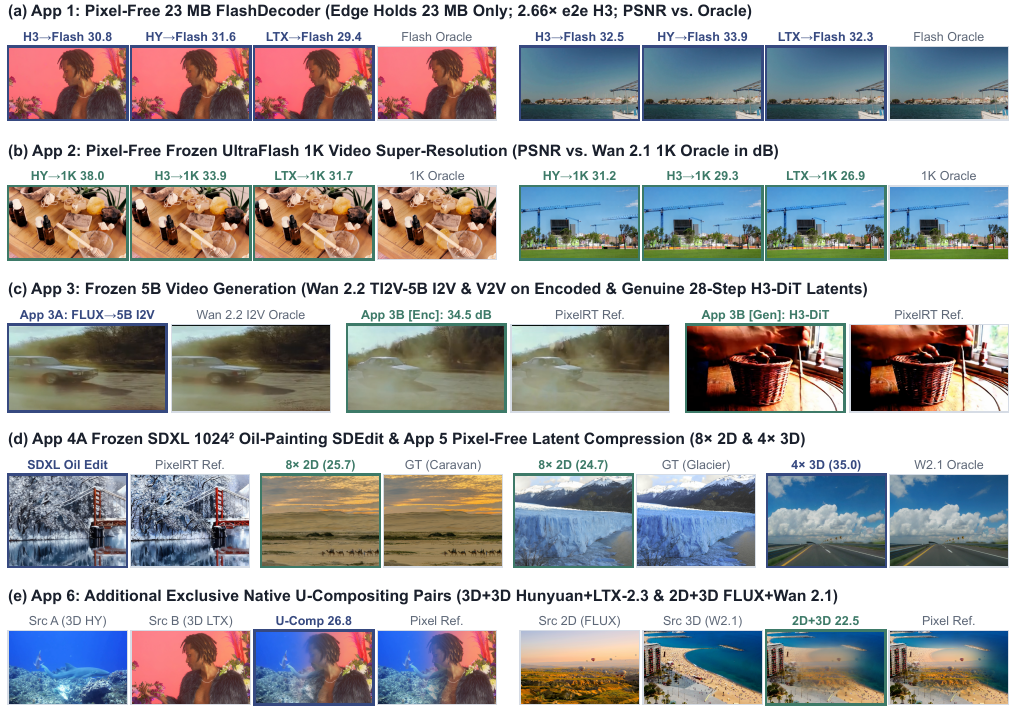}
  \caption{\textbf{Comprehensive zero-decode downstream ecosystem gallery (Applications 1--6).} \textbf{(a)}~App~1: $23\text{\,MB}$ FlashDecoder ($1.8\times$ faster than Wan~2.1 decoder standalone; $414\times$ fewer parameters and $2.66\times$ end-to-end speedup on H3) decoding three heterogeneous video VAEs on vibrant portraits and harbor scenes. \textbf{(b)}~App~2: Frozen UltraFlash $1\text{K}$ video super-resolution matching the Wan~2.1 $1\text{K}$ oracle across three source codecs. \textbf{(c)}~App~3: Frozen 5B Wan~2.2 TI2V-5B I2V and V2V on encoded and genuine $28$-step H3-DiT \textbf{[Gen]} latents. \textbf{(d)}~App~4A frozen SDXL $1024^2$ oil-painting SDEdit and App~5 zero-decode $8\times$ 2D / $4\times$ 3D latent compression. \textbf{(e)}~App~6: Additional exclusive native $\mathcal{U}$-compositing pairs fusing 3D HunyuanVideo$+$LTX-2.3 and 2D FLUX.1$+$3D Wan~2.1 without pixel decoding.}
  \label{fig:app_eco}
\end{figure}

To complement the main-text visualizations across diverse visual domains, Figures~\ref{fig:app_2d}--\ref{fig:app_eco} present over one hundred additional anchor-onboarded visual outputs spanning six distinct native $1024^2$ 2D domains (wildlife plumage, ocean wave dynamics, aerial landscapes, macro botanicals, winter architecture, and textile portraiture), six dynamic $480\text{p}$ 3D temporal filmstrips ($t \in \{0,8,16,24,32\}$) with external bright-daylight InsAVE-4 clips, and all six unmodified downstream applications including additional cross-model and cross-modal native $\mathcal{U}$-compositing pairs.

\clearpage
\clearpage

\noindent\textbf{Temporal Consistency and External Generalization Analysis.} Across all six dynamic $480\text{p}$ scenes in Figure~\ref{fig:app_3d}a---spanning desert dust trails, rapid dog motion, track-and-field runners, underwater reef caustics, coastal boats, and breaking ocean waves---the single frozen UniLatent backbone preserves frame-to-frame coherence from $t{=}0$ through $t{=}32$ without early-frame flicker, odd-even jitter, or coprime-stride ghosting, including on strictly unseen-to-unseen (MiniMax-H3$\to$HunyuanVideo) and zero-shot two-hop (MiniMax-H3$\to$Wan~2.2) routes. On bright-daylight external InsAVE-4 clips (Figure~\ref{fig:app_3d}b), anchor-onboarded routing preserves foliage textures, water reflections, and station signage with near-oracle fidelity ($29.4$--$32.2\text{\,dB}$).

\clearpage
\clearpage

\noindent\textbf{Full Downstream Ecosystem Visual Summary.} Figure~\ref{fig:app_eco} verifies visual fidelity across all six frozen downstream stacks driven through the single frozen UniLatent backbone: lightweight $23\text{\,MB}$ edge decoding (App~1, up to $33.9\text{\,dB}$ vs.\ Flash oracle), zero-decode $1\text{K}$ video super-resolution across HunyuanVideo, MiniMax-H3, and LTX-2.3 (App~2, up to $38.0\text{\,dB}$ vs.\ $1\text{K}$ oracle), frozen $5\text{B}$ Wan~2.2 TI2V-5B I2V and V2V rollouts on both encoded and genuine $28$-step diffusion-generated latents (App~3), frozen SDXL $1024^2$ oil-painting stylization alongside $8\times$ 2D and $4\times$ 3D zero-decode compression (Apps~4A and~5), and additional native cross-model 3D$+$3D and cross-modal 2D$+$3D latent compositing directly inside $\mathcal{U}$ (App~6).

\end{document}